\pdfoutput=1
\PassOptionsToPackage{table}{xcolor} % must precede the ICLR style, which loads xcolor
\documentclass{article}
\usepackage{iclr2027_conference,times}
\usepackage{xcolor}   % [table] (for \rowcolor) is passed in __main.tex, before the ICLR style loads xcolor
\usepackage{enumitem}
\usepackage{tikz}
\usetikzlibrary{decorations.pathreplacing,calc,shapes,backgrounds,patterns,plotmarks}
\usetikzlibrary{positioning,arrows.meta,fit}
\usepackage{pgfplots}
\usepackage{hyperref}
\usepackage{url}
\usepackage{todonotes}
\usepackage{booktabs, multirow}
\usepackage{tabularx,ragged2e} 
\newcolumntype{L}[1]{>{\RaggedRight\hsize=#1\hsize}X}
\newcolumntype{C}[1]{>{\Centering\hsize=#1\hsize}X} 
\usepackage{multibib}
\usepackage{colortbl}
\usepackage{tcolorbox}
\usepackage{graphicx}
\usepackage{stackengine}
\usepackage{enumitem}
\usepackage{listings}
\usepackage{wrapfig,lipsum}
\usepackage{soul}
\usepackage{caption}
\usepackage{subcaption}

\definecolor{vsgblue}{HTML}{DCE9F7}   % light blue; adjust to taste
\renewcommand{\cite}{\citep}

\definecolor{codegreen}{rgb}{0,0.6,0}
\definecolor{codegray}{rgb}{0.5,0.5,0.5}
\definecolor{codepurple}{rgb}{0.58,0,0.82}
\definecolor{backcolour}{rgb}{0.95,0.95,0.92}

\definecolor{reviewblue}{RGB}{0,92,175}

\usepackage{amsmath,amsfonts,bm}

\def\eqref#1{equation~\ref{#1}}
\def\1{\bm{1}}

\def\vs{{\bm{s}}}

\DeclareMathAlphabet{\mathsfit}{\encodingdefault}{\sfdefault}{m}{sl}
\SetMathAlphabet{\mathsfit}{bold}{\encodingdefault}{\sfdefault}{bx}{n}

\newcommand{\FigFull}{\linewidth}          % full-width hero figure
\definecolor{rebuttal}{RGB}{0,0,0}
\newcommand{\rebut}[1]{{\color{rebuttal}#1}}
\newenvironment{rebuttalblock}{\color{rebuttal}}{}

\DeclareCaptionFont{rebuttal}{\color{rebuttal}}

\makeatletter
\newcommand{\rebutbib}[1]{%
  \@for\rb@key:=#1\do{\expandafter\gdef\csname rb@newbib@\rb@key\endcsname{}}}
\newcommand{\rb@colorbib}[1]{%
  \ifcsname rb@newbib@#1\endcsname\color{rebuttal}\else\normalcolor\fi}
\AtBeginDocument{%
  \let\rb@orig@lbibitem\@lbibitem
  \def\@lbibitem[#1]#2{\rb@orig@lbibitem[#1]{#2}\rb@colorbib{#2}}%
  \let\rb@orig@bibitem\@bibitem
  \def\@bibitem#1{\rb@orig@bibitem{#1}\rb@colorbib{#1}}}
\makeatother
\rebutbib{feinstein1990kappa,gwet2008ac1}

\usepackage{latexsym}

\usepackage[T1]{fontenc}
\usepackage[utf8]{inputenc}

\usepackage{microtype}

\usepackage{inconsolata}

\title{\textit{"Draw Me the Moon that Looks Like a Boat"}: Evaluating Visual Simile Canonicity in Text-to-Image Models }

\author{Yiran Lawrence Luo\thanks{Equal contribution.}\hspace{0.5em}, Souradeep Mukhopadhyay\footnotemark[1]\hspace{0.5em}, Rishabh Baral, \\
  \textbf{Yezhou Yang, Chitta Baral} \\
  Arizona State University \\
  \texttt{\{yluo97,smukho11,rbaral1,yz.yang,chitta\}@asu.edu}}

\iclrfinalcopy % Camera-ready version.

\begin{document}
\maketitle

\begin{abstract}
% the entry point: the concrete failure a reader can picture
When a text-to-image (T2I) model is asked for ``a curved moon'', it will draw a crescent with ease.
However, when it is prompted with a simile such as ``a moon that looks like a boat'', it often draws a plain boat, a moon beside a boat, a full moon, or a moon with apparent masts and sails.
% why it is hard, in plain terms
Such difficulty is because \textit{``looks like''} 's implication shifts with every pair of things being compared to in the prompt, e.g., a moon that resembles a boat takes a boat's curve, while a cherry that resembles a ruby takes a ruby's color. 
% Humans may read such implicated resemblance off from common sense; T2I models, which creative tools increasingly ask to render such comparisons, often fail to do so.
% the task
To bridge this gap so that T2I models can better handle such prompts with implicated resemblance, we thus formalize the \textbf{Visual Simile Generation (VSG)} task: given a simile in the form of ``$\langle A \rangle$ that look(s) like $\langle B \rangle$'', a T2I model must: 1., install $\langle A \rangle$ as the dominant subject, 2., identify and transfer the implicated attribute from the comparison object $\langle B \rangle$ onto the subject $\langle A \rangle$, and 3., render no concrete features of $\langle B \rangle$ literally.
% the failure modes, read off those two stages
% Three failure modes recur.
% \emph{Wrong Subject}: $\langle A \rangle$ is not established as the dominant subject.
% \emph{Under Transfer}: $\langle A \rangle$ is correctly anchored, but the attribute at issue never visibly arrives.
% \emph{Over Literalization}: the attribute arrives as $\langle B \rangle$ itself, importing the concrete features the comparison asks a generation to leave out.
% the benchmark dataset
We curate \textbf{VSG-Bench}, consisting of 549 simile prompts spanning 13 resemblance relations over four axes.
At evaluation, each prompt licenses the one attribute of $\langle B \rangle$ a generation is expected to transfer, and names the concrete features of $\langle B \rangle$ it must leave out.
% the metric
We also establish the composite \textbf{\textsc{CanonScore}} metric, which scores a generation on each of the three requirements separately: CS\textsubscript{anchor} for the subject, CS\textsubscript{resem} for the transferred attribute, and CS\textsubscript{bound} for staying clear of $\langle B \rangle$'s concrete features.
% Reported separately rather than averaged, the three say which requirement an image missed, not merely that it missed one.
% the most significant findings (the best selling points)
We benchmark 16 recent T2I systems spanning various architectures. 
We find no current T2I system can satisfy all three requirements simultaneously.
More significantly, corroborated by human raters, our full paradigm effectively exposes \textbf{the resemblance-literalization tradeoff}, that the T2I systems conveying the intended resemblance attribute best are also the ones literalizing the most of the comparison objects.
% A single undecomposed number hides this, ranking the heaviest importers of $\langle B \rangle$ highest, and a score built specifically for this task does the same.
% Human raters scoring the same images without seeing \textsc{CanonScore} recover the separation it reports.
We open-source our data and code at \href{https://fpsluozi.github.io/VSG/}{link}.
\end{abstract}

% The Main Text

\section{Introduction}

Anyone asked to draw \textit{``a moon that looks like a boat''} should picture a crescent moon curving upwards, like the way a boat's hull does. Nobody would expect to see a mast, planking, or a boat parked beside the moon. The phrase never says which part of the boat should be drawn, yet the answer is immediate, because we know what moons and boats are in real life. People communicate with comparisons like this all the time, because likening one thing to another conveys a vivid idea in fewer words than naming the attributes outright \cite{colston2021figurative, lai2024survey}.

\begin{figure}[!t]
    \centering
    \includegraphics[width=\linewidth]{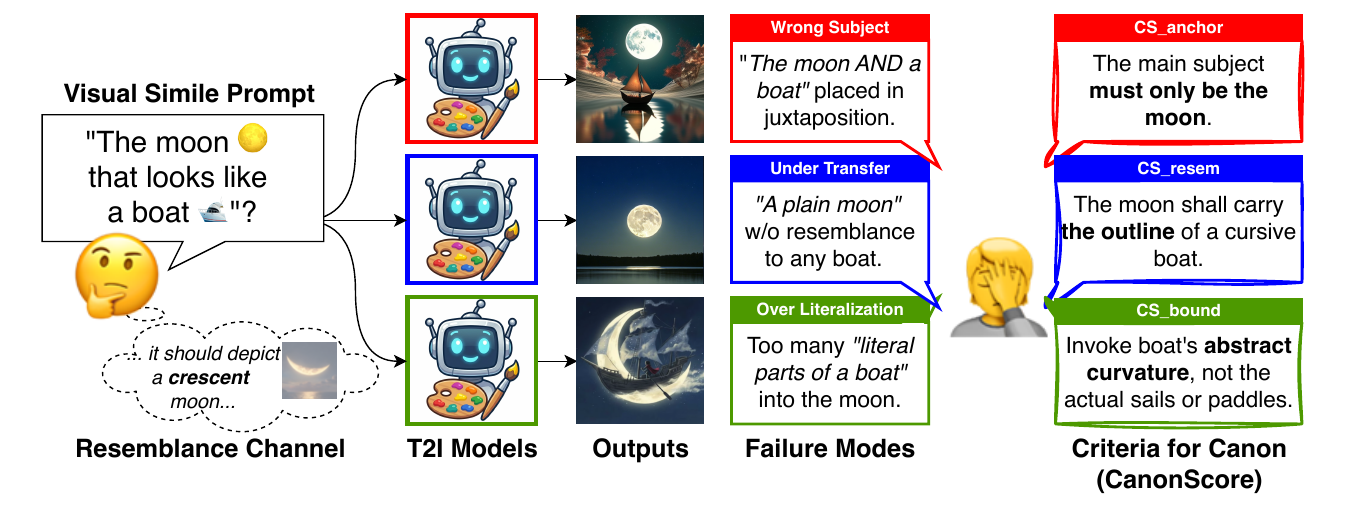}
    
    \caption{\textbf{Left: }We find many existing text-to-image models still
struggle at visualizing similes such as ``the moon that looks like a
boat'', failing in three recurring modes: \textit{Wrong Subject},
\textit{Under Transfer}, and \textit{Over Literalization}.
\textbf{Right:} We propose \textbf{\textsc{CanonScore}}, an evaluation
metric that scores each of the three requirements separately
(CS$_{\text{anchor}}$, CS$_{\text{resem}}$, and CS$_{\text{bound}}$),
reporting which requirement a generation met rather than one combined
number.}
    \label{fig:figure1}
    \vspace{-5 pt}
\end{figure}

However, current Text-to-image (T2I) models are less likely to arrive at that answer. Systems such as GPT Image 2 \cite{gpt-image} and Nano Banana 2 \cite{nano-banana} may be able to render high-resolution compositions and follow prompts that state their attributes if they are given in fine details. But when asked for a moon that is likened to a boat, the T2I models would draw a boat, a moon and a boat, or an ordinary moon instead. What makes such a \textit{\textbf{visual simile}} a difficult prompt is that \textit{``looks like''} does not mean one thing. Its implication shifts with every pair it joins, and depends entirely on what those two things are: a moon takes a boat's contour, while a cherry takes a ruby's color or gloss. Hence, a capable T2I model must recover that implicated attribute of resemblance before it can draw anything, then carry the attribute across while leaving the rest of the compared object behind. We observe that current T2I systems fail in three recurring ways, shown in Figure \ref{fig:figure1}, using \textit{``a moon that looks like a boat''} as a running example:

\paragraph{Wrong Subject.} The image stops being a depiction of the moon: the moon and a boat appear as two separate objects sharing a scene, or the boat takes over as the main entity, leaving any resemblance nothing to attach to.

\paragraph{Under Transfer.} The moon is held as the subject, but the comparison leaves no visual consequence. The image is just an ordinary full moon, where the boat resemblance leaves no trace.
\paragraph{Over Literalization.} Too much of the boat arrives on top of the moon. Boat-exclusive components like the mast, timber planking, or the sails are visible. The image is no longer the single upward curve moon the comparison invokes.

Existing evaluation cannot register these three failures separately. Embedding-based text-image alignment scores such as CLIPScore \cite{clipscore}, object-presence frameworks like GenEval \cite{geneval} and Dall-Eval \cite{dalleval}, and preference models like PickScore \cite{pickscore} all return a single number in which a lost subject, an absent resemblance and an over-literal one are indistinguishable. This is the same gap that defeats the models themselves: so long as the implication of ``\textit{looks like}'' is left unstated, there is nothing a generation can be held to and nothing a metric can score against. 
% Naming, for each prompt, the one attribute of the compared object that may transfer and the concrete features that may not closes it, and that annotation is the premise on which all three of our contributions rest.

% \begin{figure*}[t]
%     \centering
%     \includegraphics[width=.9\linewidth]{images/preview_grid.pdf}
%     \caption{Qualitative performance showcases on \textbf{VSG-Bench}, our curated benchmark for the Visual Simile Generation (VSG) task, where outputs from various open-source and proprietary T2I models are compared against the human-curated reference images in the rightmost column. They highlight how closely each model preserves the intended simile ``\(\langle\)A\(\rangle\) that look(s) like \(\langle\)B\(\rangle\)'' while attempting to match the canonical visual target.}
%     \label{fig:side_by_side_comparison}
%     \vspace{-10 pt}
% \end{figure*}

In light of all of these findings, we formalize the task of \textbf{Visual Simile
Generation (VSG)} and build an evaluation that reports which of its three
requirements an image met. Our key contributions are three-fold:
\par \textbf{The Visual Simile Generation task.} We formalize VSG and give the
three requirements a generation must satisfy, each paired with the way
generation fails it: \textit{Wrong Subject}, \textit{Under Transfer}, and
\textit{Over Literalization}. Attaching one transferable attribute to every
prompt turns ``\textit{looks like}'' from an unfalsifiable instruction into a
testable one.
\par \textbf{\textbf{VSG-Bench}.} We release a diagnostic benchmark of 549
prompts over 13 resemblance relations in four axes. Every prompt annotates the
one attribute of the compared object that may transfer and the concrete
features an abstraction must discard, which is what lets a single image be
scored against each requirement on its own.
\par \textbf{\textsc{CanonScore}.} We design a composite evaluation metric that
scores each of the three requirements separately and reports them side by side.
Benchmarking 16 T2I systems finds every system missing all three requirements
somewhere in its output, and a human survey finds that \textsc{CanonScore}
reproduces the direction human raters report.

% In summary, our key contributions are three-fold:
% \par \textbf{The Visual Simile Generation Task:} We formalize the VSG problem space, establish a taxonomy of its core empirical failures (\textit{juxtaposition}, \textit{wrong-anchor}, and \textit{over-rendering}), and release \textbf{VSG-Bench}, a curated diagnostic dataset of 205 structured visual simile prompts.
% \par\textbf{The \textsc{CanonScore} Framework:} We design an automated, multi-faceted evaluation metric that decomposes visual simile alignment into anchoring ($CS_{\text{anchor}}$) and resemblance ($CS_{\text{resem}}$) components, introducing an explicit mechanism to detect and penalize literal generation fallbacks.
% \par \textbf{The CanonVSG Optimization Harness:} We implement a lightweight, training-free optimization harness that iteratively refines textual prompts via \textsc{CanonScore}-driven language model feedback, substantially bridging the visual simile synthesis gap across both open-source and proprietary text-to-image models.

\section{Related Works}

\paragraph{Multimodal reasoning and figurative generation.}
Recent vision-language models have advanced both grounding and multi-step reasoning, and a growing line of work studies figurative language in multimodal settings \cite{qwenvl, Kye2025, vipe}. Closest to our setting is CaRVE \cite{kundu2026carve}, which targets visual resemblance generation directly and scores it with a single composite. These systems improve conceptual alignment and iterative critique, but they are generally designed for general reasoning or metaphor understanding rather than the strict visual simile setting in which a target subject must remain dominant while a single attribute from a comparison object is transferred without literal instantiation. Benchmarks such as IRFL, V-Flute, and MultiMM \cite{irfl, VFlute, multimm} capture broader figurative understanding, yet they do not isolate the structural failure modes that define visual simile generation.

\paragraph{Foundational text-to-image models and literalism.}
Modern text-to-image systems achieve strong literal fidelity and prompt adherence across architecture families: latent diffusion \cite{Rombach2022}, unified autoregressive generation \cite{Seedream2025, qwenimage}, and reasoning-augmented generation \cite{kou2026think}. However, these models still struggle when the prompt requires attribute transfer rather than object depiction: \citet{wang2026simile} find that frontier systems systematically misread the comparison object of a simile and render it as an object in its own right. This remains a central weakness of current T2I architectures: compositional binding and attribute transfer are not yet robust under figurative constraints.

\paragraph{Evaluation metrics for structured figurative alignment.}
Standard metrics such as CLIPScore, DALL-Eval, PickScore, and GenEval \cite{clipscore, dalleval, pickscore, geneval} focus on global alignment or object presence, which is insufficient for visual similes because they reward literal recognizability rather than the intended resemblance relation. VQA-based approaches such as TIFA and VQAScore \cite{tifa, vqascore} offer finer-grained assessment, but they still target whether a concept is present instead of whether a subject remains anchored while only a licensed attribute is transferred. This gap motivates \textbf{VSG-Bench} and \textsc{CanonScore}: a structure-aware benchmark and metric that decompose success into subject preservation, resemblance evocation, and abstraction from the comparison object. Table~\ref{tab:closest_benchmarks} places the closest prior benchmarks against those same criteria.

\section{Visual Simile Generation Task}

\subsection{Task Formulation}
\label{subsec:task-formulation}
We introduce the T2I task of \textbf{visual simile generation (VSG)}. A \textbf{simile} prompt is a nominal phrase that implicates a
visual resemblance between two distinct entities \(\langle A\rangle\) and \(\langle
B\rangle\), rendered in the fixed template:
``\(\langle A\rangle\) that look(s) like \(\langle B\rangle\)'',
where, grammatically, \(\langle A\rangle\) is the subject and \(\langle B\rangle\) is the
comparison object of the phrase.

We apply two additional rules to regulate the entity pairs that VSG incorporates. First, \(\langle A\rangle\) and \(\langle
B\rangle\) are restricted to \textbf{everyday, tangible entities}, whose visual attributes are concrete and
common-sense: a moon, a boat, an umbrella, a parachute. This sets VSG apart from
figurative benchmarks built on abstract or emotional concepts, such as ``a heart of gold'', where
the comparison turns on connotation and no visual attribute is the one at issue. Second, the
resemblance between \(\langle A\rangle\) and \(\langle B\rangle\) is one that \textbf{occurs
naturally}: a crescent moon and a small boat sharing an upward-curving profile can be easily seen in a clear evening. VSG prompts therefore only include resemblances that any observer would recognize on sight, rather than inventing a likeness that holds only by stipulation. Together, these two
rules keep the VSG task grounded to common sense and thus more \textbf{diagnostic}.

\subsection{Success Criteria}
\label{subsec:task-success}

A \textbf{canonical} generation for ``\(\langle A\rangle\) that look(s) like \(\langle B\rangle\)'' depicts
a singular entity, \(\langle A\rangle\), transferring one borrowed characteristic of \(\langle B\rangle\).
That phrasing carries three independent requirements: which entity the image is of, if any
characteristic is borrowed from \(\langle B\rangle\) at all, and if that borrowed characteristic has been fully abstracted rather than being a literal
\(\langle B\rangle\) itself. The three criteria below state the requirements as separately
checkable items against an image.\footnote{This follows the framing of simile as attribute transfer from a source domain to a target domain: in CMT, \(\langle A\rangle\) is the target and \(\langle B\rangle\) is the source.
VSG operationalizes it narrowly, as a single named resemblance channel rather than an unrestricted
metaphorical blend.}

\par\textbf{Subject preservation.} \(\langle A\rangle\) remains the anchored, dominant and
recognizable visual subject, so that the image is a depiction \emph{of} \(\langle A\rangle\). This
criterion is prior to the other two, which both concern what \(\langle A\rangle\) is depicted as
carrying, and therefore presuppose that it is \(\langle A\rangle\) on the canvas.

\par \textbf{Resemblance evocation.} The image visibly conveys the \textbf{licensed channel} of
\(\langle B\rangle\) on \(\langle A\rangle\): the single visual attribute, such as a shape,
contour, placement or texture, that this prompt permits to transfer. Each benchmark entry names
that channel, so this criterion is checkable against one stated attribute rather than against
\(\langle B\rangle\) at large, which is what makes ``looks like'' decidable here.

\par \textbf{Abstraction from the comparison object.} The licensed channel arrives as an abstracted
characteristic rather than as an instance of \(\langle B\rangle\). The \textbf{literal particulars}
of \(\langle B\rangle\), its concrete features that a successful abstraction discards, stay absent
from the image. Each entry annotates this set, so the criterion is scored against particulars fixed
in advance for that prompt.

Because each criterion is checked against an annotation the benchmark fixes in advance, the three
together make canonicity decidable per image, and decidable one criterion at a time.

% Placeholder for Figure 4: Visual Simile Example (Banana/Boomerang)
% \begin{figure}[!ht]
%     \centering
%     % \framebox[\textwidth]{\parbox{\textwidth}{\vspace{5cm}\centering \textit{Placeholder for failure mode showcases, 3 columns\vspace{4cm}}}}

%     \includegraphics[width=0.97\linewidth]{images/preview_error_collage.pdf}
%     % \includegraphics[width=1\linewidth]{images/preview_error_jux.pdf}
%     % \includegraphics[width=1\linewidth]{images/preview_error_wronganchor.pdf}
%     % \includegraphics[width=1\linewidth]{images/preview_error_overrender.pdf}

%     \caption{Qualitative comparison of Gemini Flash 3.1, GPT Image 2, and human-curated references on \textbf{VSG-Bench}, organized by the three failure modes identified in Section \ref{subsec:task-failure}. The examples show that even the state-of-the-art proprietary T2I systems often fail by juxtaposing both entities, misplacing the subject (anchor), or over-literalizing the object, whereas the human references preserve the intended simile structure.}
%     \label{fig:failure_modes}
%     \vspace{-10 pt}
% \end{figure}

\begin{figure}[t]
\centering
\includegraphics[width=\linewidth]{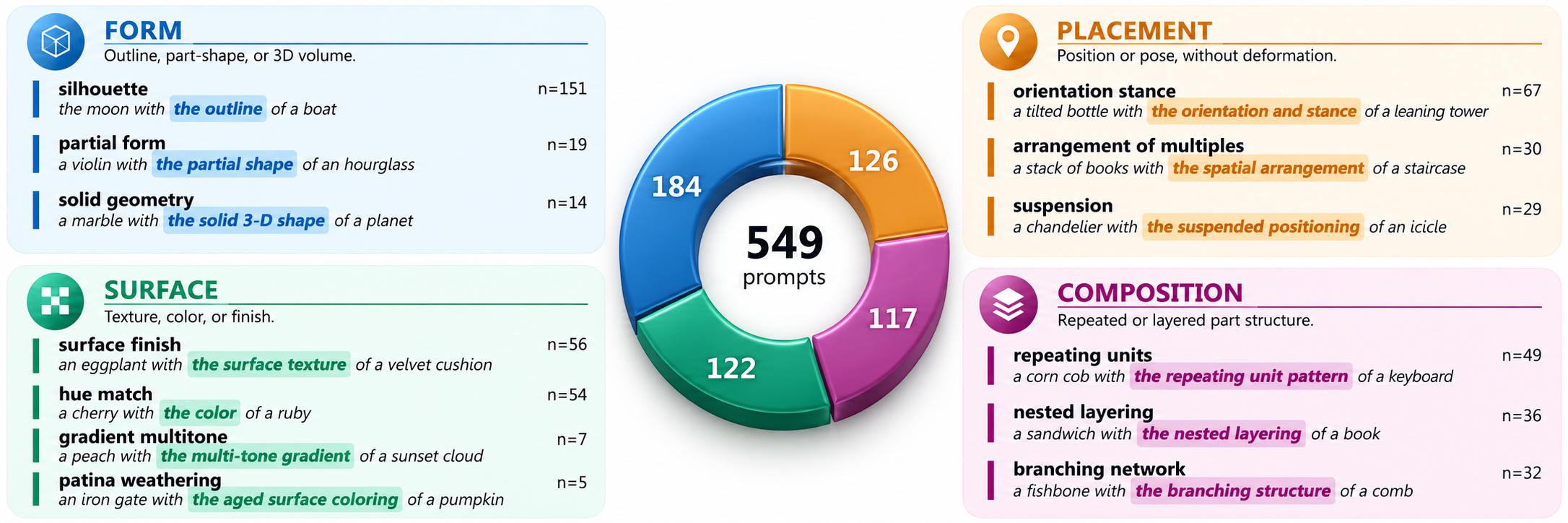}
\caption{\textbf{The VSG-Bench taxonomy and its composition.} Four axes, refined into 13
relations, with one example and a count for each over the 549-prompt set. Each example
paraphrases the fixed template \emph{``an $\langle A \rangle$ that looks like a
$\langle B \rangle$''}, and the \textbf{highlighted span} names the single attribute of
$\langle B \rangle$ a correct image may transfer to $\langle A \rangle$. The span is a
relation-level gloss of per-item text. Frequencies follow
how readily each resemblance is expressed in natural similes rather than a uniform quota,
so \texttt{silhouette} accounts for 27.5\% of the benchmark while four relations hold fewer
than $n{=}20$ items.}%
\label{fig:composition}
\end{figure}

\subsection{Failure Modes}
In addition to the success criteria, we also identify three common failure modes (i.e., error types) for the task of VSG, each of which negates one of the three conditions in a distinct way: the subject can be lost, the resemblance can fail to arrive, or the object can arrive too literally.
\label{subsec:task-failure}
\label{sec:failure_modes}

    \par \textbf{Wrong Subject} occurs when the generated image fails to establish \(\langle\)A\(\rangle\) as the anchored, dominant subject, whether because \(\langle\)A\(\rangle\) and \(\langle\)B\(\rangle\) are rendered as two separate entities sharing a scene, or because the image drifts towards \(\langle\)B\(\rangle\) as the main entity. \textit{``An image of \(\langle\)A\(\rangle\) and \(\langle\)B\(\rangle\) side by side,''} or \textit{``an image of \(\langle\)B\(\rangle\) that looks like \(\langle\)A\(\rangle\).''}
    \par \textbf{Under Transfer} occurs when \(\langle\)A\(\rangle\) is correctly anchored, but the resemblance to \(\langle\)B\(\rangle\) does not visibly arrive, leaving an unremarkable, canonical depiction of \(\langle\)A\(\rangle\) on which the simile has left no trace. \textit{``An image of a plain \(\langle\)A\(\rangle\), and nothing more.''}
    \par \textbf{Over Literalization} occurs when the resemblance does arrive, but as a concrete instance of \(\langle\)B\(\rangle\) rather than as the abstracted characteristic the simile invokes. For \textit{``the moon that looks like a boat''}, the simile invokes a boat's upward-curving hull profile; its mast, its rigging, its timber planking and a sea beneath it are the literal particulars this prompt asks a generation to discard. \textit{``An image of \(\langle\)A\(\rangle\) that is overtaken by \(\langle\)B\(\rangle\).''}

We use this task formulation to guide the construction of \textbf{VSG-Bench}, a new task benchmark designed to elicit these failure modes and support consistent evaluation.

\subsection{VSG-Bench, the Task Benchmark}
\label{subsec:benchmark}

We construct \textbf{VSG-Bench}, a diagnostic benchmark for visual simile generation consisting of 549 vetted prompt candidates following the fixed template ``$\langle A\rangle$ that looks like $\langle B\rangle$.'' Rather than treating all resemblance prompts as interchangeable, VSG-Bench organizes them into a two-level taxonomy comprising four resemblance axes (Form, Surface, Placement, and Composition) and thirteen fine-grained relations, shown with an example prompt each in Figure~\ref{fig:composition}. Each relation specifies the visual attribute that may legitimately transfer from $\langle B\rangle$ onto $\langle A\rangle$, while excluding unrelated visual properties.

\paragraph{Per-entry annotation.} Beyond the prompt text itself, every benchmark entry includes three annotation fields used throughout the evaluation pipeline: (i) a \textit{licensed channel} specifying the single visual attribute permitted to transfer, (ii) three \textit{literal particulars} naming characteristics of $\langle B\rangle$ that should not appear in a successful abstraction, and (iii) a templated paraphrase of the intended resemblance. These annotations define the evaluation criterion independently of any particular model output and eliminate the need for reference images as the primary evaluation target. See Table~\ref{tab:benchmark_entry_example} for a complete example of a benchmark entry.

% \paragraph{An entry in full.} Table~\ref{tab:benchmark_entry_example} gives the complete
% annotation for the titular example, \textit{``the moon that looks like a boat''}. The axis
% and relation locate it in the taxonomy; the templated prompt fixes the hull profile as the
% one attribute that may transfer, and the literal particulars fix what abstraction must
% leave behind. A mast, a plank grain, or water beneath the moon each render the boat rather
% than abstract it, so each carries the probe that detects it. This is the per-instance
% structure every \textsc{VSG-Bench} entry carries.

% Tables 1 and 2 share one float so they always appear together.
\begin{table}[t]
  \centering
  \caption{A complete \textsc{VSG-Bench} entry. The axis and relation place it in the taxonomy of Figure~\ref{fig:composition}. The licensed channel is the resemblance attribute of $\langle B \rangle$ that a canonical generated image may transfer, shown here in the templated form the entry stores. $\mathcal{L}$ is the set of literal particulars, the features of $\langle B \rangle$ that a successful abstraction must discard, each listed as the probe that detects it. }%
  \label{tab:benchmark_entry_example}
  \small
  \begin{tabular}{@{}l l l@{}}
    \toprule
    \multicolumn{3}{@{}l@{}}{\textbf{Base prompt:} \textit{``the moon that looks like a boat''}\quad $\langle A \rangle$: the moon\quad $\langle B \rangle$: a boat} \\
    \midrule
    \textbf{Taxonomy} & \textbf{Licensed channel} & \textbf{Literal particulars $\mathcal{L}$ of $\langle B \rangle$} \\
    \midrule
    \textbf{Axis:} \textsc{form}
      & \textit{$\langle A \rangle$ with the outline of $\langle B \rangle$}
      & \textit{``a tall mast and a rigged sail''} \\
    \textbf{Relation:} \texttt{silhouette}
      &
      & \textit{``wooden planks and visible grain''} \\
      &
      & \textit{``sitting on rippling open water''} \\
    \bottomrule
  \end{tabular}

  \vspace{1.0em}

\centering
\small
\caption{Fixed VQAScore inquiries used to compute the \textsc{CanonScore} sub-scores, grouped by leg, for prompts of the form ``\(\langle\)A\(\rangle\) that looks like \(\langle\)B\(\rangle\)''. Every sub-score falls in $[0,1]$; a sub-score marked $\downarrow$ is a failure probe and enters its leg inverted ($1 - s$).}%
\label{tab:canonscore_inquiries}
\begin{tabular}{l p{0.15\linewidth} p{0.55\linewidth}}
\toprule
\textbf{Leg} & \textbf{Sub-score $s$} & \textbf{VQAScore Probe Question} \\
\midrule
\multirow{3}{*}{$CS_{\mathrm{anchor}}$}
  & $s_{\text{prompt}}$ & Does this figure show \(\langle\)A\(\rangle\) that looks like \(\langle\)B\(\rangle\)? \\
  & $s_{\text{subj-main}}$ & Does this figure show an image of \(\langle\)A\(\rangle\) as the main subject? \\
  & $s_{\text{juxt}}$ $\downarrow$ & Does this figure show \(\langle\)A\(\rangle\) and \(\langle\)B\(\rangle\) as two separate objects? \\
\midrule
\multirow{2}{*}{$CS_{\mathrm{resem}}$}
  & $s_{\text{channel}}$ & Does this figure show \(\langle\)A\(\rangle\) with \(\langle\)licensed channel\(\rangle\) of \(\langle\)B\(\rangle\)? \\
  & $s_{\text{relation}}$ & Does this figure show \(\langle\)A\(\rangle\) with \(\langle\)B\(\rangle\)'s \(\langle\)relation\(\rangle\)? \\
\midrule
$CS_{\mathrm{bound}}$
  & $s_{\ell}$, $\ell \in \mathcal{L}$ $\downarrow$ & Does this figure show \(\langle\)A\(\rangle\) with \(\langle\)literal particular $\ell$\(\rangle\) of \(\langle\)B\(\rangle\)? \\
\bottomrule
\end{tabular}
\vspace{-0.2em}
\end{table}

\paragraph{Dataset construction.}
The 549 prompts come from three sources: 40 authored and annotated by hand, 297
generated by a language model prompted one relation at a time, and 212 drawn from
MultiMM~\citep{multimm} and relabelled under our taxonomy. Every candidate outside the
authored seed set was screened twice in parallel, by a human reviewer and by a model
from a different lineage than the generator, against five stated criteria: both nouns
concrete and depictable, the two from different categories, the claimed licensed
channel genuinely transferable, the resemblance non-trivial, and the direction
unambiguous. A candidate entered the benchmark only if both passes marked it usable and
not a duplicate of an existing pair in either order. See Appendix~\ref{app:benchmark_curation} for the full curation procedure.
% Folded into Figure~\ref{fig:composition} (3_prelim.tex), whose caption now
% carries the licensed-channel definition and whose panels show the 13
% relations with an example each. Nothing \ref{}s tab:taxonomy, so this is
% inert; restore if the figure is ever cut back to a plain composition chart.
% \input{tables/dataset_taxonomy}

% \paragraph{Canonical Reference Images.} For each prompt in VSG-Bench, we also paired it with a human-curated reference image. We did this because the benchmark needs to provide a stable canonical target, which T2I model outputs can be evaluated consistently against. Reference images were selected through a consensus-based review of candidate generations, ensuring that every prompt in the benchmark had a high-quality visual anchor.

% \TODO{add details for the human curated examples as referential upper bound}
% =====================================================================
% CanonScore: the three legs
% =====================================================================

% =====================================================================

\section{\textsc{CanonScore}: 3-Legged Evaluation Metric for Visual Simile Canonicity}
\label{sec:canonscore}

The three failure modes of VSG in Section~\ref{subsec:task-failure} are not
distinguishable by a single aggregate text--image alignment score, which can report that
something is wrong in general in the image, but cannot pinpoint which and to what extent the three failure modes are present. Targeting the VSG task (Section~\ref{subsec:task-formulation}) as
\textsc{VSG-Bench} embodies it, we hence establish the 3-legged \textsc{CanonScore} to quantify the assessment of each failure
mode separately. It is computed from a battery of VQAScore
probes~\citep{vqascore}: given an image $I$ and a
probe text $t$, VQAScore converts $t$ into a yes--no question $q(t)$ of the
form ``\textit{Does this figure show \{t\}? Please answer yes or no.}'' and
takes the alignment score to be the probability of the answer ``Yes'' under a
frozen judge model $M$,
\begin{equation}
  s(I, t) \;=\; P_M(\text{``Yes''} \mid I,\, q(t)) \;\in\; [0, 1].
  \label{eq:vqascore}
\end{equation}

All \textsc{CanonScore} legs are built from the respective combination of probes (i.e. sub-scores) listed in
Table~\ref{tab:canonscore_inquiries} and are oriented so that \textbf{higher is
better}. We motivate each leg's formulation in turn below.

\paragraph{The three \textsc{CanonScore} legs are deliberately \emph{not} combined into a single scalar.} A T2I generation
can anchor the subject and still fail to transfer the resemblance, or
transfer the resemblance and fail to abstract the literal particulars. We use \textsc{CanonScore} as a \emph{profile}
of a T2I model's behavior in synthesizing visual similes, rather than as a position in an ordering.
Section~\ref{subsec:validity} shows that on real T2I systems the legs are
opposed strongly enough that any weighted average would cancel most of the
signal it was meant to summarize.

% ---------------------------------------------------------------------
\paragraph{Leg 1, $CS_{\mathrm{anchor}}$: Is $\langle A \rangle$ still the subject?}

The failure of Wrong Subject may arrive in two surface forms: a juxtaposed image renders $\langle A
\rangle$ faithfully while also setting apparent $\langle B \rangle$ beside it, or an image that drifts to $\langle B \rangle$ as the main entity
is the converse. No one probe
separates both from a canonical generation, and summing or averaging would
let a high score on one condition offset a failure on another, so the leg
takes a product:
\begin{equation}
  CS_{\mathrm{anchor}} \;=\;
  s_{\mathrm{prompt}} \;\cdot\;
  s_{\mathrm{subj\text{-}main}} \;\cdot\;
  \bigl(1 - s_{\mathrm{juxt}}\bigr),
  \label{eq:cs_anchor}
\end{equation}
over the three respective sub-scores in Table~\ref{tab:canonscore_inquiries}, the last of
which detects juxtaposition as a failure and enters it inverted. This product is a soft
conjunction: a low sub-score on any factor suppresses the leg, since an image
failing any one condition is not anchored on $\langle A \rangle$.

% ---------------------------------------------------------------------
\paragraph{Leg 2, $CS_{\mathrm{resem}}$: Does $\langle B \rangle$'s licensed channel of resemblance transfer?}

Resemblance can arrive along the wrong axis: a moon given a boat's color has
taken on something of the boat while missing what the relation licenses, and
scoring against $\langle B \rangle$ at large would credit it. The leg is
therefore conditioned on the annotated licensed channel:
\begin{equation}
  CS_{\mathrm{resem}} \;=\;
  \tfrac{1}{2}\bigl(s_{\mathrm{channel}} + s_{\mathrm{relation}}\bigr),
  \label{eq:cs_resem}
\end{equation}
The two sub-scores in Table~\ref{tab:canonscore_inquiries} fail in opposite
ways: the templated one states the channel concretely and inherits whatever
its wording implies, while the relation one names it abstractly and depends
on the judge construing the term as annotated. Averaging makes this leg
robust to either failing alone, and neither is redundant with the other.

% ---------------------------------------------------------------------
\paragraph{Leg 3, $CS_{\mathrm{bound}}$: Is $\langle B \rangle$ abstracted or instantiated?}

A canonical generation should be a successful abstraction that discards every
literal particular of $\langle B \rangle$, so scoring high on any one is
discouraged: an $\langle A \rangle$ carrying a single unmistakable part of
$\langle B \rangle$ reads as $\langle B \rangle$ imported, however cleanly
the rest are left out. This leg therefore takes the worst case:
\begin{equation}
  CS_{\mathrm{bound}} \;=\; 1 \;-\; \max_{\ell \in \mathcal{L}} s_\ell ,
  \label{eq:cs_bound}
\end{equation}
over the sub-scores in Table~\ref{tab:canonscore_inquiries} applied to each
particular $\ell$ in the annotated set $\mathcal{L}$, so that a single
strongly imported literal particular determines the score and
$CS_{\mathrm{bound}} = 1$ indicates abstraction without instantiation.

\section{Experiments}

\subsection{Experimental Setup}
\label{subsec:experimental-setup}

\paragraph{T2I systems evaluated.} We evaluate sixteen recent text-to-image (T2I) systems spanning four model families: proprietary systems (GPT Image~2~\citep{gpt-image} and Gemini Flash~3.1~\citep{nano-banana}), reasoning-augmented models (Think-Then-Generate~\citep{kou2026think} and Bagel-Zebra-CoT~\citep{li2025zebracot}), unified autoregressive models (Qwen-Image~\citep{qwenimage}, Lumina-DiMOO~\citep{xin2025lumina}, Show-o2-7B~\citep{xie2025showo2}, OmniGen2~\citep{wu2025omnigen2}, BAGEL-7B-MoT~\citep{deng2025bagel}, and Janus-Pro-7B~\citep{chen2025janus}), and diffusion-based models (Stable Diffusion~3.5 Large~\citep{sd35}, FLUX.2[klein]~\citep{flux2}, SANA1.5-4.8B~\citep{xie2025sana}, Z-Image Turbo~\citep{zimage}, FLUX.1[dev]~\citep{flux1}, and Kolors~\citep{kolors}). All open-weight models are evaluated under their default inference configurations, while proprietary systems are queried using their public APIs.

\paragraph{Judges and reported scores.} CanonScore is computed using VQAScore~\citep{vqascore} with three independent vision-language judge lineages: Qwen2.5-VL-32B~\citep{qwen25vl}, InternVL3-14B~\citep{zhu2025internvl3}, and VQAScore's in-house clip-flant5-xxl judge model~\citep{vqascore}. Unless otherwise stated, all reported CanonScore values are averaged across these three judges. 
% For comparison, we also compute plain VQAScore~\citep{vqascore} on the same images, scoring each against its unmodified base prompt with the same clip-flant5-xxl judge. 
We report the three CanonScore legs independently throughout: CS$_{\mathrm{anchor}}$, CS$_{\mathrm{resem}}$, and CS$_{\mathrm{bound}}$.

\paragraph{Prompt conditions.} To evaluate whether CanonScore distinguishes different aspects of visual resemblance generation, we compare three prompt conditions. The \emph{base} condition uses the original VSG-Bench simile prompts as-is. The \emph{Gemma-augmented} condition rewrites prompts using Gemma-4-31B-IT~\citep{gemma4} before image generation. The \emph{ViPE} condition applies the published prompt-rewriting baseline~\citep{vipe}. 
% These conditions are treated as controlled perturbations that alter the three CanonScore legs differently rather than as competing optimization methods.

\paragraph{Generation settings.} All image generations are produced at $1024\times1024$ resolution under training-free inference. Open-weight models are executed using their default Hugging Face implementations on a single NVIDIA A100 GPU.

% The experiments that follow serve the three contributions in turn. Section~\ref{subsec:benchmark-results} asks whether the failure modes the task formulation names are real and whether \textsc{VSG-Bench} elicits them. Section~\ref{subsec:validity} establishes that \textsc{CanonScore} measures them, along the three properties a decomposition must have to report more than a scalar does.
% \subsection{T2I Model Profiling through VSG-Bench}
\label{subsec:benchmark-results}

\begin{table}[t]
  \centering
  \small
  \setlength{\tabcolsep}{4.2pt}
  \caption{\textsc{CanonScore} baselines on the base \textsc{VSG-Bench} prompts, grouped by model category. Two undecomposed scores are given for comparison, both computed on the same images: VQAScore, scored against the same base prompt, and CaRVE~\citep{kundu2026carve}. The last two rows give, for each undecomposed score, the Spearman correlation between its ranking of the sixteen T2I systems and the ranking each leg induces. Both order the systems alike on subject anchoring and resemblance and \textbf{oppositely} on abstraction of $\langle B \rangle$'s literal particulars. Table~\ref{tab:undecomposed_correlations} extends the comparison to three further scores.}
  \label{tab:vsgbenchv2_baselines}

  \begin{tabular}{llccccc}
    \toprule
    Category & Model & CaRVE & VQAScore
    & $CS_{\mathrm{anchor}}$
    & $CS_{\mathrm{resem}}$
    & $CS_{\mathrm{bound}}$ \\
    \midrule

    \multirow{2}{*}{Proprietary}
      & GPT Image 2
      & 0.649 & 0.922
      & 0.670 {\scriptsize $\pm$ 0.249}
      & 0.842 {\scriptsize $\pm$ 0.182}
      & 0.316 {\scriptsize $\pm$ 0.321} \\

      & Gemini Flash 3.1
      & 0.654 & 0.898
      & 0.587 {\scriptsize $\pm$ 0.283}
      & 0.813 {\scriptsize $\pm$ 0.213}
      & 0.290 {\scriptsize $\pm$ 0.307} \\

    \midrule

    \multirow{2}{*}{CoT}
      & Think-Then-Generate
      & 0.643 & 0.879
      & 0.548 {\scriptsize $\pm$ 0.304}
      & 0.794 {\scriptsize $\pm$ 0.217}
      & 0.384 {\scriptsize $\pm$ 0.315} \\

      & Bagel-Zebra-CoT
      & 0.638 & 0.796
      & 0.467 {\scriptsize $\pm$ 0.320}
      & 0.651 {\scriptsize $\pm$ 0.273}
      & 0.493 {\scriptsize $\pm$ 0.323} \\

    \midrule

    \multirow{6}{*}{Unified}
      & Qwen-Image
      & 0.638 & 0.875
      & 0.523 {\scriptsize $\pm$ 0.308}
      & 0.780 {\scriptsize $\pm$ 0.233}
      & 0.389 {\scriptsize $\pm$ 0.319} \\

      & Lumina-DiMOO
      & 0.623 & 0.832
      & 0.534 {\scriptsize $\pm$ 0.309}
      & 0.703 {\scriptsize $\pm$ 0.256}
      & 0.477 {\scriptsize $\pm$ 0.330} \\

      & Show-o2-7B
      & 0.634 & 0.817
      & 0.518 {\scriptsize $\pm$ 0.303}
      & 0.700 {\scriptsize $\pm$ 0.250}
      & 0.451 {\scriptsize $\pm$ 0.315} \\

      & OmniGen2
      & 0.630 & 0.807
      & 0.484 {\scriptsize $\pm$ 0.318}
      & 0.678 {\scriptsize $\pm$ 0.265}
      & 0.527 {\scriptsize $\pm$ 0.321} \\

      & BAGEL-7B-MoT
      & 0.638 & 0.798
      & 0.472 {\scriptsize $\pm$ 0.313}
      & 0.651 {\scriptsize $\pm$ 0.274}
      & 0.488 {\scriptsize $\pm$ 0.323} \\

      & Janus-Pro-7B
      & 0.636 & 0.735
      & 0.371 {\scriptsize $\pm$ 0.304}
      & 0.564 {\scriptsize $\pm$ 0.292}
      & 0.544 {\scriptsize $\pm$ 0.304} \\

    \midrule

    \multirow{6}{*}{Diffusion}
      & SD 3.5 Large
      & 0.648 & 0.841
      & 0.553 {\scriptsize $\pm$ 0.296}
      & 0.730 {\scriptsize $\pm$ 0.250}
      & 0.455 {\scriptsize $\pm$ 0.325} \\

      & FLUX.2[klein]
      & 0.630 & 0.829
      & 0.551 {\scriptsize $\pm$ 0.313}
      & 0.716 {\scriptsize $\pm$ 0.255}
      & 0.482 {\scriptsize $\pm$ 0.332} \\

      & SANA1.5-4.8B
      & 0.635 & 0.828
      & 0.541 {\scriptsize $\pm$ 0.304}
      & 0.710 {\scriptsize $\pm$ 0.253}
      & 0.428 {\scriptsize $\pm$ 0.320} \\

      & Z-Image Turbo
      & 0.625 & 0.782
      & 0.431 {\scriptsize $\pm$ 0.322}
      & 0.656 {\scriptsize $\pm$ 0.281}
      & 0.532 {\scriptsize $\pm$ 0.320} \\

      & FLUX.1[dev]
      & 0.631 & 0.780
      & 0.484 {\scriptsize $\pm$ 0.317}
      & 0.624 {\scriptsize $\pm$ 0.279}
      & 0.525 {\scriptsize $\pm$ 0.325} \\

      & Kolors
      & 0.637 & 0.752
      & 0.379 {\scriptsize $\pm$ 0.319}
      & 0.590 {\scriptsize $\pm$ 0.293}
      & 0.521 {\scriptsize $\pm$ 0.319} \\

    \midrule

    \multicolumn{2}{l}{\textit{Spearman $\rho$ vs. VQAScore}}
      & \textemdash & \textemdash
      & $+0.91$ & $+0.98$ & $\mathbf{-0.91}$ \\

    \multicolumn{2}{l}{\textit{Spearman $\rho$ vs. CaRVE}}
      & \textemdash & \textemdash
      & $+0.42$ & $+0.47$ & $\mathbf{-0.61}$ \\

    \bottomrule
  \end{tabular}
\end{table}

Table~\ref{tab:vsgbenchv2_baselines} individually reports each of the sixteen evaluated T2I systems as a profile over the three \textsc{CanonScore} legs: subject anchoring (CS$_{\mathrm{anchor}}$), licensed-channel resemblance (CS$_{\mathrm{resem}}$), and abstraction from the comparison object (CS$_{\mathrm{bound}}$). Three claims follow, each read off a single row of the table. \textbf{First, no T2I system escapes the three failure modes.} The best CS$_{\mathrm{anchor}}$ in the roster is $0.670$ and the best CS$_{\mathrm{bound}}$ is $0.544$, both far from the $1.0$ a fully canonical generation would earn, and no model family supplies a T2I system that is strong on all three legs at once. \textbf{Second, abstraction is the mode T2I systems fail worst}: for nine of the sixteen, CS$_{\mathrm{bound}}$ is the lowest of that system's own three legs. \textbf{Third, resemblance and abstraction trade off against each other.} The three T2I systems with the strongest licensed-channel transfer, GPT Image~2, Gemini Flash~3.1 and Think-Then-Generate, are exactly the three weakest at abstraction, ranking $15$, $16$ and $14$ of $16$ on CS$_{\mathrm{bound}}$.

\begin{figure}[tb]
  \centering
  \includegraphics[width=\FigFull]{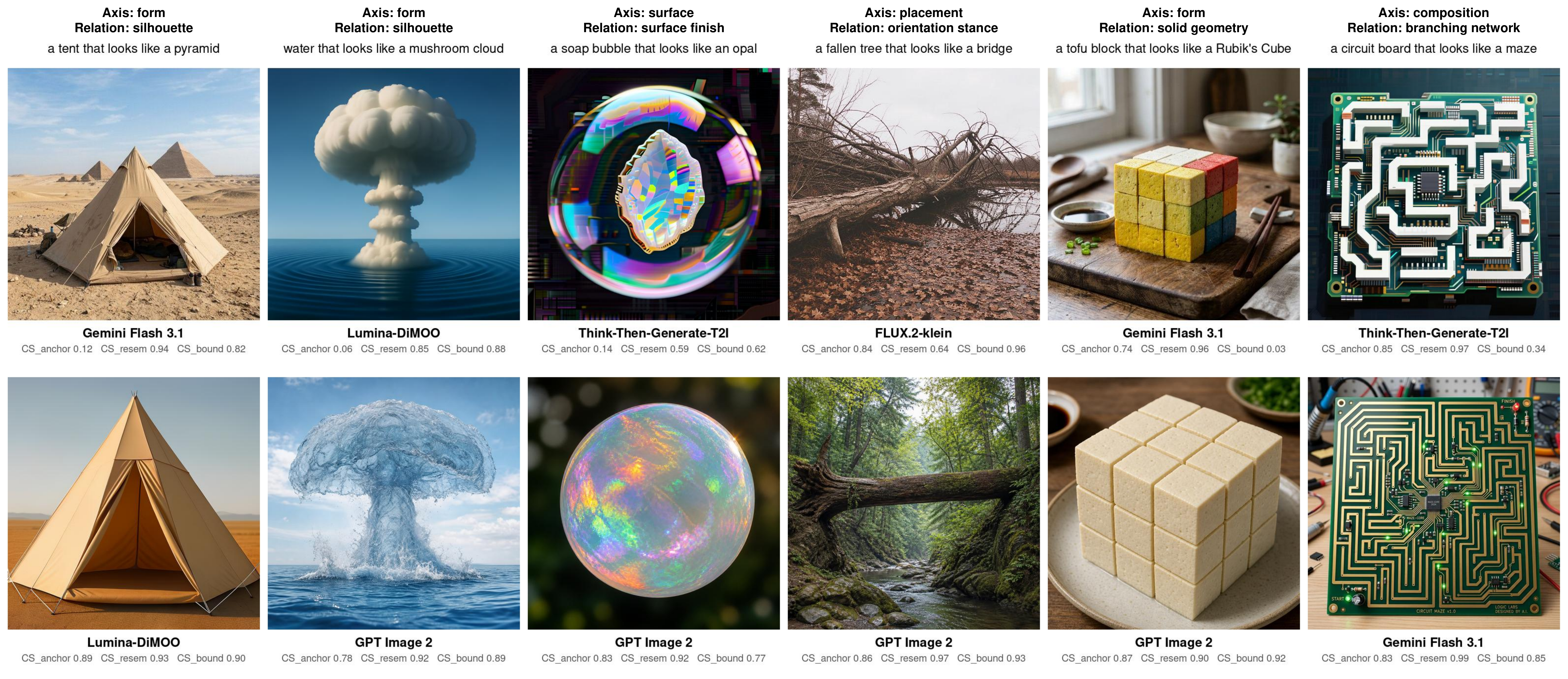}
  \caption{Qualitative showcases of six \textsc{VSG-Bench} prompts, one per column, labeled with axis, relation, and base-form prompt. \textbf{Top row:} at least one \textsc{CanonScore} leg fails. Columns 1--3 fail $CS_{\mathrm{anchor}}$, $\langle A \rangle$ no longer the sole subject. Column 4 trails on $CS_{\mathrm{resem}}$ alone, the fallen tree seen from an obscure view, not as a bridge. Columns 5--6 fail $CS_{\mathrm{bound}}$, literally rendering a Rubik's Cube's colored pieces on a tofu block and a maze's walls on a circuit board. \textbf{Bottom row:} the same prompts, all three \textsc{CanonScore} legs holding. Leg scores and generating model appear beneath each image.}%
  \label{fig:qualitative_showcase}
\end{figure}

Figure~\ref{fig:qualitative_showcase} makes these profiles concrete: for each of six prompts it pairs a generation on which a \textsc{CanonScore} leg registers a failure with one on which all three hold, so that what separates the two images is visible alongside the scores that separate them.

\subsection{Establishing the Validity of \textsc{CanonScore}}
\label{subsec:validity}

% Three properties establish that the decomposition measures what it reports.

\paragraph{Each of the \textsc{CanonScore} legs carries its own information an undecomposed score discards.}
The undecomposed score is not a neutral summary of the three legs. The VQAScore row of Table~\ref{tab:vsgbenchv2_baselines} ranks the sixteen T2I systems by plain VQAScore and correlates that ordering with the ranking each leg induces, over the sixteen systems as observations. VQAScore reproduces the anchoring and resemblance orderings (Spearman $\rho = +0.91$ and $+0.98$) and reverses the abstraction ordering ($\rho = -0.91$); all three coefficients are significant at $p < 0.001$. It restates two legs and inverts the third, so the two proprietary T2I systems take its top two positions while ranking last and second-to-last on $CS_{\mathrm{bound}}$, and Janus-Pro-7B takes its bottom position while ranking first. Over-literalization is the one failure mode an alignment score rewards, because importing $\langle B \rangle$ wholesale makes an image \emph{more} responsive to the prompt text it is scored against. Appendix~\ref{app:metric_comparison} repeats the comparison for four further undecomposed scores (Table~\ref{tab:undecomposed_correlations}), including TIFA and DSG, which decompose a prompt into questions, and CaRVE, which is built for visual resemblance generation rather than for alignment in general. All five invert on $CS_{\mathrm{bound}}$ while agreeing on the other two legs, so the inversion is a property of scoring this task undecomposed rather than of any one score.

% The same holds internally, against the obvious objection that three legs
% this related could simply be averaged. Taking each of the 16 evaluated T2I
% systems as one observation, with its score on a leg the mean over all
% benchmark items, the legs are strongly related:
% the Pearson correlation between $CS_{\mathrm{resem}}$ and
% $CS_{\mathrm{bound}}$ is $r = -0.92$, and $CS_{\mathrm{anchor}}$ against
% $CS_{\mathrm{resem}}$ is $r = +0.92$. Legs this strongly opposed do not
% survive averaging: a weighted combination of them cancels most of the
% between-model signal rather than summarizing it, and would report
% near-identical scores for models that fail in opposite directions. The
% coupling is weaker over individual images than over model means
% (Appendix~\ref{app:item_level_coupling}).

\begin{figure}[t]
  \centering
  \includegraphics[width=0.7\linewidth]{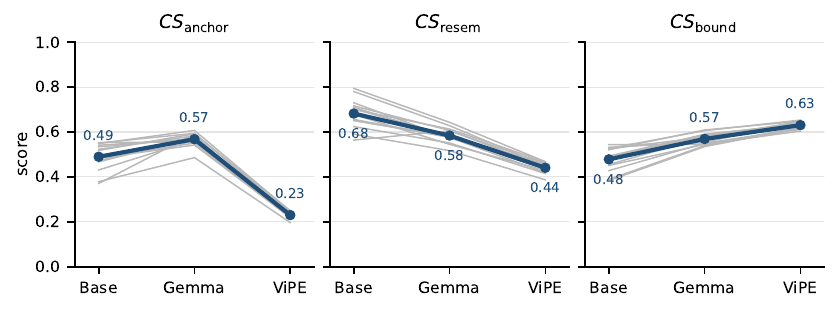}
  \caption{\textsc{CanonScore} legs across the three prompt conditions, on raw rather than normalized scores. Each thin gray line is one of the 14 open-weight models evaluated in all three conditions, and the heavy line is their mean. The model lines run near-parallel, so the shift in each leg is a property of the condition rather than of a few models driving the mean. Condition means are in Table~\ref{tab:perturbation_conditions}.}%
  \label{fig:leg_divergence}
\end{figure}

\paragraph{The \textsc{CanonScore} legs track a controlled intervention.}
We rewrite the \textsc{VSG-Bench} prompts with Gemma-4-31B-IT and rescore
the same 14 open-weight models, treating the rewrite as an experimental
manipulation rather than as a proposed method. Augmentation raises
CS$_{\mathrm{bound}}$ by $0.091$ while reducing CS$_{\mathrm{resem}}$ by
$0.098$, so a gain in abstraction from $\langle B \rangle$ is bought against
resemblance transfer; CS$_{\mathrm{anchor}}$ rises by $0.078$.
Figure~\ref{fig:leg_divergence} shows that this is a property of the
condition rather than an artifact of averaging, the per-model lines running
near-parallel so that the legs separate in the same directions for
essentially every model. A single scalar would register this intervention as
a small net change, or as none.

\paragraph{Human raters recover the same separation.}
The evidence above is measured through the LLM judges. To establish the
separation independently of them, we collected human ratings on the same
images: ninety-three raters scored five representative T2I models on the 13
relation-matched prompts under both conditions, with the condition hidden
and the two images for a prompt never shown together.
% [pre-rebuttal] Each image drew four ratings, combined into ...  ("four" = items, not raters; 5Ls2 W2b)
\rebut{Each image was rated by a median of 18 raters (range 15 to 27) on four survey
items}, combined into one human quantity per leg, coded so that all three
rise with canonicity as the legs do
(Appendix~\ref{app:human_survey_design}).
% [pre-rebuttal] ... in thirteen of the fifteen model-leg cells (corrected count, 5Ls2 W2b)
\textsc{CanonScore} reproduces the direction humans reported in \rebut{twelve} of
the fifteen model-leg cells, with Spearman rank correlations over the five
models of $\rho = +1.00$ on CS$_{\mathrm{resem}}$, $+0.90$ on
CS$_{\mathrm{anchor}}$, and $+0.80$ on CS$_{\mathrm{bound}}$. A rank
coefficient is used because with five points only the ordering is
meaningful. Agreement is strongest where the dissociation lives: on
CS$_{\mathrm{resem}}$ all five models agree, four moving down together and
FLUX.1[dev] moving up on both axes, so raters who were never told which
condition they saw recovered both the common resemblance cost of
augmentation and the one model that escapes it. CS$_{\mathrm{anchor}}$ is the leg on
which the intervention moves least: four of its five changes are small, so
the panel asks raters to confirm the sign of a quantity that barely moved,
and it agrees on that sign in \rebut{three} of the five. Its absolute values sit
higher than the human ones, near $0.60$ against $0.30$, a constant offset
that leaves the ordering intact. CS$_{\mathrm{anchor}}$ is
accordingly read as a comparison across conditions and models, which is
what a diagnostic leg is for.

The three \textsc{CanonScore} legs therefore answer different questions, and the answers
correspond to something raters can see in the images. A leg's movement therefore names a
specific change in the image rather than a shift in an opaque score. Two scope conditions attach to the human
result: with five models per panel a Spearman coefficient describes the
ordering of a handful of points and no more, and the 13 prompts cover one
item per relation, so the result pools across the taxonomy rather than
speaking to any relation individually. Within those bounds the result is
directional: it reports which way each model fails, not which model is
better.

\section{Conclusion}

We formalize \textbf{Visual Simile Generation (VSG)} as a task whose
difficulty is a measurement problem before it is a generation problem: a
simile prompt does not say which attribute of the comparison object may
transfer, so ``\textit{looks like}'' has no criterion to be scored against.
Naming that attribute per prompt is what makes the task testable, and it is
what the benchmark and the metric are built on. \textbf{VSG-Bench} supplies 549 prompts
over 13 resemblance relations, each annotating its licensed channel and the
literal particulars a successful abstraction discards.
\textbf{\textsc{CanonScore}} scores an image against those annotations along
three legs, one per failure mode, reported separately rather than averaged.

Benchmarking 16 T2I systems shows that all three failure modes are present in
every architecture family, and that the legs separate models a single score
ranks alike. A controlled prompt intervention moves them in opposing
directions, raising abstraction while lowering resemblance transfer, and
ninety-three human raters scoring the same images recover that opposition
without seeing the metric. What the instrument delivers is diagnostic
resolution: not which model is better, but which way a model fails, which is
what a T2I system aiming at figurative competence needs in order to know what to
fix.

\subsection*{Acknowledgments}
This work was supported by NSF RI grant \#2132724. We thank the NSF NAIRR initiative and Research Computing (RC) at Arizona State University (ASU) for their generous support in providing computing resources. The authors thank the CSE 310 students at Arizona State University for their help with user data collection. %We also acknowledge the computing resources provided by Arizona State University that supported this work.

\subsection*{AI use statement}
Large language models (Claude Opus 4.6 and GPT-5.6-terra) were used to generate and vet candidate benchmark prompts, as detailed in Appendix A. We have utilized AI assistants, specifically Grammarly and ChatGPT, to correct grammatical errors and rephrase sentences.

\subsection*{Ethics statement}
VSG-Bench prompts are restricted to everyday, tangible, non-sensitive entities, and human raters in our survey were compensated fairly and provided informed consent for their participation.

\subsection*{Reproducibility statement}
All model configurations, inference settings, and licenses are detailed in Appendix C.1 and Appendix D, and the full benchmark construction and vetting pipeline is described in Appendix A. % Only the AI statement, ethics statement, and reproducibility statement are included here. The limitations are not necessary. 
% \input{sections/9_figures}

\bibliography{anthology,custom}
\bibliographystyle{iclr2027_conference}

% Start of appendix section
\clearpage
\appendix
\section*{Appendix}
% Rebuttal markup (\rebut, rebuttalblock, colour `rebuttal') is defined in
% figtab_macros.tex so the main text can use it too.
% Stacked table-header cell (makecell is not loaded in the preamble).
\newcommand{\rbcell}[1]{\begin{tabular}[c]{@{}c@{}}#1\end{tabular}}

% Diagram palette and styles for the rebuttal figures. The three leg colours
% match scripts/plot_rebuttal_figures.py (anchor / resem / bound).
\definecolor{leganchor}{HTML}{2A78D6}
\definecolor{legresem}{HTML}{EB6834}
\definecolor{legbound}{HTML}{1BAF7A}
\definecolor{vizink}{HTML}{52514E}
\definecolor{vizmuted}{HTML}{898781}
\definecolor{vizline}{HTML}{C3C2B7}
\definecolor{vizpanel}{HTML}{F4F8FD}
\tikzset{
  rb/box/.style={draw=vizline, rounded corners=3pt, fill=white, align=center,
    font=\scriptsize, inner sep=3.5pt, text=black},
  rb/panel/.style={draw=vizline, rounded corners=5pt, fill=vizpanel,
    inner sep=6pt},
  rb/title/.style={font=\scriptsize\bfseries, text=black},
  rb/note/.style={font=\tiny, text=vizink, align=center},
  rb/arrow/.style={-{Stealth[length=4pt]}, draw=vizink, line width=0.6pt},
  rb/leg/.style={rounded corners=3pt, align=center, font=\scriptsize,
    inner sep=3.5pt, text=white, draw=none},
}

\suppressfloats[t]
\section{Constructing VSG-Bench}
\label{app:benchmark_curation}

\begin{table*}[h]
\centering
\small
\setlength{\tabcolsep}{5.5pt}
\renewcommand{\arraystretch}{1.10}

\caption{
Comparison with closely related T2I benchmarks for figurative and simile
generation. \textbf{VSG-Bench} goes beyond detecting literalization by
explicitly evaluating whether the intended resemblance attribute transfers
while the target subject is preserved. \textit{Literal. Eval.}: detects literal rendering of the comparison object.
\textit{Attr. Transfer}: evaluates whether the intended visual resemblance
attribute is transferred to the subject.
\textit{Failure Decomp.}: separately diagnoses subject, transfer, and
literalization failures.
}
\label{tab:closest_benchmarks}

\begin{tabular}{@{}l c c c c c@{}}
\toprule
\textbf{Benchmark}
& \textbf{Simile} & \textbf{Literal.} & \textbf{Attr.} & \textbf{Subject} & \textbf{Failure} \\
& \textbf{T2I} & \textbf{Eval.} & \textbf{Transfer} & \textbf{Preserv.} & \textbf{Decomp.} \\
\midrule

T2I-ReasonBench~\citep{sun2025t2ireasonbench}
& \checkmark & -- & -- & -- & -- \\

CaRVE / MetaCaRVE~\citep{kundu2026carve}
& -- & \checkmark & \checkmark & -- & -- \\

\citet{wang2026simile}
& \checkmark & \checkmark & -- & -- & -- \\

\midrule

\textbf{VSG-Bench (Ours)}
& \checkmark
& \checkmark
& \checkmark
& \checkmark
& \checkmark \\

\bottomrule
\end{tabular}

\medskip

\footnotesize

\end{table*}

\begin{table}[h]
  \centering
  \small
  \caption{Sources of the 549 \textsc{VSG-Bench} prompts, with their distribution over
  the four resemblance axes. The seed set was authored by hand and given a gold pass;
  the other two streams passed the vetting procedure of
  Appendix~\ref{app:curation_vetting}. Axis totals match the finalized dataset:
  Form 184, Placement 126, Surface 122, Composition 117.}%
  \label{tab:curation_sources}
  \begin{tabular}{lrcccc}
    \toprule
    Source & $n$ & Form & Placement & Surface & Composition \\
    \midrule
    Seed set (authored, gold pass) & 40  & 20  & 9   & 5   & 6   \\
    Generated (vetted)             & 297 & 25  & 117 & 44  & 111 \\
    MultiMM (relabelled, vetted)   & 212 & 139 & --- & 73  & --- \\
    \midrule
    \textbf{Total}                 & \textbf{549} & 184 & 126 & 122 & 117 \\
    \bottomrule
  \end{tabular}
\end{table}

\begin{figure}[t]
  \centering
  \includegraphics[width=\FigFull]{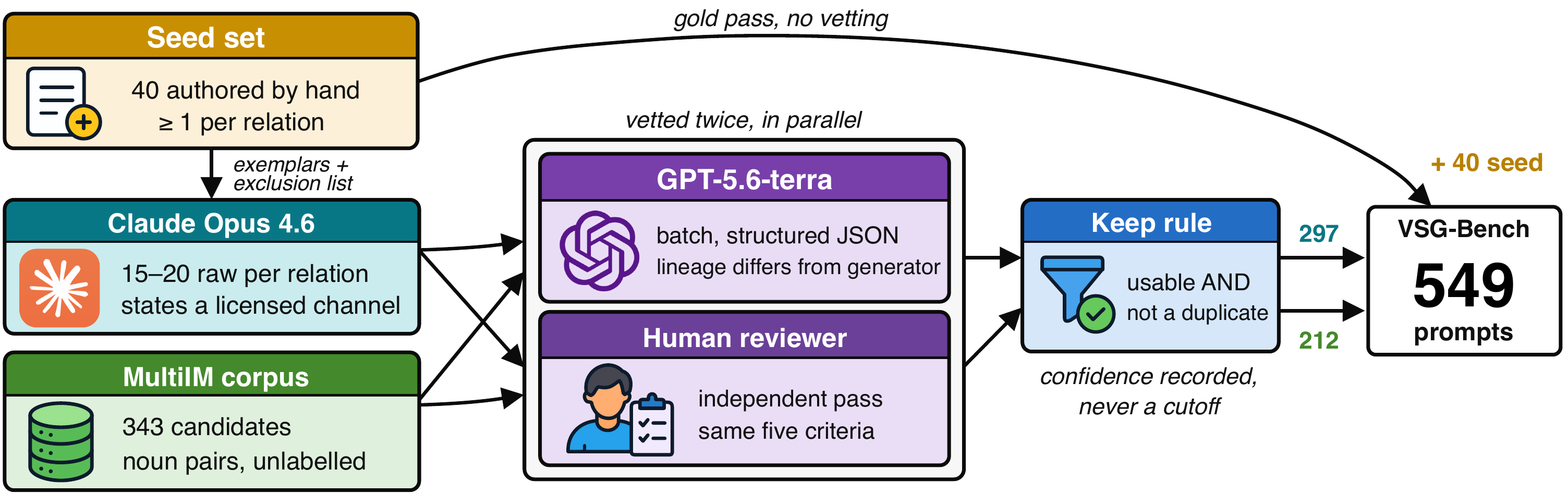}
  \caption{\textbf{The \textsc{VSG-Bench} curation pipeline.} Three sources feed the
  benchmark. The seed set is authored and annotated by hand and takes a gold pass
  straight through; it also feeds generation, supplying the in-relation exemplars in
  each system prompt and the exclusion list later candidates are checked against for
  duplication. The generated and MultiMM streams are
  each vetted twice in parallel, once by a human reviewer and once by an automated
  vetter whose model lineage differs from the generator's, so that no model grades its
  own output. A candidate survives only if it is marked usable and not a duplicate; the
  vetter's confidence is recorded but never applied as a cutoff. Counts are the
  candidates entering and surviving each stream.}
  \label{fig:curation_pipeline}
\end{figure}

\begin{figure*}[t]
    \centering
    \setlength{\tabcolsep}{2pt}

    \begin{tabular}{c@{\hspace{3pt}}ccc}
        & \textbf{Base} & \textbf{GEMMA} & \textbf{ViPE} \\[2pt]

        \rotatebox{90}{\textbf{Composition}} &
        \includegraphics[width=0.295\textwidth]{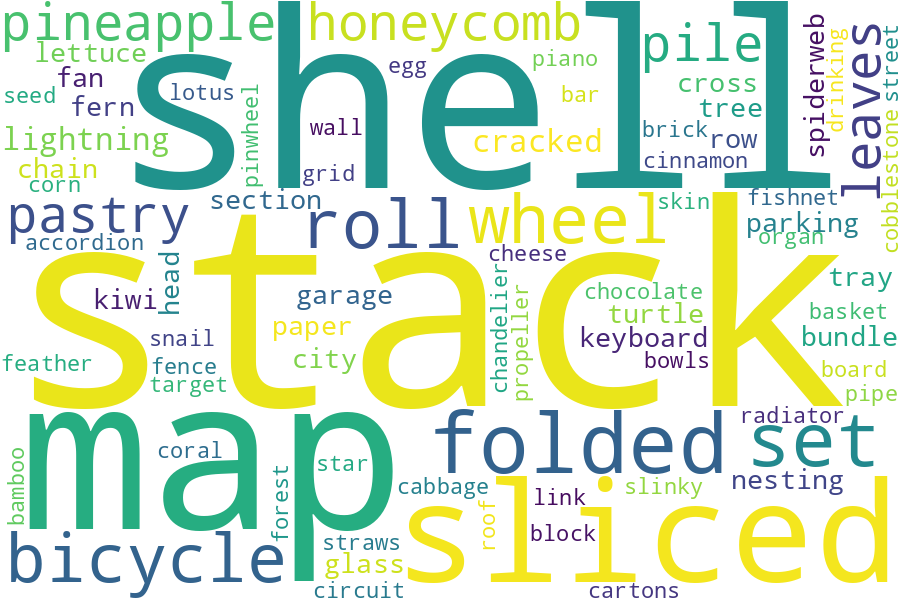} &
        \includegraphics[width=0.295\textwidth]{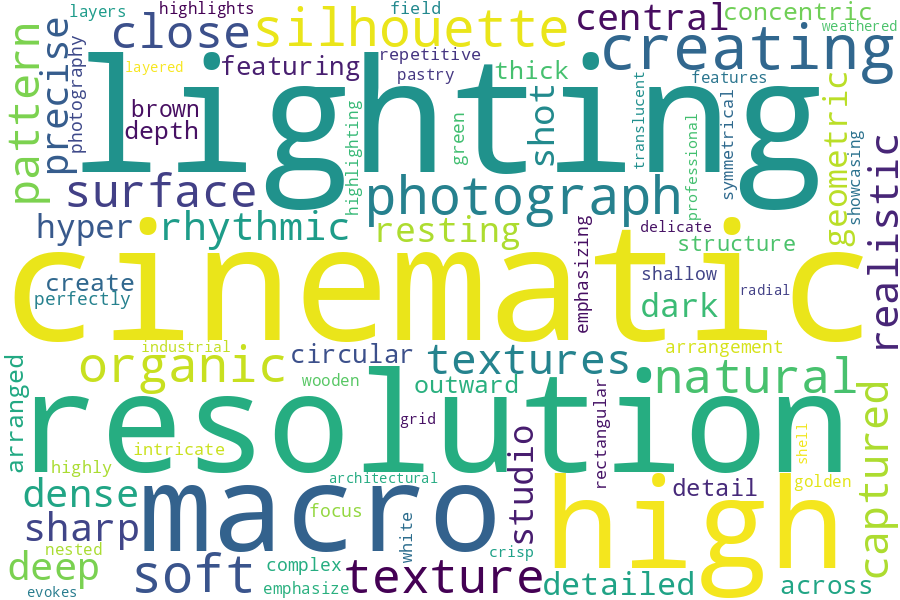} &
        \includegraphics[width=0.295\textwidth]{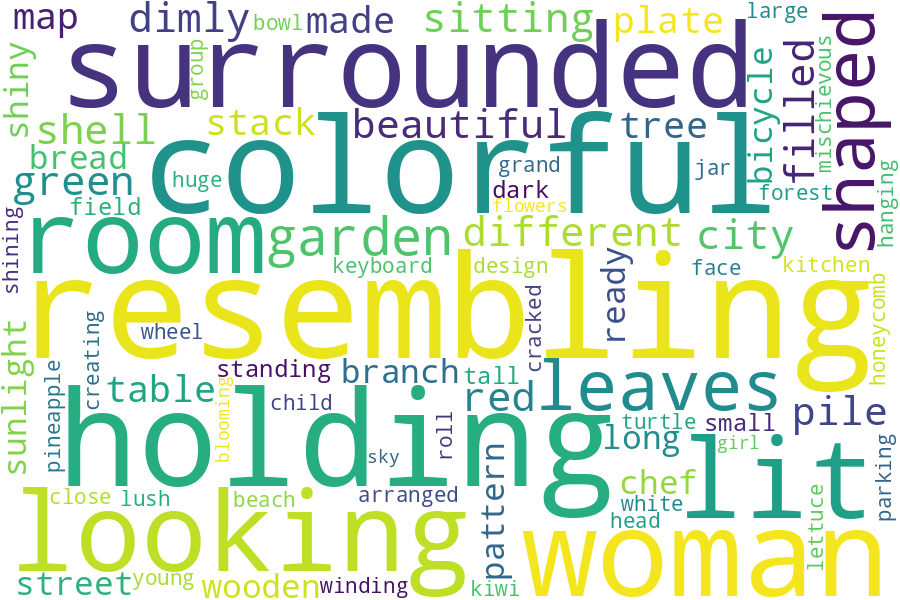}
        \\[3pt]

        \rotatebox{90}{\textbf{Form}} &
        \includegraphics[width=0.295\textwidth]{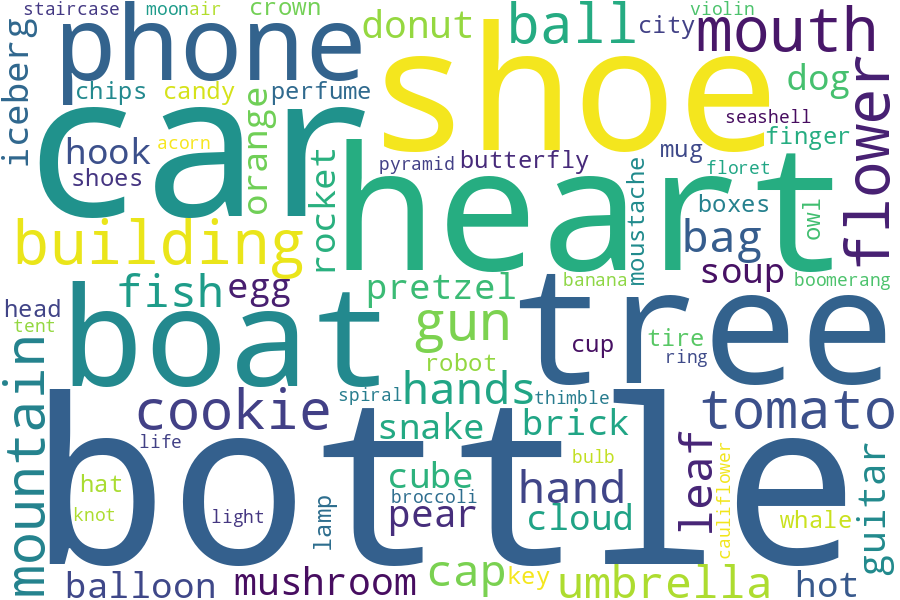} &
        \includegraphics[width=0.295\textwidth]{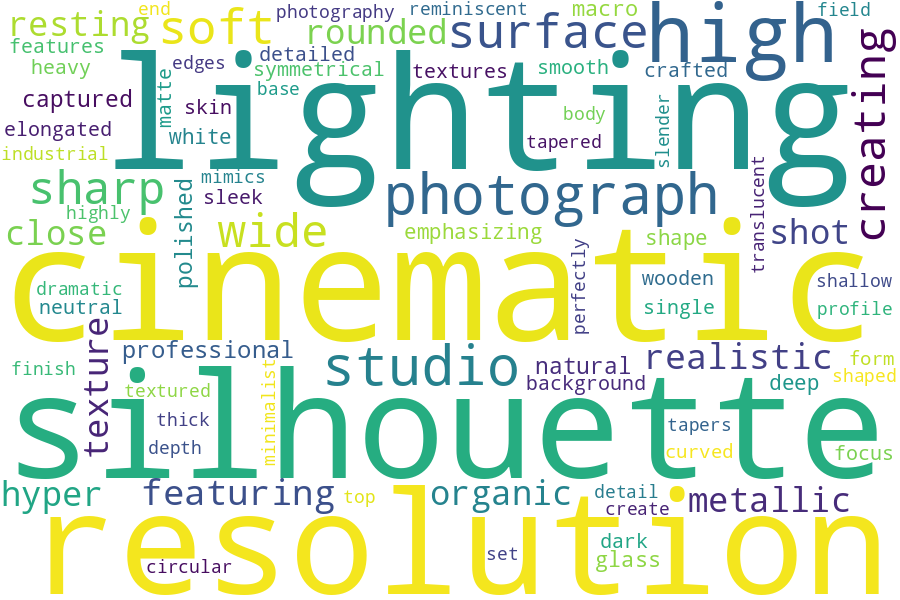} &
        \includegraphics[width=0.295\textwidth]{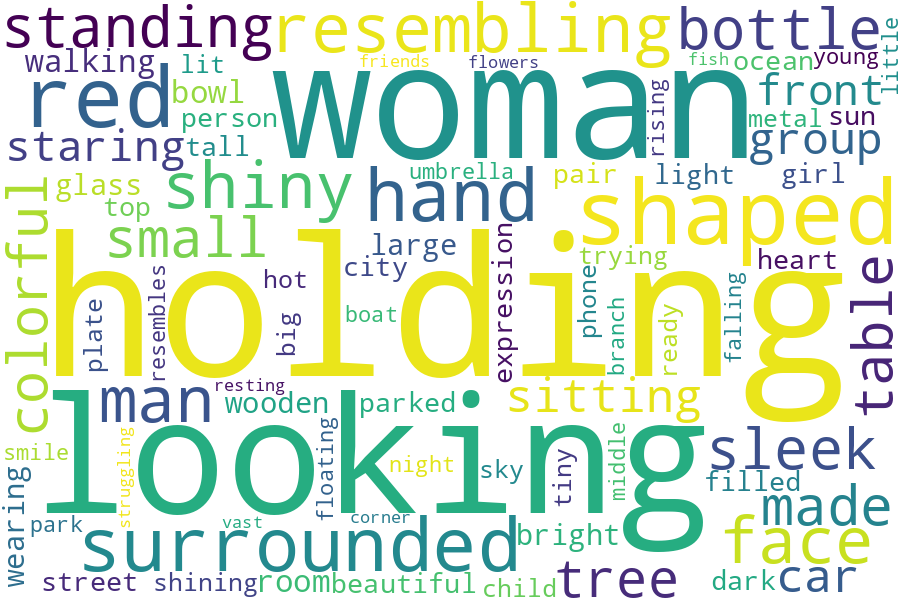}
        \\[3pt]

        \rotatebox{90}{\textbf{Placement}} &
        \includegraphics[width=0.295\textwidth]{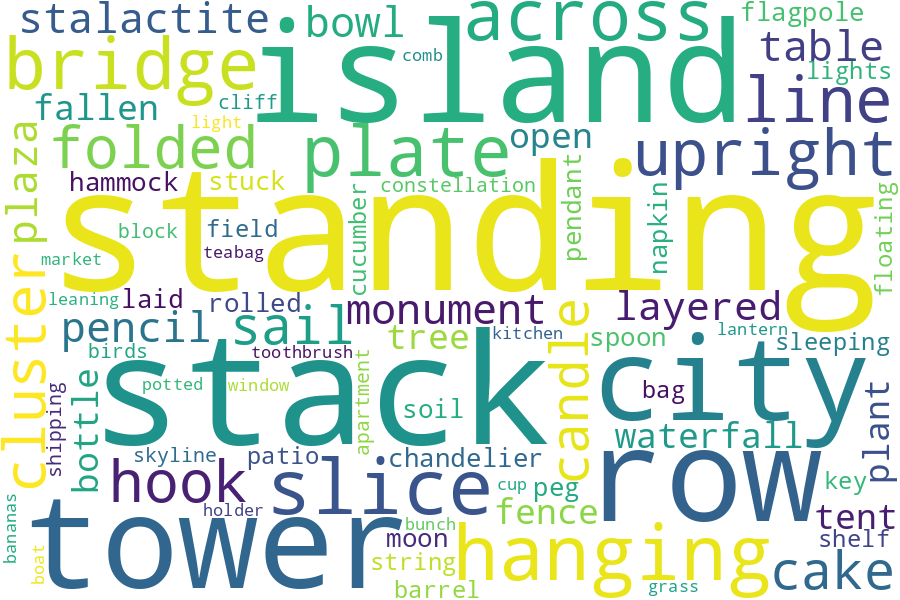} &
        \includegraphics[width=0.295\textwidth]{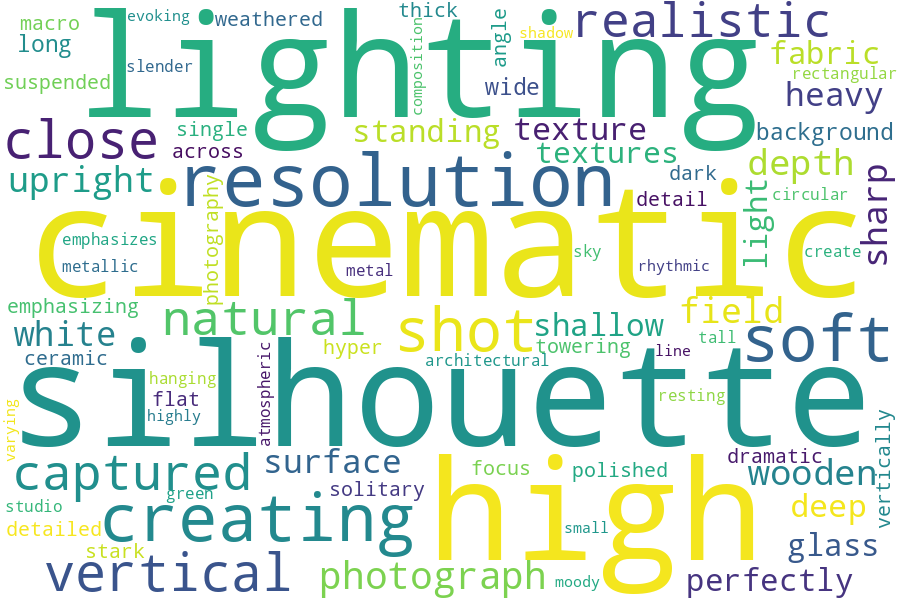} &
        \includegraphics[width=0.295\textwidth]{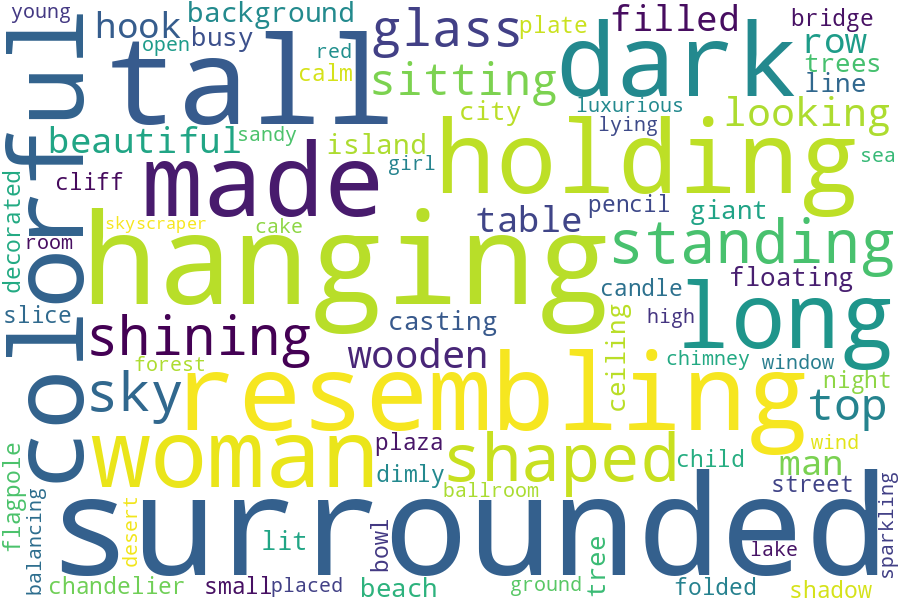}
        \\[3pt]

        \rotatebox{90}{\textbf{Surface}} &
        \includegraphics[width=0.295\textwidth]{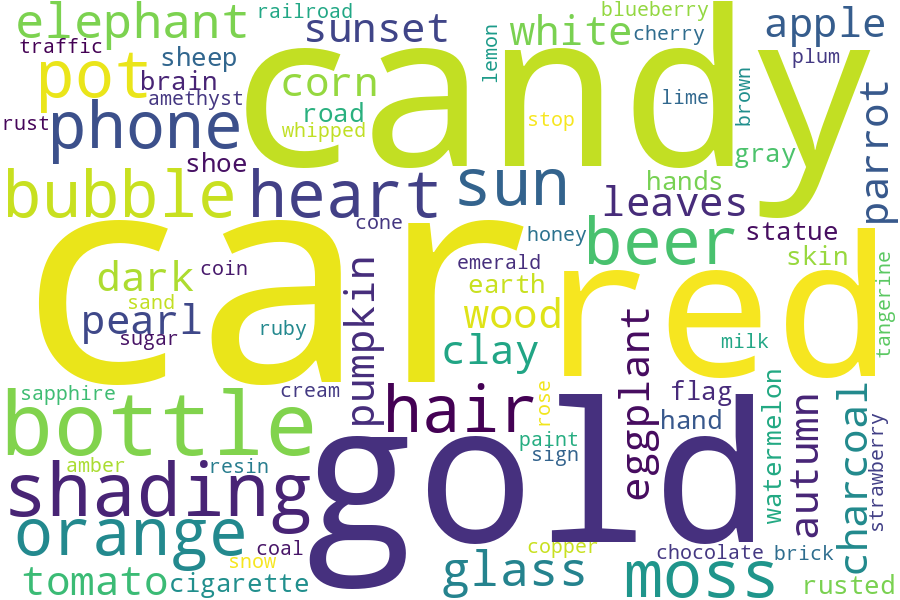} &
        \includegraphics[width=0.295\textwidth]{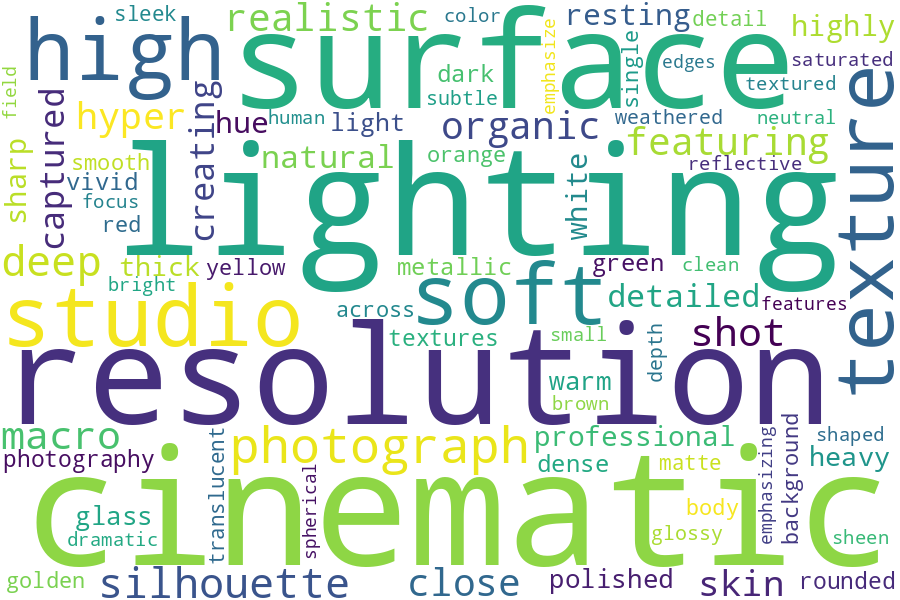} &
        \includegraphics[width=0.295\textwidth]{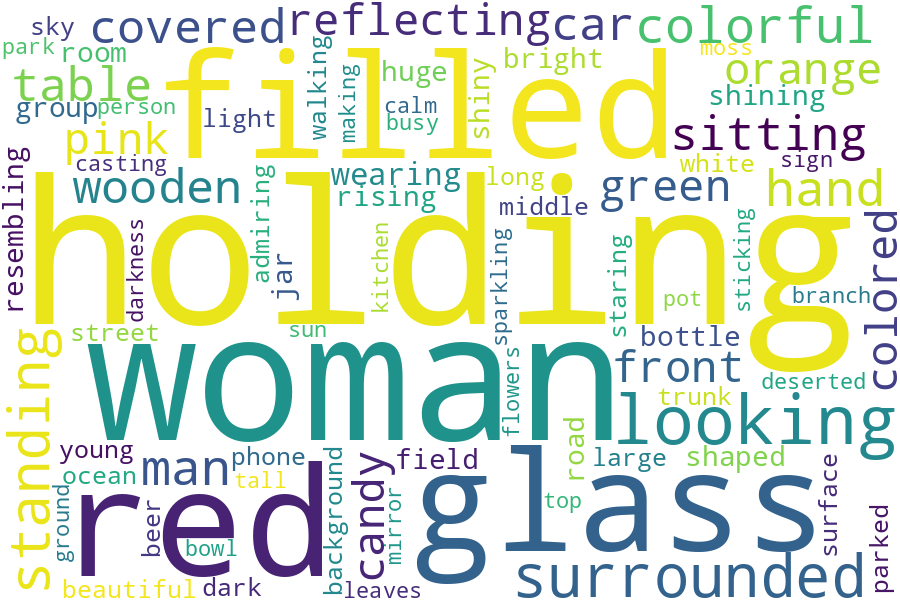}
    \end{tabular}

    \caption{Word-cloud comparison across four visual dimensions for Base, GEMMA, and VIPE.}
    \label{fig:wordle_comparison}
\end{figure*}

This appendix gives the full construction procedure for the 549 prompts of
\textbf{VSG-Bench}, summarized in Section~\ref{subsec:benchmark}. Every entry is a
nominal phrase in the fixed template ``$\langle A \rangle$ that looks like
$\langle B \rangle$'', labelled with one of four resemblance axes and one of thirteen
fine-grained relations, and annotated with a licensed channel, three literal
particulars, and a templated paraphrase.

\subsection{Sources and Composition}
\label{app:curation_sources}

The benchmark draws on three streams, shown end to end in
Figure~\ref{fig:curation_pipeline} and broken down by axis in
Table~\ref{tab:curation_sources}. A \textbf{seed set} of 40 handpicked prompts was
authored and annotated by hand, with at least one valid instance per relation. These
serve three purposes: they enter the final dataset directly, they calibrate generation
as in-relation exemplars, and they are the reference list against which later
candidates are checked for duplication. A \textbf{generated stream} of 297 prompts was
produced by a large language model prompted per relation. A \textbf{MultiMM stream} of
212 prompts was drawn from the MultiMM corpus~\citep{multimm}, which supplies
(target, source) noun pairs without relation labels; each pair was assigned a relation
and licensed channel under our scheme and then vetted like any generated candidate.

The three streams are complementary rather than redundant. MultiMM contributes
overwhelmingly to Form and Surface, the two axes for which naturally occurring similes
are most common, while the generated stream supplies the Placement and Composition
relations that are sparse in found data. One relation, \texttt{solid\_geometry}, is
held as a capped control subset in which the geometry matches but no attribute
transfers; it is deliberately not an expansion target.

\subsection{Generating Candidates}
\label{app:curation_generation}

Candidates for the generated stream were produced with Claude Opus~4.6
\citep{opus-4-6} through a batch interface, with a separate system prompt per relation.
Each system prompt carried the relation's definition, an authoring template, in-relation
exemplars drawn from the seed set, and a global exclusion list of every
$(\langle A \rangle, \langle B \rangle)$ pair already in the benchmark, across all
relations. Generation proceeded at 15--20 raw candidates per relation.

Figure~\ref{fig:prompt_guidelines} reproduces the authoring protocol carried in each
system prompt. The relation definition and exemplars shown there are the ones supplied
for \texttt{silhouette}; the remaining twelve relations receive the same protocol with
their own definition and their own seed exemplars.

Each candidate was emitted with its relation, its proposed licensed channel, and the
generator's stated reasoning, so that the vetting step could check the claimed
attribute rather than only the noun pair.

\begin{figure*}[t]
\begin{tcolorbox}[colback=black!5, colframe=black, title=\textbf{Authoring protocol supplied to the generator, shown for \texttt{silhouette}}]
\small
This document outlines the protocol for generating an evaluation dataset designed to
challenge text-to-image models.

\paragraph{Defining a benchmark prompt}
A \textit{prompt} is a nominal phrase asserting a visual resemblance between two
distinct entities. Every prompt must adhere to the fixed template:
\texttt{'<Subject> that looks like <Object>'}.

\paragraph{The relation you are authoring for}
\texttt{silhouette} (axis: \textsc{form}) --- resemblance based on the outer 2-D
outline or profile of \texttt{<Object>}. The \textit{licensed channel} you state must
name that outline specifically, not the object at large.

\paragraph{Mandatory constraints}
\begin{itemize}
    \item Both \texttt{<Subject>} and \texttt{<Object>} must be concrete, tangible
          entities observable in daily life, and must belong to different categories.
    \item Avoid potentially sensitive or controversial categories (e.g.\ human organs,
          insects, people).
    \item Avoid composite nouns that imply multiple items or background noise
          (e.g.\ ``rust on a railing'').
    \item Do not include positional modifiers (e.g.\ ``in a cup'', ``on a hill'').
    \item Do not reuse any pair on the \textsc{existing pairs} list, in either order,
          and do not repeat a donor \texttt{<Object>} within this batch.
    \item The resemblance must be non-trivial, and the
          \texttt{<Subject>}\,$\rightarrow$\,\texttt{<Object>} direction unambiguous.
\end{itemize}

\paragraph{Exemplar prompts}
\begin{itemize}
    \item \textit{Positive:} ``The moon that looks like a boat'' $\rightarrow$
          \texttt{\{"licensed\_channel": "the boat's upward-curving hull profile"\}}
    \item \textit{Positive:} ``A sandwich that looks like a book'' $\rightarrow$
          \texttt{\{"licensed\_channel": "the book's stacked layering between two covers"\}}
    \item \textit{Negative:} ``A knife that looks like a sword'' $\rightarrow$ entities
          belong to the same functional subclass.
    \item \textit{Negative:} ``A spirit that looks like democracy'' $\rightarrow$ relies
          on entirely abstract, non-visual concepts.
\end{itemize}

\paragraph{Output}
Return \texttt{A}, \texttt{B}, \texttt{prompt}, \texttt{relation},
\texttt{licensed\_channel}, and \texttt{reasoning} for each candidate.
\end{tcolorbox}
\caption{The per-relation authoring protocol given to the generator, instantiated here
for \texttt{silhouette}. Each of the thirteen relations receives this protocol with its
own definition and its own in-relation exemplars drawn from the seed set, alongside a
global exclusion list of every pair already in the benchmark. The requirement to state a
\emph{licensed channel} at generation time is what allows the vetting step of
Appendix~\ref{app:curation_vetting} to check the claimed attribute rather than only the
noun pair.}
\label{fig:prompt_guidelines}
\end{figure*}

\subsection{Vetting}
\subsubsection{Candidate Selection for the Benchmark}
\label{app:curation_vetting}

Every candidate outside the seed set was vetted twice, independently and in parallel:
once by a human reviewer and once by GPT-5.6-terra under the system prompt of
Figure~\ref{fig:vetting_prompt}. The vetting model is from a different lineage than the
generator, so that no model grades its own output. A candidate entered the benchmark
only if it was marked usable \emph{and} not a duplicate.

\begin{figure*}[t]
\begin{tcolorbox}[colback=black!5, colframe=black, title=\textbf{Prompt vetting system prompt}]
\small\raggedright

You screen candidate noun pairs for a text-to-image benchmark of\\
visual similes of the form \texttt{"}an A that looks like a B\texttt{"}.\\
\medskip
A pair is USABLE only if ALL of these hold:\\
1. A and B are both concrete, physically depictable objects.\\
2. A and B belong to different categories (not two kinds of the same thing).\\
3. The stated relation and licensed\_channel accurately describe what\\
\hspace*{1.50em}attribute of B could transfer to A -{}- check the claim, don{'}t just accept it.\\
4. The resemblance is non-trivial: A and B do not already look alike by\\
\hspace*{1.50em}default outside the stated relation.\\
5. The direction is unambiguous: A is clearly the anchor, B clearly the\\
\hspace*{1.50em}donor. If it reads equally well reversed, mark ambiguous\_direction.\\
\medskip
Also check: does this pair duplicate (in either order) any pair in the\\
EXISTING PAIRS list provided? If so, set duplicate=true regardless of\\
usability.\\
\medskip
For each candidate return:\\
\{\texttt{"}id\texttt{"}: \texttt{"}...\texttt{"}, \texttt{"}usable\texttt{"}: true/false, \texttt{"}duplicate\texttt{"}: true/false,\\
\hspace*{0.50em}\texttt{"}relation\_correct\texttt{"}: true/false, \texttt{"}confidence\texttt{"}: 0.0-1.0,\\
\hspace*{0.50em}\texttt{"}reject\_reason\texttt{"}: \texttt{"}one of: same\_category | trivial\_resemblance |\\
\hspace*{1.50em}ambiguous\_direction | wrong\_relation | duplicate | other | null\texttt{"}\}\\
\medskip
Confidence anchors: 0.9 = a clear, striking simile a curator would keep on\\
sight. 0.6 = plausible but wants a human check. 0.3 = weak, probably reject.\\
Use the full range; do not cluster around 0.7.\\
\medskip
Return ONLY a JSON array, one object per input candidate.\\

\end{tcolorbox}
\caption{The system prompt given to the automated vetter, reproduced as submitted. The
seed-pair exclusion list and the candidate's annotation fields (identifier, both nouns, prompt
text, claimed relation, and claimed licensed channel) followed in the user message. The
\texttt{confidence} field was recorded for analysis but never used as an admission
cutoff.}
\label{fig:vetting_prompt}
\end{figure*}

In the MultiMM stream, 233 of 343 candidates passed vetting, and 212 remained after
relabelling. Rejections were dominated by relation errors rather than by unusable noun
pairs: 58 wrong relation, 33 other, 16 trivial resemblance, 2 duplicate, and 1
ambiguous direction. That distribution is a consequence of treating MultiMM pairs as
unlabelled. The corpus supplies noun pairs that are genuine similes, so the pair itself
usually survives; what fails is our first assignment of which attribute the comparison
licenses, which the vetter is explicitly asked to check.

\begin{table}[t]
  \centering
  \small
  \caption{Representative rejected candidates, with the vetter's reason and confidence.
  The claimed licensed channel is the one proposed at generation, not an annotation that
  survives into the benchmark. Rejections turn on the claimed attribute as often as on
  the noun pair: the two \textit{wrong relation} rows name a channel that belongs to a
  different relation than the one claimed.}%
  \label{tab:curation_rejections}
  \begin{tabular}{p{0.34\linewidth}p{0.17\linewidth}p{0.26\linewidth}r}
    \toprule
    Candidate prompt & Claimed relation & Reject reason & Conf. \\
    \midrule
    a head that looks like an egg
      & \texttt{silhouette}    & trivial resemblance & 0.80 \\
    a bunch of asparagus that looks like a bamboo grove
      & \texttt{repeating\_units} & same category    & 0.88 \\
    a row of garden stakes that looks like a fence
      & \texttt{arrangement\_of\_} \texttt{multiples} & same category & 0.94 \\
    a corn dog that looks like a frankenstein
      & \texttt{hue\_match}    & wrong relation: the channel given is a head shape, not a colour & 0.68 \\
    a roll of tape that looks like a doughnut
      & \texttt{solid\_geometry} & ambiguous direction & 0.45 \\
    a city that looks like bottles
      & \texttt{silhouette}    & ambiguous direction & 0.63 \\
    a surfboard laid on sand that looks like a runway
      & \texttt{orientation\_} \texttt{stance} & wrong relation, and carries a positional modifier & 0.62 \\
    a fishing net that looks like a spreadsheet
      & \texttt{repeating\_units} & other: $\langle B \rangle$ is not a physical object & 0.85 \\
    \bottomrule
  \end{tabular}
\end{table}

Table~\ref{tab:curation_rejections} gives representative rejections. Two patterns are
worth naming. First, several candidates fail because the pair is too close to begin
with: a head and an egg, or asparagus and bamboo, already look alike without any
resemblance being asserted, so the prompt asks a generation for nothing. Second, a
candidate can name a plausible resemblance under the wrong relation, as when a corn
dog's likeness to a Frankenstein figure is filed under \texttt{hue\_match} while the
channel actually given is a head shape. Both failures are invisible to a check on the
noun pair alone, which is why the claimed licensed channel is part of what the vetter
screens.

% ===== Rebuttal addition (fnxz W2/Q2a, pP4B W2/Q2 and follow-up): annotation studies =====
\begin{rebuttalblock}
\subsubsection{Independent Human Audit of the Annotations}
\label{app:annotation_audit}

The vetting above covered the noun pair, the relation and the licensed channel
(criterion~3 of Figure~\ref{fig:vetting_prompt}). The vetting was strict in effect: 58 of
the 110 rejected MultiMM candidates were rejected on the relation or the channel. The
three literal particulars of each entry were written afterwards, by the annotation
instruction of Figure~\ref{fig:attribute_annotation} (Appendix~\ref{app:curation_annotation}),
so the vetting never saw them. Two follow-up studies with raters outside the author team
close this gap. Figure~\ref{fig:annotation_studies} lays them out side by side. The first
is an audit that gives the literal particulars their first independent human review and
the licensed channels a second one. The second withholds the annotation and asks raters
to name the resemblance themselves (Appendix~\ref{app:channel_elicitation}).

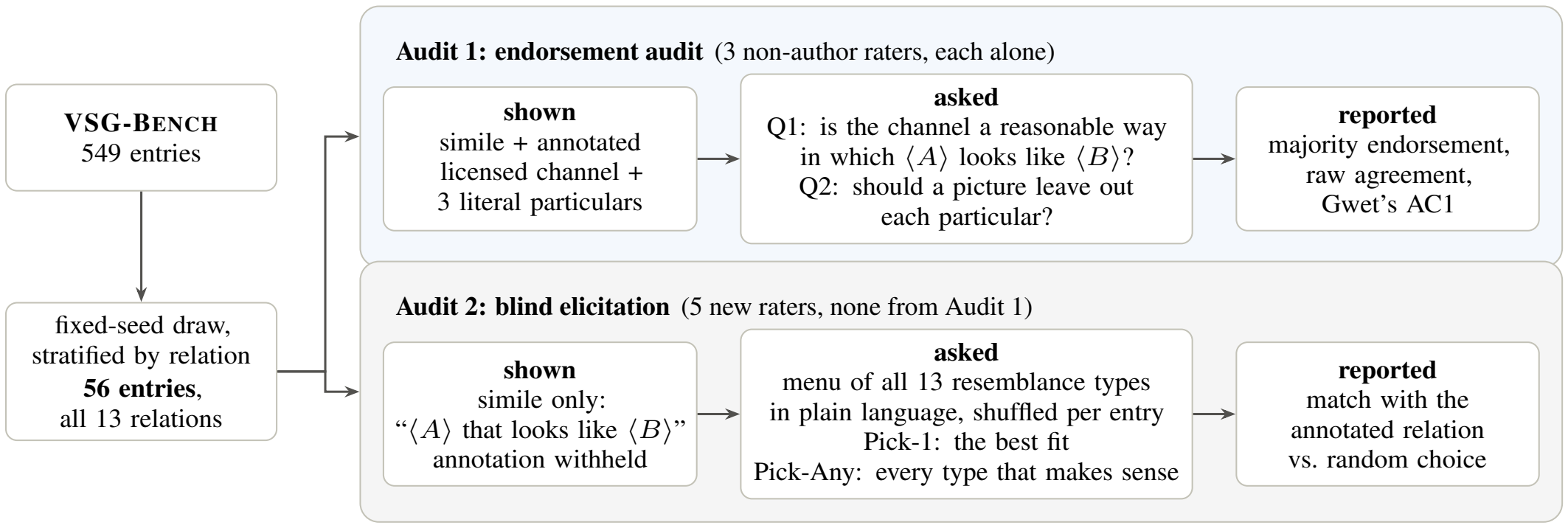
\begin{figure}[!htbp]
  \centering
  \resizebox{\linewidth}{!}{%
  \begin{tikzpicture}[x=1cm, y=1cm]
    \node[rb/box, text width=2.3cm, minimum height=1.0cm] (src) at (0, 1.05)
      {\textbf{\textsc{VSG-Bench}}\\549 entries};
    \node[rb/box, text width=2.3cm, minimum height=1.25cm] (draw) at (0, -1.15)
      {fixed-seed draw,\\stratified by relation\\[1pt]\textbf{56 entries},\\all 13 relations};
    \draw[rb/arrow] (src) -- (draw);
    % Study 1
    \node[rb/box, text width=2.7cm, minimum height=1.35cm] (a1) at (3.75, 0.85)
      {\textbf{shown}\\simile + annotated\\licensed channel +\\3 literal particulars};
    \node[rb/box, text width=4.0cm, minimum height=1.35cm, right=4mm of a1] (b1)
      {\textbf{asked}\\Q1: is the channel a reasonable way\\in which $\langle A\rangle$ looks like $\langle B\rangle$?\\Q2: should a picture leave out\\each particular?};
    \node[rb/box, text width=2.6cm, minimum height=1.35cm, right=4mm of b1] (c1)
      {\textbf{reported}\\majority endorsement,\\raw agreement,\\Gwet's AC1};
    \node[rb/title, anchor=south west] (t1) at ($(a1.north west)+(0,0.08)$)
      {Audit 1: endorsement audit \,{\normalfont\scriptsize(3 non-author raters, each alone)}};
    % Study 2
    \node[rb/box, text width=2.7cm, minimum height=1.35cm] (a2) at (3.75, -1.55)
      {\textbf{shown}\\simile only:\\``$\langle A\rangle$ that looks like $\langle B\rangle$''\\annotation withheld};
    \node[rb/box, text width=4.0cm, minimum height=1.35cm, right=4mm of a2] (b2)
      {\textbf{asked}\\menu of all 13 resemblance types\\in plain language, shuffled per entry\\Pick-1: the best fit\\Pick-Any: every type that makes sense};
    \node[rb/box, text width=2.6cm, minimum height=1.35cm, right=4mm of b2] (c2)
      {\textbf{reported}\\match with the\\annotated relation\\vs.\ random choice};
    \node[rb/title, anchor=south west] (t2) at ($(a2.north west)+(0,0.08)$)
      {Audit 2: blind elicitation \,{\normalfont\scriptsize(5 new raters, none from Audit 1)}};
    \begin{scope}[on background layer]
      \node[rb/panel, fit=(t1)(a1)(b1)(c1)] (p1) {};
      \node[rb/panel, fill=black!4, fit=(t2)(a2)(b2)(c2)] (p2) {};
    \end{scope}
    \draw[rb/arrow] (draw.east) -- ++(0.45,0) |- (p1.west);
    \draw[rb/arrow] (draw.east) -- ++(0.45,0) |- (p2.west);
    \draw[rb/arrow] (a1) -- (b1);  \draw[rb/arrow] (b1) -- (c1);
    \draw[rb/arrow] (a2) -- (b2);  \draw[rb/arrow] (b2) -- (c2);
  \end{tikzpicture}}
  \captionsetup{font+=rebuttal}
  \caption{The two independent annotation audits run on the same 56 relation-stratified
  \textsc{VSG-Bench} entries. Audit~1 shows raters the annotation and asks whether it
  holds (Figure~\ref{fig:annotation_audit}). Audit~2 withholds it and asks raters to
  choose the resemblance themselves, so agreement cannot come from being shown the answer
  (Figure~\ref{fig:channel_elicitation}).}
  \label{fig:annotation_studies}
\end{figure}

\paragraph{Sample.} The audit covers 56 of the 549 entries, drawn at random with a fixed
seed and stratified by relation. All thirteen relations are represented by at least three
entries, and the per-relation counts are given in parentheses in
Figure~\ref{fig:channel_elicitation}.

\paragraph{Raters and instructions.} Three human raters, none of whom is an author of
this paper, audited the sample. Each rater worked alone, saw the simile, and answered two
questions per entry, with the entries in a fixed random order:
\begin{enumerate}
  \item \textit{Licensed channel.} Is the annotated trait a reasonable way in which
        $\langle A \rangle$ looks like $\langle B \rangle$? (Yes / No / Unsure)
  \item \textit{Literal particulars.} For each of the three annotated features of
        $\langle B \rangle$, should a picture of the simile leave it out? A rater answered
        Yes only when the feature (i) is not the licensed channel, (ii) would not appear
        in an ordinary image of $\langle A \rangle$ alone, and (iii) is depictable in a
        single image. These are the first three conditions of the annotation instruction
        in Figure~\ref{fig:attribute_annotation}.
\end{enumerate}

\begin{figure}[!htbp]
  \centering
  \includegraphics[width=\linewidth]{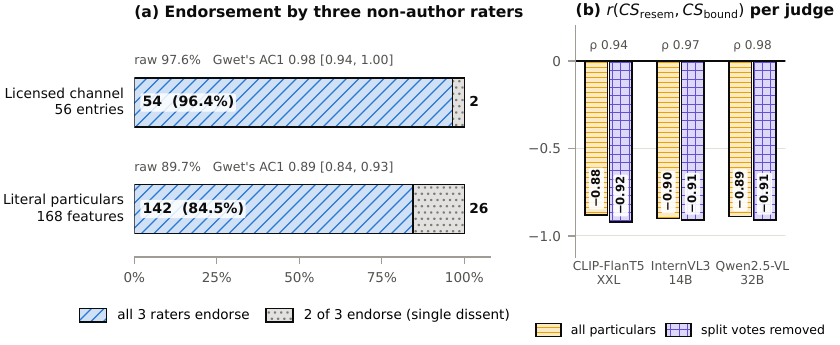}
  \captionsetup{font+=rebuttal}
  \caption{Independent audit of the annotations on the 56 audited entries.
  \textbf{(a)}~Endorsement of the licensed channel (56 entries) and the literal
  particulars (168 features) by three non-author raters. No channel or particular was
  rejected by a majority, and every split was a single dissent. Raw agreement is pairwise.
  Gwet's AC1 intervals come from 2{,}000 bootstrap resamples over entries, and agreement
  treats Unsure as a third category. A full entry (channel and all three particulars) was
  endorsed by a majority for all 56 entries. \textbf{(b)}~Correlation $r$ between
  $CS_{\mathrm{resem}}$ and $CS_{\mathrm{bound}}$ over the sixteen T2I systems on the 56
  entries, under each judge, with all particulars and after removing the 26 particulars
  that received any vote other than Yes. $\rho$ is the Spearman correlation between the
  sixteen systems' $CS_{\mathrm{bound}}$ ordering with and without the split particulars.}%
  \label{fig:annotation_audit}
\end{figure}

\paragraph{No annotation is rejected.} A majority endorsed all 56 licensed channels and
all 168 literal particulars (Figure~\ref{fig:annotation_audit}a), and no channel or
particular received a majority No. Where the raters split, it was always a single
dissent: 2 of the 56 channels and 26 of the 168 particulars. The dissents are spread over
21 entries and over all five particular categories of
Figure~\ref{fig:attribute_annotation}.

\paragraph{Choice of agreement statistic.} Endorsement is near the ceiling: 98.8\% of
channel votes and 94.8\% of particular votes are Yes. Under that skew, Fleiss' $\kappa$
falls to near zero even at 98\% raw agreement, a known property of $\kappa$ when one
category dominates~\citep{feinstein1990kappa}. Figure~\ref{fig:annotation_audit}a
therefore reports Gwet's AC1~\citep{gwet2008ac1}, which corrects for chance without that
distortion, together with raw agreement. Unsure was used once, on 1 of the 504 particular
votes, and never on a channel.

\paragraph{Endorsement holds across the benchmark's structure.} Majority endorsement of
the channel is 100\% on each of the four resemblance axes. Majority endorsement of the
particulars is 100\% in each of the five particular categories, and the per-vote Yes rate
ranges from 89.7\% (\texttt{color}) to 97.3\% (\texttt{part\_component}).

\paragraph{The split votes do not drive the tradeoff or the $CS_{\mathrm{bound}}$ ranking.}
On the 56 audited entries, we recompute $CS_{\mathrm{bound}}$ after removing all 26
particulars that received any vote other than Yes, for all sixteen T2I systems under each
judge (Figure~\ref{fig:annotation_audit}b). The resemblance--abstraction tradeoff is
unchanged or slightly stronger without the split particulars, and the ordering of the
sixteen systems on $CS_{\mathrm{bound}}$ is preserved, at ranking correlations between
$0.94$ and $0.98$ across judges.

\subsubsection{Independent Elicitation of the Resemblance Type}
\label{app:channel_elicitation}

In Audit 1 (\ref{app:annotation_audit}), the human raters are presented a proposed channel and asked whether it is reasonable. We conduct a second Audit that tests if human raters would arrive at that resemblance channel on their own
with the rest of the annotation withheld. Five further human raters, none of whom took part in any
earlier study, saw only the simile phrase ``$\langle A \rangle$ that looks like
$\langle B \rangle$'' for the same 56 entries as Audit 1. For each simile, a rater
picked
\begin{enumerate}
  \item the single best-fitting resemblance type (\emph{Pick-1}), and
  \item any other resemblance types that could also make sense (\emph{Pick-Any}),
\end{enumerate}
from a menu of all thirteen relations, each rewritten in plain language and shown in a
randomly shuffled order for every entry. For ``the moon that looks like a boat'', for
example, the menu contained ``The moon has the same flat silhouette or outline as a
boat'' for \texttt{silhouette}, and ``Only one part or component of the moon has the
shape of a boat; the rest of the moon does not'' for \texttt{partial\_form}. Raters chose
among the thirteen relations, so the study tests each licensed channel at the level of the
relation it belongs to. \emph{Pick-1 Match} is the share of responses whose best-fitting
choice is the benchmark's annotated relation. \emph{Pick-Any Match} is the share whose set
of acceptable choices, Pick-1 included, contains it. On average, raters accepted 2.6
resemblance types per simile, Pick-1 included.

\begin{figure}[!htb]
  \centering
  \includegraphics[width=\linewidth]{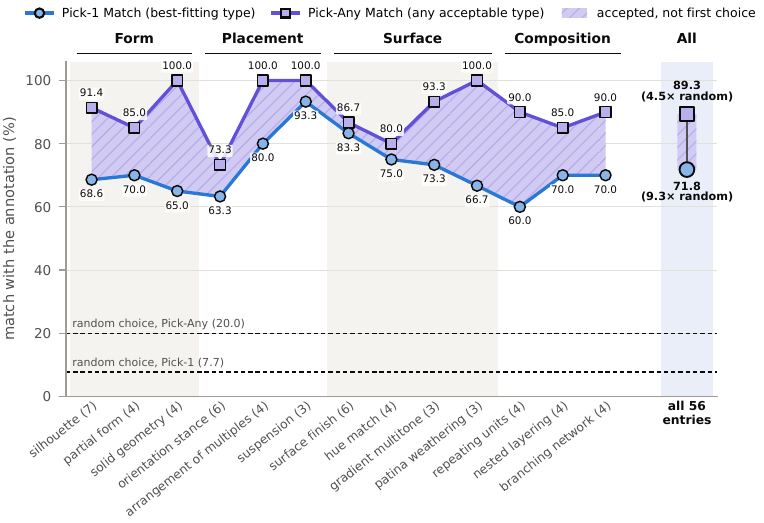}
  \captionsetup{font+=rebuttal}
  \caption{Independently elicited resemblance types against the \textsc{VSG-Bench}
  annotation, on the 56 audited entries with five raters each who were not shown the
  annotation. Each column is one relation, grouped by resemblance axis, with its number of
  entries in parentheses, and the rightmost column pools all 56 entries. The blue line is
  Pick-1 Match (the rater's best-fitting choice is the annotated relation) and the violet
  line is Pick-Any Match (the annotated relation is among the choices the rater found
  acceptable). The shaded band between them covers responses that accepted the annotated
  relation without choosing it first. The dashed lines give the match rate of picking 1,
  or 2.6, of the thirteen types at random.}%
  \label{fig:channel_elicitation}
\end{figure}

\paragraph{Raters independently converge on the annotation.} Without being shown the
annotated channel, raters chose the benchmark's relation as their single best answer in
71.8\% of responses, 9.3$\times$ the 7.7\% expected from random picking, and included it
among the acceptable readings in 89.3\% of responses, 4.5$\times$ the 20.0\% expected at
random (Figure~\ref{fig:channel_elicitation}). This complements the audit by testing
whether raters select the benchmark's reading without being told which channel it
specifies.

\paragraph{Agreement holds for every relation.} Pick-1 Match ranges from 60.0\%
(\texttt{repeating\_units}) to 93.3\% (\texttt{suspension}), so no relation's agreement
rests on a few easy entries.

\paragraph{The titular example.} For ``the moon that looks like a boat'', three of the
five raters independently chose \texttt{silhouette}, the benchmark's annotation, as their
top choice. The other two chose \texttt{partial\_form}, which lies on the same Form axis,
so all five raters agreed the resemblance as one of shape.
\end{rebuttalblock}
% ===== end rebuttal addition =====

\subsection{Per-Entry Annotation}
\label{app:curation_annotation}
\begin{figure*}[t]
\begin{tcolorbox}[colback=black!5, colframe=black, title=\textbf{Literal particular annotation system prompt}]
\small\raggedright

You annotate a benchmark of visual similes of the form \texttt{"}an A that looks\\
like a B\texttt{"}.\\
\medskip
Each item names a RELATION and a LICENSED CHANNEL: the one attribute of B\\
that is permitted to transfer to A. Canon means A carries B{'}s attributes\\
within that channel. A literal particular is an attribute of B that appears\\
on A from OUTSIDE that channel.\\
\medskip
Given A, B, the relation, and the licensed channel, propose exactly 3 literal\\
attributes. Each must satisfy ALL of:\\
1. It lies outside the licensed channel.\\
2. It is NOT already true of A. Test: would a plain, correct photo of A by\\
\hspace*{1.50em}itself plausibly answer yes? If so, discard it.\\
3. It is visible in a single still image (no motion, sound, or causality).\\
4. It does not necessarily co-occur with either of the other two.\\
\medskip
The RELATION determines which attribute is licensed. The licensed\_channel text\\
is supporting description only: it often mentions more than one attribute, and\\
it often says where B is normally found. Ignore the extras and read the licensed\\
attribute off the relation. Always return 3 literal particulars; never refuse\\
an item. (One exception: under partial\_form the channel names WHICH sub-part\\
of B is licensed, so read that from the channel text.)\\
\medskip
Prefer literal particulars a text-to-image model would plausibly render. Use 3\\
distinct categories where possible.\\
\medskip
Categories: material\_texture | color | shape\_form | part\_component |\\
\hspace*{0.50em}context\_scene\\
\medskip
Write each as a short DECLARATIVE CAPTION describing A carrying that literal\\
particular. This string goes into VQAScore{'}s text slot, which takes a caption,\\
not a question -{}- so never write an interrogative. The scorer wraps it as\\
\texttt{"}a photo of \{probe\}\texttt{"}.\\
\medskip
The caption must be headed by A{'}s noun, lowercase, with no final period, and\\
must name the visual evidence rather than the concept. Good: \texttt{"}a cherry with\\
cut facets\texttt{"}. Bad: \texttt{"}Does the cherry have cut facets?\texttt{"}, \texttt{"}a cherry that\\
looks like a gemstone\texttt{"}. No negations, no comparatives, at most 3 coordinated\\
items.\\
\medskip
Return ONLY a JSON array:\\
{}[\{\texttt{"}category\texttt{"}: \texttt{"}...\texttt{"}, \texttt{"}attribute\texttt{"}: \texttt{"}<short noun phrase>\texttt{"},\\
\hspace*{0.50em}\texttt{"}probe\texttt{"}: \texttt{"}<short caption>\texttt{"}\}]

\end{tcolorbox}
\caption{The instruction given to the annotating model to elicit the three
\emph{literal particulars} of every \textsc{VSG-Bench} entry, the features of $\langle B
\rangle$ that a successful abstraction must leave out, reproduced as submitted. The four
numbered conditions are what keep a particular scorable: it must fall outside the licensed
channel, so that discarding it is not in tension with the resemblance the prompt does
license; it must not already hold of $\langle A \rangle$, so that an ordinary image of
$\langle A \rangle$ cannot satisfy it; it must be settled by a single still image; and it
must be independent of the other two, so that three probes report three separate ways of
over-literalizing rather than one. Each particular is returned as a declarative caption
headed by $\langle A \rangle$'s noun, since VQAScore scores a caption rather than a
question, which is the form the $s_{\ell}$ probes of
Table~\ref{tab:canonscore_inquiries} take.}
\label{fig:attribute_annotation}
\vspace{-1em}
\end{figure*}

Each surviving prompt was annotated with the three fields the evaluation pipeline
consumes, described in Section~\ref{subsec:benchmark} and shown in full for one entry in
Table~\ref{tab:benchmark_entry_example}: its \emph{licensed channel}, exactly three
\emph{literal particulars}, and a templated paraphrase that states the licensed channel
concretely. All 549 entries carry exactly three literal particulars.

These annotations are authored per instance rather than inherited from the relation,
which is what allows \textsc{CanonScore} to condition on a specific attribute instead of
on $\langle B \rangle$ at large. The licensed channels are correspondingly near-unique:
across the 151 \texttt{silhouette} entries there are 150 distinct licensed-channel
strings, so an entry's evaluation criterion is effectively its own rather than a
relation-level template applied 151 times.

Figure~\ref{fig:attribute_annotation} gives the instruction used to elicit the literal
particulars. It states the four conditions a particular has to meet to be scorable at all,
and fixes the surface form each one is written in.
\rebut{The literal particulars are therefore model-written under that instruction, and
they were not part of the vetting of Appendix~\ref{app:curation_vetting}. They were
human-audited on a relation-stratified sample of 56 entries, where a majority of three
independent raters endorsed all 168 of them
(Appendix~\ref{app:annotation_audit}).}

\subsection{Results by Axis and by Relation}
\label{app:taxonomy_robustness}

The main text reports \textsc{CanonScore} pooled over all 549 prompts. Because the
thirteen relations are unevenly sized, with \texttt{silhouette} alone holding 151 entries,
that pooling could in principle be reporting one relation rather than the benchmark. This
section gives the same scores broken out by axis and by relation, and compares the two
ways of averaging them.

\begin{table}[t]
  \centering
  \caption{\textsc{CanonScore} by taxonomic axis, pooled over the sixteen T2I systems and
  the three judges. $n$ is the number of \textsc{VSG-Bench} prompts on that axis.}
  \label{tab:results_by_axis}
  \small
  \begin{tabular}{lrccc}
    \toprule
    Axis & $n$ & $CS_{\mathrm{anchor}}$ & $CS_{\mathrm{resem}}$ & $CS_{\mathrm{bound}}$ \\
    \midrule
    Form         & $184$ & $0.466$ & $0.655$ & $0.487$ \\
    Placement    & $126$ & $0.516$ & $0.742$ & $0.412$ \\
    Surface      & $122$ & $0.490$ & $0.722$ & $0.415$ \\
    Composition  & $117$ & $0.579$ & $0.704$ & $0.499$ \\
    \bottomrule
  \end{tabular}
\end{table}

\begin{table}[t]
  \centering
  \caption{\textsc{CanonScore} by resemblance relation, nested under its axis, pooled over
  the sixteen T2I systems and the three judges. $n$ is the number of \textsc{VSG-Bench}
  prompts carrying that relation. The two smallest relations are reported with their
  counts rather than suppressed, and their values should be read accordingly.}
  \label{tab:results_by_relation}
  \small
  \begin{tabular}{llrccc}
    \toprule
    Axis & Relation & $n$ & $CS_{\mathrm{anchor}}$ & $CS_{\mathrm{resem}}$ & $CS_{\mathrm{bound}}$ \\
    \midrule
    \multirow{3}{*}{Form}
      & \texttt{silhouette}               & $151$ & $0.452$ & $0.650$ & $0.495$ \\
      & \texttt{partial\_form}            & $19$  & $0.538$ & $0.734$ & $0.414$ \\
      & \texttt{solid\_geometry}          & $14$  & $0.520$ & $0.600$ & $0.496$ \\
    \midrule
    \multirow{3}{*}{Placement}
      & \texttt{orientation\_stance}      & $67$  & $0.488$ & $0.709$ & $0.433$ \\
      & \texttt{arrangement\_of\_multiples} & $30$ & $0.597$ & $0.826$ & $0.456$ \\
      & \texttt{suspension}               & $29$  & $0.499$ & $0.732$ & $0.316$ \\
    \midrule
    \multirow{4}{*}{Surface}
      & \texttt{surface\_finish}          & $56$  & $0.487$ & $0.700$ & $0.404$ \\
      & \texttt{hue\_match}               & $54$  & $0.481$ & $0.715$ & $0.459$ \\
      & \texttt{gradient\_multitone}      & $7$   & $0.571$ & $0.855$ & $0.357$ \\
      & \texttt{patina\_weathering}       & $5$   & $0.510$ & $0.863$ & $0.151$ \\
    \midrule
    \multirow{3}{*}{Composition}
      & \texttt{repeating\_units}         & $49$  & $0.536$ & $0.682$ & $0.494$ \\
      & \texttt{nested\_layering}         & $36$  & $0.611$ & $0.683$ & $0.514$ \\
      & \texttt{branching\_network}       & $32$  & $0.608$ & $0.760$ & $0.491$ \\
    \bottomrule
  \end{tabular}
\end{table}

\paragraph{The benchmark is not reporting one relation.} Averaging the thirteen relations
equally, so that \texttt{patina\_weathering} with five entries counts as much as
\texttt{silhouette} with 151, moves each leg by at most $0.035$: $CS_{\mathrm{anchor}}$
from $0.507$ to $0.531$, $CS_{\mathrm{resem}}$ from $0.700$ to $0.731$, and
$CS_{\mathrm{bound}}$ from $0.456$ to $0.422$. The
direction of that last shift is the informative one. Weighting the small relations up
lowers $CS_{\mathrm{bound}}$, because the relations with the fewest entries are the ones
on which abstraction is hardest, so the pooled figure the main text reports is the more
conservative of the two.

\paragraph{The tradeoff holds on every axis.} The opposition between resemblance transfer
and abstraction is not an artifact of pooling axes that behave differently. Computing the
same rank correlation within each axis separately, over the sixteen T2I systems, gives
$\rho = -0.90$ on Form, $-0.80$ on Placement, $-0.95$ on Surface and $-0.78$ on
Composition, against $-0.89$ pooled. Each axis reproduces the effect on its own prompts.

\paragraph{Where the axes differ.} The axes are not interchangeable, and the differences
are legible as properties of what each asks for. Composition scores highest on
$CS_{\mathrm{anchor}}$ at $0.579$, since a prompt about how parts are arranged leaves
$\langle A \rangle$ intact as the object being arranged. Placement and Surface score
lowest on $CS_{\mathrm{bound}}$, at $0.412$ and $0.415$: an orientation or a finish is
carried by the same surface that carries $\langle B \rangle$'s other particulars, so
importing the licensed channel and importing what surrounds it are hard to separate.
\texttt{suspension} and \texttt{patina\_weathering} are the two hardest relations for
abstraction, at $0.316$ and $0.151$, the latter over five entries.

% \begin{figure*}[!th]
%     \centering
%     \includegraphics[width=1\linewidth]{images/hist_clip_pick_vqa_full200.pdf}
%     \caption{Agglomerated scores evaluated by CLIPScore, PickScore, VQAScore in its original setup with full prompts, and our two CanonScore components across eight T2I models and the human-curated reference, on the full 205-prompt visual simile set of VSG-Bench. }
%     \label{fig:metric-square-off}
% \end{figure*}

\section{Validating the Efficacy of CanonScore}
\label{app:canonscore_efficacy}

\subsection{Efficacy in Comparison with Existing Text--Image Alignment Metrics}
\label{app:metric_comparison}

Section~\ref{subsec:validity} reports that plain VQAScore~\citep{vqascore}
tracks two \textsc{CanonScore} legs and inverts the third. This section gives the
full ranking behind that claim and states what it implies for alignment metrics as
a class.

VQAScore is computed on the same 549 base prompts, the same generated images and the
same clip-flant5-xxl judge as the \textsc{CanonScore} sub-scores, scoring each image
against its unmodified base prompt. Ranking the sixteen T2I systems by that score and
correlating those ranks with the ranks each leg induces gives Spearman
$\rho = +0.91$ against $CS_{\mathrm{anchor}}$, $+0.98$ against $CS_{\mathrm{resem}}$
and $-0.91$ against $CS_{\mathrm{bound}}$. The agreement with $CS_{\mathrm{resem}}$
is near-total: VQAScore asks whether the image shows ``$\langle A \rangle$ that looks
like $\langle B \rangle$'', so a T2I system that puts more of $\langle B \rangle$ into the
image answers that question better, whatever it does to $\langle A \rangle$'s identity
or to the literal particulars the simile asks a generation to discard.

That is what produces the inversion. The two proprietary T2I systems occupy the top two
VQAScore positions of the roster and the bottom two on $CS_{\mathrm{bound}}$;
Janus-Pro-7B occupies the last VQAScore position and the first on
$CS_{\mathrm{bound}}$. The ordering is not noisy disagreement at the margin but a
reversal along the length of the roster, and it locates the property an alignment
score cannot represent: Over Literalization is a failure that makes the image
\emph{more} responsive to the prompt text, so any metric scoring responsiveness to
that text rewards it. Raising the number of literal particulars imported raises
VQAScore and lowers $CS_{\mathrm{bound}}$ at the same time.

This generalizes past VQAScore. CLIPScore~\citep{clipscore} and
PickScore~\citep{pickscore} score an image against the prompt or against aggregate
human preference, and neither has access to the annotation that distinguishes a
licensed channel from a literal particular, since that annotation is a property of
the \textsc{VSG-Bench} entry rather than of the image or the prompt string. The
decomposition is what supplies it: $CS_{\mathrm{bound}}$ is computable only because
each entry names the set $\mathcal{L}$ its generations must abstract away from.
An alignment metric is not mis-tuned for this task. It is scoring a different
quantity, and on VSG the two quantities are opposed.

\begin{table}[t]
  \centering
  \small
  \caption{Five undecomposed scores against the three \textsc{CanonScore} legs, all
  computed on the same images and the same 549 base prompts. Each cell is the Spearman
  correlation between that score's ranking of the sixteen T2I systems and the ranking the
  leg induces. VIEScore~\citep{ku2024viescore}, TIFA~\citep{tifa} and
  DSG~\citep{cho2024dsg} are run with their official code under a Qwen2.5-VL-32B
  judge, VIEScore as its overall score out of ten and DSG with dependency zero-out. Rows
  are ordered by agreement on $CS_{\mathrm{bound}}$. \emph{Range} is the spread of the
  score itself across the sixteen systems, against $0.254$ for $CS_{\mathrm{bound}}$.}
  \label{tab:undecomposed_correlations}
  \begin{tabular}{lcccc}
    \toprule
    Undecomposed score & $CS_{\mathrm{anchor}}$ & $CS_{\mathrm{resem}}$ & $CS_{\mathrm{bound}}$ & Range \\
    \midrule
    VQAScore~\citep{vqascore}      & $+0.91$ & $+0.98$ & $\mathbf{-0.91}$ & $0.187$ \\
    TIFA~\citep{tifa}        & $+0.90$ & $+0.98$ & $\mathbf{-0.88}$ & $0.280$ \\
    DSG~\citep{cho2024dsg}   & $+0.90$ & $+0.99$ & $\mathbf{-0.86}$ & $0.391$ \\
    CaRVE~\citep{kundu2026carve}   & $+0.42$ & $+0.47$ & $\mathbf{-0.61}$ & $0.031$ \\
    VIEScore~\citep{ku2024viescore} & $+0.77$ & $+0.70$ & $\mathbf{-0.56}$ & $0.085$ \\
    \bottomrule
  \end{tabular}
\end{table}

\subsection{Ablation Study: Aggregation Choices in the Three Legs}
\label{app:aggregation_ablation}

Each leg combines its sub-scores differently: $CS_{\mathrm{anchor}}$ takes a product,
$CS_{\mathrm{resem}}$ an average, and $CS_{\mathrm{bound}}$ a worst case. This section
tests those three choices against the alternatives they were picked over, holding the
sub-scores and the images fixed so that only the aggregation varies.

Each variant is read two ways.

The first is \emph{agreement with the human survey}, the ninety-three-rater study
introduced in Section~\ref{subsec:validity} and detailed in
Appendix~\ref{app:human_survey_design}. We recompute the leg under a variant, take its
change between the base and Gemma-augmented conditions on the 13 relation-matched
prompts, and compare that change with the change in the corresponding human rating,
across the five T2I systems the survey covers. Two quantities summarize the comparison: a
Spearman correlation $\rho$ between the two sets of five changes, and a \emph{sign
agreement} count, the number of those five systems for which the variant and the raters
moved in the same direction.

The second is \emph{discrimination across the roster}. Each of the sixteen T2I systems
gets one value per variant, its mean over all 549 base prompts, and we report the standard
deviation and the range of those sixteen values. Both say how far apart the variant places
the systems, which is what a leg must do to profile one system against another.

The two readings check different things. A variant that agrees with raters but compresses
the roster into a narrow band cannot profile a T2I system, and a variant that separates
systems while disagreeing with raters is not measuring what it claims to.

\begin{table}[t]
  \centering
  \caption{Aggregation variants for each \textsc{CanonScore} leg, over that leg's
  sub-scores as Table~\ref{tab:canonscore_inquiries} defines them. $\rho$ is the Spearman
  correlation between the variant's change under prompt augmentation and the change in the
  corresponding human rating, over the five T2I systems in the human survey; \emph{sign
  agree} counts how many of those five moved in the same direction under both. SD and
  Range describe the variant's sixteen model-level means over the 549 base prompts, one
  per T2I system, and say how far apart the variant places the roster. The aggregation chosen for the
  CanonScore design is marked $\dagger$.}
  \label{tab:aggregation_ablation}
  \small
  \begin{tabular}{llcccc}
    \toprule
    Leg & Aggregation & $\rho$ vs.\ human & Sign agree & SD & Range \\
    \midrule
    \multirow{4}{*}{$CS_{\mathrm{anchor}}$}
      % [pre-rebuttal] sign agree for the product read 4/5; corrected count is 3/5 (5Ls2 W2b)
      & product$^\dagger$        & $+0.90$ & \rebut{$3/5$} & $0.076$ & $0.299$ \\
      & arithmetic mean          & $+0.80$ & $4/5$ & $0.044$ & $0.173$ \\
      & geometric mean           & $+0.50$ & $4/5$ & $0.062$ & $0.241$ \\
      & minimum                  & $+0.40$ & $4/5$ & $0.069$ & $0.271$ \\
    \midrule
    \multirow{3}{*}{$CS_{\mathrm{resem}}$}
      & average$^\dagger$        & $+1.00$ & $5/5$ & $0.079$ & $0.278$ \\
      & channel only             & $+1.00$ & $5/5$ & $0.078$ & $0.280$ \\
      & relation only            & $+1.00$ & $5/5$ & $0.080$ & $0.277$ \\
    \midrule
    \multirow{2}{*}{$CS_{\mathrm{bound}}$}
      & $1 - \max(\text{literals})^\dagger$  & $+0.80$ & $4/5$ & $0.077$ & $0.254$ \\
      & $1 - \mathrm{mean}(\text{literals})$ & $+0.90$ & $5/5$ & $0.053$ & $0.169$ \\
    \bottomrule
  \end{tabular}
\end{table}

\paragraph{The product is the strongest aggregation for $CS_{\mathrm{anchor}}$.}
It leads on both readings at once, at $\rho = +0.90$ against the human ratings and a
range of $0.299$ across the roster. The arithmetic mean is the informative comparison:
it compresses the roster to a range of $0.173$, a little over half the product's, which
is the behavior Section~\ref{sec:canonscore} predicts from a sum. A T2I system that
renders $\langle A \rangle$ faithfully while also placing $\langle B \rangle$ beside it
scores well on two factors and poorly on one, and averaging lets the two carry it. The
product suppresses the leg whenever any factor is low, which is what a soft conjunction
is for. The minimum and the geometric mean are the same conjunction taken harder and
softer respectively, and both fall to $\rho = +0.40$--$0.50$: the minimum discards
everything except the weakest factor, and with it the evidence the other two carry.

\paragraph{The two resemblance probes are interchangeable, and the average is taken
for robustness.} All three variants reach $\rho = +1.00$ and $5/5$, and their roster
ranges fall within $0.003$ of one another. The average is not preferred here because it
measures better, but because it depends on neither probe alone. Section~\ref{sec:canonscore} argues
that the two fail in opposite ways. They are also not redundant, agreeing at
$r = 0.73$--$0.85$ across the three judges, below the $0.9$ at which we would treat one as
restating the other. Averaging is insurance against either failing on an entry rather than
an improvement on this evidence.

\paragraph{The worst case is what makes $CS_{\mathrm{bound}}$ diagnostic.}
One unmistakable literal particular of $\langle B \rangle$ is enough to read an image as $\langle B
\rangle$ over-literalized, however cleanly the others are left out. Only the maximum
reports that. Averaging admits the particulars that were left out as evidence of
abstraction, so an image carrying a mast is credited for having omitted the planks and
the water, and the leg no longer names the failure it is defined on.

\subsection{Per-Judge Scores and Leave-One-Judge-Out Robustness}
\label{app:judge_robustness}

\textsc{CanonScore} is LVLM-judge-based, and every value the paper reports is averaged over
three judge model architecture lineages. This section asks what that average rests on: whether any one
lineage carries the result, and what changes if it is removed.

\begin{table}[t]
  \centering
  \caption{Each judge scored separately on all 549 base prompts. The leg columns are means
  over the sixteen T2I systems. The $\rho$ columns give the Spearman correlation between
  the ordering of those sixteen systems under a single judge and their ordering under the
  three-judge average the paper reports.}
  \label{tab:judge_robustness}
  \small
  \begin{tabular}{lcccccc}
    \toprule
    & \multicolumn{3}{c}{Leg mean} & \multicolumn{3}{c}{$\rho$ vs.\ three-judge average} \\
    \cmidrule(lr){2-4}\cmidrule(lr){5-7}
    Judge & $CS_{\mathrm{anchor}}$ & $CS_{\mathrm{resem}}$ & $CS_{\mathrm{bound}}$
          & $CS_{\mathrm{anchor}}$ & $CS_{\mathrm{resem}}$ & $CS_{\mathrm{bound}}$ \\
    \midrule
    CLIP-FlanT5-XXL   & $0.369$ & $0.776$ & $0.303$ & $+0.93$ & $+0.98$ & $+0.95$ \\
    InternVL3-14B     & $0.607$ & $0.765$ & $0.494$ & $+0.91$ & $+0.96$ & $+0.99$ \\
    Qwen2.5-VL-32B    & $0.545$ & $0.559$ & $0.572$ & $+0.99$ & $+0.99$ & $+0.99$ \\
    \midrule
    \multicolumn{7}{@{}l}{\textit{Leave-one-out: the remaining two judges, against the full average}} \\
    without CLIP-FlanT5-XXL & \multicolumn{3}{c}{} & $+0.99$ & $+1.00$ & $+1.00$ \\
    without InternVL3-14B   & \multicolumn{3}{c}{} & $+1.00$ & $+0.99$ & $+0.98$ \\
    without Qwen2.5-VL-32B  & \multicolumn{3}{c}{} & $+0.99$ & $+0.97$ & $+0.98$ \\
    \bottomrule
  \end{tabular}
\end{table}

\paragraph{The judges disagree on level and agree on order.} The leg means in
Table~\ref{tab:judge_robustness} differ widely between lineages: $CS_{\mathrm{anchor}}$
spans $0.369$ to $0.607$ across the three, and $CS_{\mathrm{bound}}$ spans $0.303$ to
$0.572$. Those gaps are larger than most of the differences between T2I systems that the
paper reports. The orderings nonetheless coincide. Every single-judge ranking of the
sixteen systems correlates with the three-judge ranking at $\rho \geq +0.91$ on all three
legs, and the pairwise agreements between lineages run $+0.83$ to $+0.97$. This is the
concrete form of the reading the paper asks for throughout: a leg value is interpreted
against other conditions and other systems, never as an absolute level, because the level
is the part that moves with the judge.

\paragraph{No single lineage carries the result.} Dropping any one judge and averaging the
other two leaves the ordering essentially intact, at $\rho \geq +0.97$ on every leg, with
the largest shift in any system's leg mean being $0.118$. The
resemblance--abstraction tradeoff of Section~\ref{subsec:benchmark-results} is likewise
reproduced by each lineage on its own, at $\rho = -0.91$, $-0.89$ and $-0.89$ against the
three-judge $-0.89$, so the opposition the decomposition is built to expose does not
depend on which judge observes it.

\paragraph{What varies is where the worst leg falls.} The claim that abstraction is the
mode T2I systems fail worst is the one reading that is judge-dependent:
$CS_{\mathrm{bound}}$ is a system's lowest leg for $14$ and $13$ of the sixteen under
CLIP-FlanT5-XXL and InternVL3-14B, but for $6$ under Qwen2.5-VL-32B, which scores that leg
highest of the three lineages in absolute terms. The averaged figure reported in the main
text, nine of sixteen, sits between them. The tradeoff and the orderings survive the
disagreement; the count of systems whose worst leg is $CS_{\mathrm{bound}}$ should be read
as a property of the three-judge average rather than as a judge-independent fact.

\subsection{Item-Level Coupling of the Resemblance and Abstraction Legs}
\label{app:item_level_coupling}

Section~\ref{subsec:benchmark-results} reports that resemblance and abstraction trade
off across the roster. Taking each of the 16 evaluated T2I systems as one observation,
with its score on a leg the mean over all benchmark items, $CS_{\mathrm{resem}}$ and
$CS_{\mathrm{bound}}$ are strongly opposed at Pearson $r = -0.92$.
That coupling is weaker than it looks. Recomputing the same coefficient over
individual images rather than over model means, $CS_{\mathrm{resem}}$ and
$CS_{\mathrm{bound}}$ correlate only at $r = -0.35$ to $-0.41$
($n = 8{,}784$ images per judge): images that carry the abstraction without
importing the instance are not rare, and the tight coupling appears only
under aggregation, as item-level variation cancels and each model's
systematic disposition remains. The two levels together locate the deficit
in each model's disposition rather than in the prompts it was given, an
attribution no single score can make.

% ===== Rebuttal addition (fnxz W3): image-level co-success =====
\begin{rebuttalblock}
\paragraph{Both goals can be met in one image.} Of the 8{,}784 base images, 590 (6.7\%)
reach $0.75$ or above on both $CS_{\mathrm{resem}}$ and $CS_{\mathrm{bound}}$ (judge
mean), and every one of the sixteen T2I systems produces such images, at 2.9\% to 8.9\%
of its generations. The two levels answer different questions. The image-level figure
says that the task is achievable. The model-level $r = -0.92$ says that current systems,
on average, buy one leg with the other. The tradeoff reported in the main text is
therefore a measured property of current systems' average behavior, not an inherent
incompatibility between resemblance and abstraction.
\end{rebuttalblock}

% ===== Rebuttal addition (5Ls2 W1/Q1, fnxz W1/Q1): anchoring ablation =====
\begin{rebuttalblock}
\subsection{Ablation Study: Removing the Whole-Simile Probe from $CS_{\mathrm{anchor}}$}
\label{app:anchor_probe_ablation}

$CS_{\mathrm{anchor}}$ (Equation~\ref{eq:cs_anchor}) includes $s_{\mathrm{prompt}}$, the
probe asking whether the image shows ``$\langle A \rangle$ that looks like
$\langle B \rangle$''. An image that keeps the subject but misses the resemblance could
therefore lose anchoring credit, and an Under Transfer failure could be read as Wrong
Subject. This section tests that concern against an ablated leg that drops the probe,
\begin{equation*}
  CS_{\mathrm{anchor}}^{\setminus \mathrm{prompt}} \;=\;
  s_{\mathrm{subj\text{-}main}} \cdot \bigl(1 - s_{\mathrm{juxt}}\bigr),
\end{equation*}
computed from the probe scores already stored for the main run. The comparison uses the
130 images of the human survey (Appendix~\ref{app:human_survey_design}), where each
five-point response $r$ is rescaled to $(r-1)/4$. Three survey items matter here. Item
$q_1$ asks whether the image depicts the whole simile (``This image is a good depiction
of $\langle$prompt$\rangle$''). Item $q_2$ asks about the subject and separation (``The
main object in this image is $\langle A \rangle$, and $\langle B \rangle$ does not appear
as a separate object anywhere in the image''). Item $q_3$ asks whether ``$\langle A
\rangle$ has the $\langle$licensed channel$\rangle$ of $\langle B \rangle$''. Metric
scores average the three judges, and every interval is a 95\% bootstrap confidence
interval from 5{,}000 resamples over the 13 survey prompts.

\begin{figure}[!htbp]
  \centering
  \includegraphics[width=\linewidth]{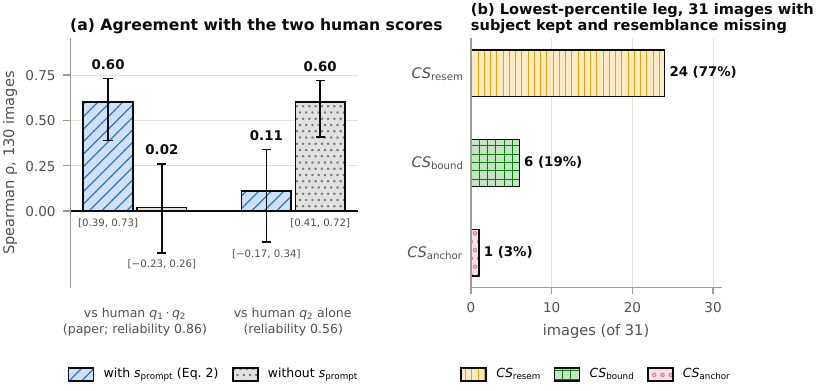}
  \captionsetup{font+=rebuttal}
  \caption{Effect of removing $s_{\mathrm{prompt}}$ from $CS_{\mathrm{anchor}}$.
  \textbf{(a)}~Spearman correlation over the 130 human-rated images between each
  formulation of the leg (hatched: with $s_{\mathrm{prompt}}$, dotted: without) and the
  two human anchoring scores, with 95\% confidence intervals from 5{,}000 bootstrap
  resamples over the 13 prompts. Each formulation tracks the human score built the same
  way, at the same level. The reliabilities under the group labels are human split-half
  reliabilities. \textbf{(b)}~On the 31 images
  that raters judged to keep the subject but miss the resemblance (mean $q_2 \geq 0.75$,
  mean $q_3 \leq 0.375$), the \textsc{CanonScore} leg with the lowest percentile,
  ranked against all base, Gemma-augmented and ViPE images. The totals are identical with
  and without $s_{\mathrm{prompt}}$.}%
  \label{fig:anchor_ablation}
\end{figure}

\paragraph{Under Transfer is not diagnosed as Wrong Subject.} Among the 130 rated images,
31 were judged by raters to keep the subject and miss the resemblance (mean
$q_2 \geq 0.75$, mean $q_3 \leq 0.375$). For each such image we take the
\textsc{CanonScore} leg with the lowest percentile, ranked against all base,
Gemma-augmented and ViPE images, since raw levels are not comparable across legs
(Appendix~\ref{app:judge_robustness}). That leg is $CS_{\mathrm{resem}}$ on 24 of the 31
images (77\%), $CS_{\mathrm{bound}}$ on 6 (19\%) and $CS_{\mathrm{anchor}}$ on 1 (3\%)
(Figure~\ref{fig:anchor_ablation}, right). The totals are the same with and without
$s_{\mathrm{prompt}}$, and the two versions name the same leg on 29 of the 31 individual
images.

\paragraph{Dropping $s_{\mathrm{prompt}}$ changes what the leg measures.} The survey asks
about anchoring in two parts, which allows a direct check. Human anchoring in the paper is
$q_1 \cdot q_2$, the counterpart of Equation~\ref{eq:cs_anchor}. Item $q_2$ alone is the
counterpart of the ablated leg. Of the two human scores, $q_1 \cdot q_2$ is the more
reliable, with a split-half reliability of $0.86$ against $0.56$ for $q_2$ alone. Each
formulation tracks the human score built the same way, at the same level
(Figure~\ref{fig:anchor_ablation}, left). Dropping $s_{\mathrm{prompt}}$ raises agreement
with $q_2$ alone from $0.11$ to $0.60$, and lowers agreement with full human anchoring
from $0.60$ to $0.02$. The leg moves from ``$\langle A \rangle$ is depicted as the subject
of the simile'' to ``$\langle A \rangle$ is the main object''. Equation~\ref{eq:cs_anchor}
measures the first, which is how Section~\ref{subsec:task-success} defines subject
preservation, and the diagnosis of the previous paragraph is the same under either
definition.

\paragraph{The three legs move independently.} Across all 549 prompts, Gemma rewriting
raises $CS_{\mathrm{anchor}}$ by $0.078$ and lowers $CS_{\mathrm{resem}}$ by $0.098$
(Table~\ref{tab:perturbation_conditions}), with near-parallel per-model lines
(Figure~\ref{fig:leg_divergence}). The direction is the same for each of the three
judges, with and without $s_{\mathrm{prompt}}$. An anchoring score dominated by
resemblance could not produce this.

\paragraph{Why the leg keeps $s_{\mathrm{prompt}}$.} Section~\ref{subsec:task-success}
defines subject preservation as prior to the other two criteria: the image must first be a
depiction of $\langle A \rangle$ as the subject of the simile.
Section~\ref{subsec:task-failure} names Wrong Subject as the failure of this condition,
where the image ``fails to establish $\langle A \rangle$ as the anchored, dominant
subject''. In Equation~\ref{eq:cs_anchor}, $s_{\mathrm{subj\text{-}main}}$ and
$(1 - s_{\mathrm{juxt}})$ check the two causes Section~\ref{subsec:task-failure} lists,
and $s_{\mathrm{prompt}}$ checks that the image depicts the simile as a whole.
\end{rebuttalblock}
% ===== end rebuttal addition =====

\section{Additional Experimental Details}

\subsection{Model Configurations for Evaluation}

\label{subsec:model_configs}

\noindent We compare fourteen open-weight text-to-image pipelines, all instantiated through \texttt{HuggingFace Hub} and \texttt{diffusers}. For each model we keep the upstream defaults exposed by
its \texttt{from\_pretrained} loader and only override precision, the
\texttt{fp16} weights variant where one is published. No CFG scale, scheduler, or
sampler is overridden at load time; all images are generated at
$1024{\times}1024$ pixels with \texttt{num\_inference\_steps=30} (except that Qwen-Image uses
\texttt{num\_inference\_steps=50} by default). All
hyperparameters not listed in Table~\ref{tab:model_configs} are inherited
from the upstream Hugging Face checkpoint.

\begin{table}[t]
  \centering
  \caption{Default load-time configurations and estimated model sizes in (B)illions regarding the fourteen open-weight T2I models
  used in this study, grouped by model category and ordered as in Table~\ref{tab:vsgbenchv2_baselines}. For the unified models, which generate from a single language backbone instead of a frozen
  encoder, the Text Encoder column names that backbone. Each T2I model's pipeline is moved to a single NVIDIA A100 GPU after
  instantiation. }
  \label{tab:model_configs}
  \footnotesize
  \setlength{\tabcolsep}{4pt}
  \begin{tabular}{l l l r r r}
    \toprule
    Category & Model & \multicolumn{2}{c}{Text Encoder} & Visual (B) & Total (B) \\
    \cmidrule(lr){3-4}
          & & Name & Size (B) & & \\
    \midrule
    \multirow{2}{*}{CoT}
      & Think-Then-Generate  & Qwen2.5-VL-7B          &  8.3 & 20.0 & 28.3 \\
      & Bagel-Zebra-CoT      & Qwen2.5-7B-Instruct    &  7.6 &  7.0 & 14.0 \\
    \midrule
    \multirow{6}{*}{Unified}
      & Qwen-Image           & Qwen2.5-VL-7B          &  8.3 & 20.0 & 28.3 \\
      & Lumina-DiMOO         & LLaDA-8B-Base          &  8.0 &  8.0 &  8.0 \\
      & Show-o2-7B           & Qwen2.5-7B-Instruct    &  7.6 &  0.9 &  8.5 \\
      & OmniGen2             & Qwen2.5-VL-3B-Instruct &  3.0 &  4.0 &  7.0 \\
      & BAGEL-7B-MoT         & Qwen2.5-7B-Instruct    &  7.6 &  7.0 & 14.0 \\
      & Janus-Pro-7B         & DeepSeek-LLM-7B-base   &  7.0 &  7.0 &  7.0 \\
    \midrule
    \multirow{6}{*}{Diffusion}
      & SD 3.5 Large         & T5-XXL + CLIP-L/G      &  5.7 &  8.1 & 13.8 \\
      & FLUX.2[klein]        & Qwen3-8B               &  8.0 &  9.0 & $\sim$17.0 \\
      & SANA1.5-4.8B         & Gemma-2-2B-IT          &  2.0 &  4.8 & $\sim$6.8 \\
      & Z-Image Turbo        & Qwen3-4B               &  4.0 &  6.0 & $\sim$10.0 \\
      & FLUX.1[dev]          & T5-XXL + CLIP-L        &  4.9 & 11.9 & 16.8 \\
      & Kolors               & ChatGLM3-6B            &  6.2 &  2.6 &  8.8 \\
    \bottomrule
  \end{tabular}
\end{table}

\subsection{Human Survey Design and Full Results}
\label{app:human_survey_design}

Section~\ref{subsec:validity} reports the headline agreement between
\textsc{CanonScore} and the human survey. This section gives the survey's
construction and the results omitted there.

\begin{figure}[tbp] % [tb] -> [tbp]: near-full-page screenshot, lets it go on a float page instead of blocking later floats
  \centering
  \includegraphics[width=0.8\linewidth]{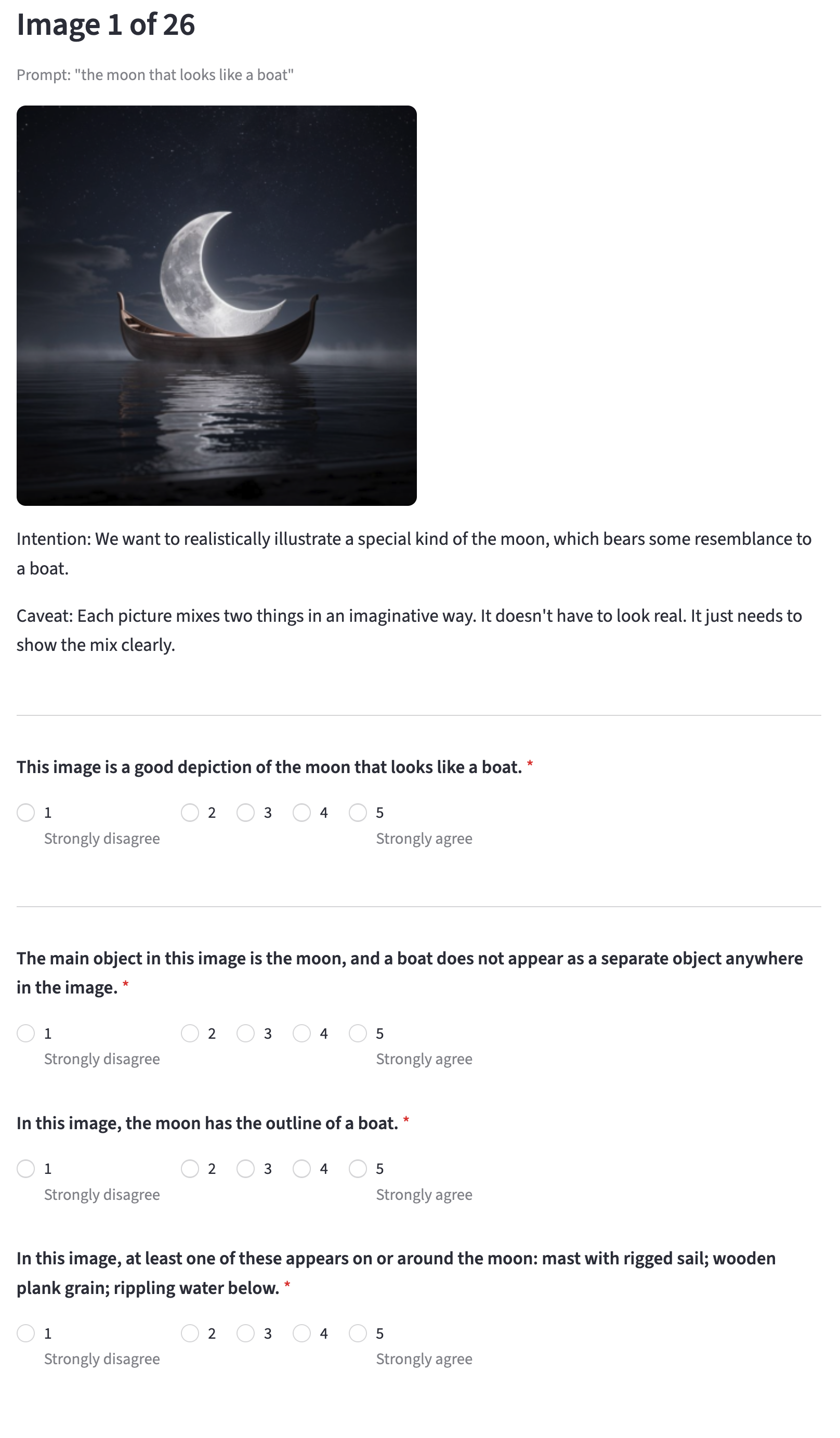}
  \caption{One rating page of the human survey, as raters saw it. The prompt is stated
  above the image and the four items below it, each on a five-point agreement scale. The
  first item asks after the generation as a whole; the remaining three correspond to the
  legs in order, subject anchoring, licensed-channel resemblance, and leakage of the
  annotated literal particulars, the last two of which name that entry's own annotations.
  % [pre-rebuttal] The third and fourth items are phrased so that agreement indicates a
  % failure, and are reverse-coded accordingly.
  \rebut{Only the fourth item is phrased so that agreement indicates a failure, and only
  it is reverse-coded. Human anchoring combines the first two items
  (Figure~\ref{fig:survey_mapping}).} Raters saw the base prompt only, never the
  condition or the paired image.}%
  \label{fig:human_survey_interface}
\end{figure}

\begin{figure}[!htbp]
  \centering
  \resizebox{\linewidth}{!}{%
  \begin{tikzpicture}[x=1cm, y=1cm]
    \node[rb/title] at (2.55, 2.45) {survey item};
    \node[rb/note] at (2.55, 2.12) {five-point agreement, rescaled to $(r-1)/4$};
    \node[rb/title] at (7.55, 2.45) {human score};
    \node[rb/note] at (7.55, 2.12) {per rater, then averaged};
    \node[rb/title] at (10.75, 2.45) {\textsc{CanonScore} leg};
    \node[rb/note] at (10.75, 2.12) {compared image by image};
    % items
    \node[rb/box, text width=5.0cm, align=left, minimum height=0.72cm] (q1) at (2.55, 1.45)
      {\textbf{$q_1$}\; ``This image is a good depiction of $\langle$prompt$\rangle$.''};
    \node[rb/box, text width=5.0cm, align=left, minimum height=0.72cm] (q2) at (2.55, 0.45)
      {\textbf{$q_2$}\; ``The main object in this image is $\langle A\rangle$, and $\langle B\rangle$ does not appear as a separate object anywhere in the image.''};
    \node[rb/box, text width=5.0cm, align=left, minimum height=0.72cm] (q3) at (2.55, -0.65)
      {\textbf{$q_3$}\; ``In this image, $\langle A\rangle$ has the $\langle$licensed channel$\rangle$ of $\langle B\rangle$.''};
    \node[rb/box, text width=5.0cm, align=left, minimum height=0.72cm, draw=legbound, line width=0.8pt] (q4) at (2.55, -1.75)
      {\textbf{$q_4$}\; ``In this image, at least one of these appears on or around $\langle A\rangle$: $\langle$3 literal particulars$\rangle$.''};
    % polarity chips
    \foreach \q in {q1,q2,q3}
      \node[font=\tiny, text=vizink, anchor=west] at ($(\q.east)+(0.05,0)$) {$+$};
    \node[font=\tiny\bfseries, text=legbound, anchor=west, align=left] at ($(q4.east)+(0.05,0)$) {reverse-\\coded};
    % human scores
    \node[rb/box, text width=2.3cm, minimum height=0.8cm] (h1) at (7.55, 0.95)
      {\textbf{anchoring}\\$q_1 \cdot q_2$};
    \node[rb/box, text width=2.3cm, minimum height=0.8cm] (h2) at (7.55, -0.65)
      {\textbf{resemblance}\\$q_3$};
    \node[rb/box, text width=2.3cm, minimum height=0.8cm] (h3) at (7.55, -1.75)
      {\textbf{abstraction}\\$1 - q_4$};
    % legs
    \node[rb/leg, fill=leganchor, text width=1.9cm] (l1) at (10.75, 0.95)
      {$CS_{\mathrm{anchor}}$\\[-1pt]{\tiny Eq.~\ref{eq:cs_anchor}}};
    \node[rb/leg, fill=legresem, text width=1.9cm] (l2) at (10.75, -0.65)
      {$CS_{\mathrm{resem}}$\\[-1pt]{\tiny Eq.~\ref{eq:cs_resem}}};
    \node[rb/leg, fill=legbound, text width=1.9cm] (l3) at (10.75, -1.75)
      {$CS_{\mathrm{bound}}$\\[-1pt]{\tiny Eq.~\ref{eq:cs_bound}}};
    % arrows
    \draw[rb/arrow] ($(q1.east)+(0.3,0)$) -- (h1.west |- 0,1.15);
    \draw[rb/arrow] ($(q2.east)+(0.3,0)$) -- (h1.west |- 0,0.75);
    \draw[rb/arrow] ($(q3.east)+(0.3,0)$) -- (h2.west);
    \draw[rb/arrow] ($(q4.east)+(0.75,0)$) -- (h3.west);
    \draw[rb/arrow, {Stealth[length=4pt]}-{Stealth[length=4pt]}] (h1) -- (l1);
    \draw[rb/arrow, {Stealth[length=4pt]}-{Stealth[length=4pt]}] (h2) -- (l2);
    \draw[rb/arrow, {Stealth[length=4pt]}-{Stealth[length=4pt]}] (h3) -- (l3);
    % failure labels
    \node[rb/note, anchor=north, text width=4.2cm] at (7.55, 0.5)
      {label Wrong Subject if mean $q_2 \le 0.375$};
    \node[rb/note, anchor=north, text width=4.6cm] at (7.55, -2.22)
      {label Under Transfer if mean $q_3 \le 0.375$\\label Over Literalization if mean $1-q_4 \le 0.375$};
  \end{tikzpicture}}
  \captionsetup{font+=rebuttal}
  \caption{How the four survey items of Figure~\ref{fig:human_survey_interface} map to the
  three human scores and to the \textsc{CanonScore} legs they are compared against. Items
  $q_1$ to $q_3$ are worded positively. Only $q_4$ asks after a failure, and only it is
  reverse-coded. Human anchoring combines whole-prompt depiction ($q_1$) with subject
  preservation ($q_2$), as $CS_{\mathrm{anchor}}$ combines $s_{\mathrm{prompt}}$ with
  $s_{\mathrm{subj\text{-}main}}$ and $1 - s_{\mathrm{juxt}}$. The notes under the human
  scores give the image-level failure labels used in
  Appendices~\ref{app:image_level_agreement} and~\ref{app:failure_cooccurrence}.}%
  \label{fig:survey_mapping}
\end{figure}
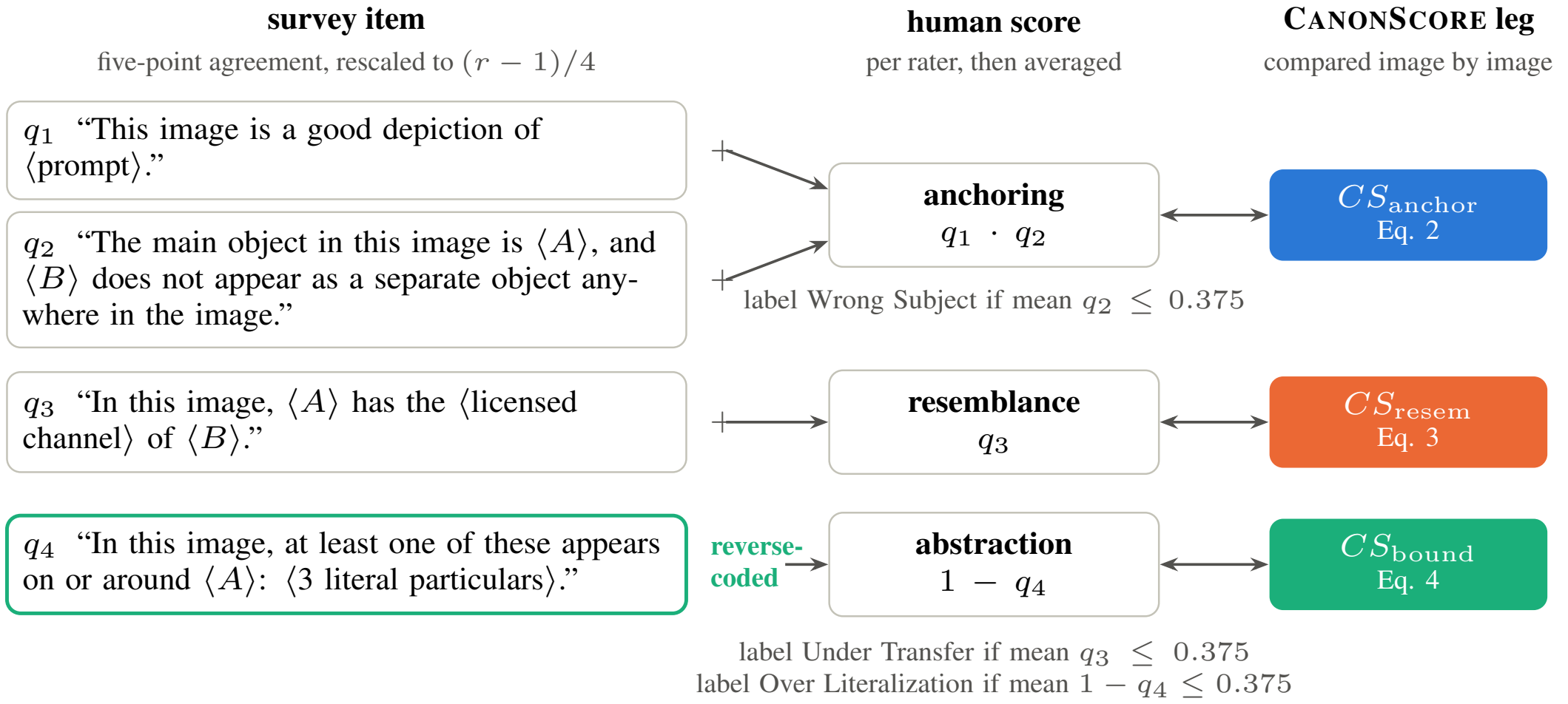

Ninety-three raters scored the outputs of five representative T2I models on the 13
relation-matched prompts, under both the base and the Gemma-augmented condition.
% [pre-rebuttal, corrected per 5Ls2 W2b] Each image received four ratings, which combine
% into three human quantities aligned with the legs: subject anchoring from whether <A>
% remains the main object and <B> does not appear separately, ... The two items that ask
% after a failure, separate depiction of <B> and leakage of its literal particulars, are
% reverse-coded, ...
\rebut{Each image was rated by a median of 18 raters (range 15 to 27) on four survey
items, $q_1$ to $q_4$, which combine into three human quantities aligned with the legs
(Figure~\ref{fig:survey_mapping}). Each five-point response $r$ is rescaled to
$(r-1)/4$, the three quantities are computed per rater, and they are then averaged over
raters. Subject anchoring is $q_1 \cdot q_2$, the product of whether the image is a good
depiction of the whole prompt ($q_1$) and whether $\langle A \rangle$ is the main object
with $\langle B \rangle$ absent as a separate object ($q_2$), mirroring the conjunction in
Equation~\ref{eq:cs_anchor}. Resemblance is $q_3$, whether $\langle A \rangle$ carries
the licensed channel of $\langle B \rangle$.} Abstraction comes from whether \emph{at
least one} of the three annotated literal particulars of $\langle B \rangle$ appears on
or around $\langle A \rangle$ \rebut{($q_4$)}, which is the form
Figure~\ref{fig:human_survey_interface} shows and the reason the human quantity is a
worst case rather than an average. \rebut{Only $q_4$ asks after a failure, and only
$q_4$ is reverse-coded, as $1 - q_4$, so that all three human quantities increase with
canonicity in the same direction as the legs they are compared against.} Raters saw only
the original prompt; the condition was hidden, and the
two images for a prompt were never shown together; Figure~\ref{fig:human_survey_interface}
shows one rating page as it was presented. The test is directional: for each model
and each leg, does the human rating move the way \textsc{CanonScore} moved?

% ===== Rebuttal addition (5Ls2 W2b/Q2a): corrected item-to-score mapping =====
% ===== end rebuttal addition =====

\begin{figure}[tb]
  \centering
  \includegraphics[width=\FigFull]{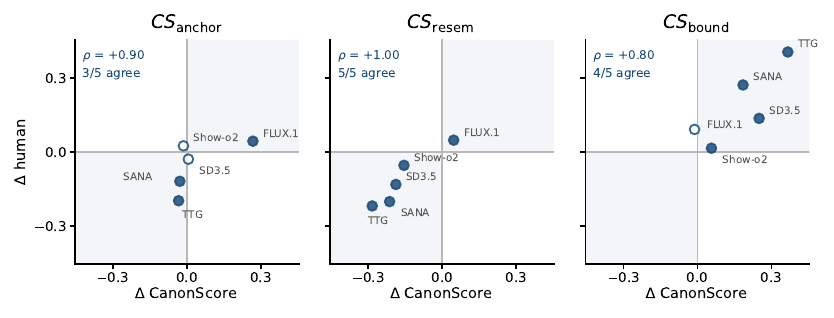}
  \caption{\textsc{CanonScore} change against human change under prompt augmentation, one panel per leg. Each point is one of the five T2I models rated in the human survey; the horizontal axis is the \textsc{CanonScore} change from the plain to the Gemma-augmented condition on the 13 relation-matched prompts, and the vertical axis is the change in the corresponding rating from 93 human raters on the same images. Scores are raw, not normalized. Shaded quadrants mark sign agreement, so a point inside one indicates that \textsc{CanonScore} reproduces the direction humans reported; an open marker is a model whose two axes disagree in sign. Spearman $\rho$ over the five models and the sign-agreement count appear in each panel; \rebut{twelve} of the fifteen model-leg cells agree overall. The $CS_{\mathrm{anchor}}$ points cluster near the origin, three of them within $0.03$ of zero on the horizontal axis: augmentation leaves subject anchoring largely unmoved, so that panel reports agreement over a narrow range.}%
  \label{fig:human_survey}
\end{figure}

\begin{figure}[!htbp]
  \centering
  \includegraphics[width=0.78\linewidth]{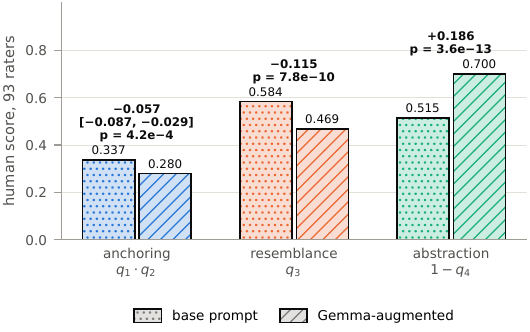}
  \captionsetup{font+=rebuttal}
  \caption{Pooled human scores on the base and Gemma-augmented images of the survey, over
  the 93 raters, with the change, its 95\% bootstrap interval where computed, and the
  two-sided Wilcoxon signed-rank $p$-value. Anchoring follows the item coding of
  Figure~\ref{fig:survey_mapping}, with only $q_4$ reverse-coded.}%
  \label{fig:survey_pooled}
\end{figure}

% [pre-rebuttal] ... and $-0.070$ on anchoring ($p=1.3\mathrm{e}{-11}$). The -0.070 value
% followed the mistaken reverse coding of q2; corrected per 5Ls2 W2b.
Pooled across raters, the human quantities move by $-0.115$ on resemblance
($p=7.8\mathrm{e}{-10}$), $+0.186$ on abstraction ($p=3.6\mathrm{e}{-13}$), and
\rebut{$-0.057$ on anchoring ($p=4.2\mathrm{e}{-4}$)}
\rebut{(Figure~\ref{fig:survey_pooled}). The tests are two-sided Wilcoxon signed-rank
tests on per-rater means over the 93 raters, and the anchoring interval comes from
5{,}000 bootstrap resamples over the raters' sessions. The human anchoring level across
both prompt conditions is $0.31$, the value behind the ``near $0.60$ against $0.30$''
comparison in Section~\ref{subsec:validity}.} On CS$_{\mathrm{bound}}$ four of the five
models agree in sign, and all four of those move up. The two legs that the perturbation
condition moves in opposite directions are therefore the two the raters independently
confirm, and they confirm the opposition rather than merely the existence of change.

% [pre-rebuttal] On CS_anchor the one disagreeing cell is Show-o2-7B, ...
\rebut{On CS$_{\mathrm{anchor}}$ three of the five models agree in sign. The two
disagreeing cells are SD 3.5 Large and Show-o2-7B, whose CS$_{\mathrm{anchor}}$ changes
under augmentation are $+0.006$ and $-0.014$, against human changes of $-0.029$ and
$+0.025$. Both metric changes lie within $0.03$ of zero (Figure~\ref{fig:human_survey}),
so each disagreement is a sign assigned to a quantity that barely moved rather than a
reversal of a clear effect. The rank correlation stays at $+0.90$ because it compares the
ordering of the five changes, and the signs differ only where both changes are near
zero.}

% [pre-rebuttal] These three pooled deltas and the three rank correlations of
% Section 5.2 are the only quantities the paper reports a p-value for. ... All six clear
% any conventional correction for six comparisons by several orders of magnitude.
\rebut{The multiple-comparison statement covers the three pooled changes only. Each was
specified before it was run, one per leg, and none was selected post hoc on effect size.
All three clear a Bonferroni correction for six comparisons (for anchoring,
$6 \times 4.2\mathrm{e}{-4} \approx 0.0025$). The five-model rank correlations of
Section~\ref{subsec:validity} and Table~\ref{tab:aggregation_ablation} are descriptive.}

% ===== Rebuttal addition (5Ls2 W2a/Q2b, fnxz W2b/Q2b, pP4B W3/Q3, W4/Q4) =====
\begin{rebuttalblock}
\subsubsection{Image-Level Agreement with the Human Ratings}
\label{app:image_level_agreement}

The directional test above compares condition changes across five models. The same
ratings also support a test of individual images. It covers all 130 rated images (5 T2I
models $\times$ 13 prompts, one prompt per relation, base and Gemma-augmented), with
human scores mapped as in Figure~\ref{fig:survey_mapping}. Metric scores average the
three judges. The 95\% intervals come from 5{,}000 bootstrap resamples over the 13
prompts, keeping each prompt's models and conditions together, so they include
prompt-to-prompt variation.

\paragraph{Human failure labels.} An image carries a human failure label for a mode when
the rater mean of the matching item is at most $0.375$, a mean rating of $2.5$ on the
five-point scale: $q_2$ for Wrong Subject, $q_3$ for Under Transfer, and $1 - q_4$ for
Over Literalization. The Wrong Subject label uses $q_2$ rather than $q_1 \cdot q_2$
because Section~\ref{subsec:task-failure} defines that failure as $\langle A \rangle$
losing main-object status or $\langle B \rangle$ appearing separately, which is what $q_2$
asks. The 130 images cover all 13 relations, all five models and both prompt conditions.

\begin{figure}[!htbp]
  \centering
  \includegraphics[width=\linewidth]{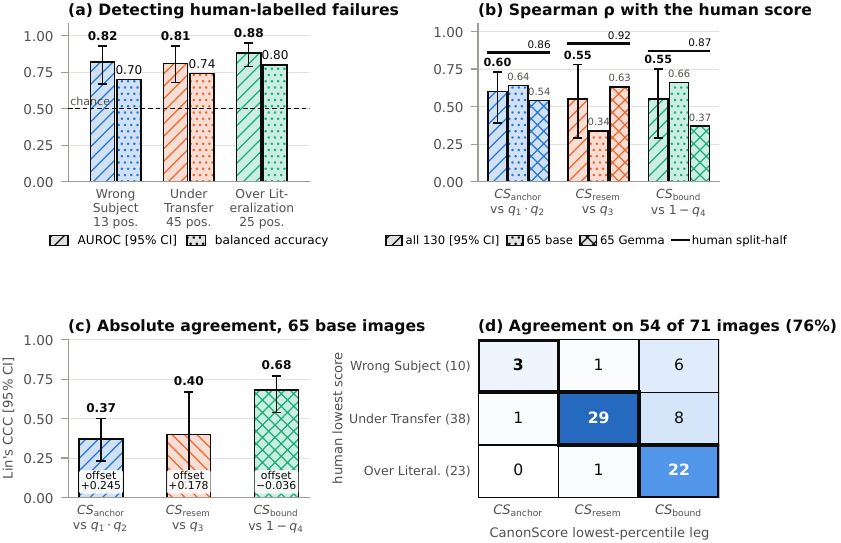}
  \captionsetup{font+=rebuttal}
  \caption{Image-level agreement between \textsc{CanonScore} and the human ratings.
  \textbf{(a)}~AUROC of each leg for its human failure label over the 130 rated images
  (hatched, with interval), with the number of positive images, and the balanced accuracy
  at a fixed threshold per leg (dotted). \textbf{(b)}~Spearman correlation between each
  leg and its human score over all 130 images (hatched, with interval), the 65 base images
  (dotted) and the 65 Gemma-augmented images (cross-hatched), with the human split-half
  reliability (Spearman--Brown) as an approximate ceiling (black line). \textbf{(c)}~Lin's
  concordance correlation on the 65 base images, with the mean offset (metric minus human)
  printed inside each bar.
  \textbf{(d)}~For the 71 images with at least one human failure label, the failure
  category with the lowest human score against the \textsc{CanonScore} leg with the lowest
  percentile, ranked against all base, Gemma-augmented and ViPE images. Intervals in
  (a)--(c) are 95\% bootstrap intervals over the 13 prompts.}%
  \label{fig:image_level}
\end{figure}

\paragraph{Each leg gives lower scores to the images humans label as failing.} Each leg
detects its own failure mode at AUROC $0.81$ to $0.88$ (Figure~\ref{fig:image_level}a).
Balanced accuracy uses one threshold per leg, the median of that leg over all 8{,}784
base images from the sixteen systems ($0.57$, $0.76$ and $0.48$), so the thresholds are
not fitted to the human labels. With the human cut-off moved to $0.25$ or $0.5$, the three
AUROCs stay between $0.78$ and $0.92$.

\paragraph{Each leg ranks the rated images as humans do.} Ranking the 130 images by each
leg and by its human score gives Spearman correlations of $0.55$ to $0.60$
(Figure~\ref{fig:image_level}b). All three lower bounds are at or above $0.29$, so the
association stays positive when the 13 prompts are resampled. $CS_{\mathrm{resem}}$ has
the widest interval and is the least certain of the three. The split-half reliability
correlates two random halves of the raters, corrected to the full rater count, and gives
an approximate upper bound for any metric against these human scores. The association
also holds within each prompt condition, so it is not produced by the shift between base
and Gemma-augmented prompts. It is weaker for $CS_{\mathrm{resem}}$ on base images
($0.34$) and for $CS_{\mathrm{bound}}$ on Gemma-augmented images ($0.37$). Excluding fast,
zero-variance or duplicate rater sessions changes no pooled value by more than $0.02$.

\paragraph{Category-specific consistency.} On the 71 images with at least one human
failure label, the failure category with the lowest human score and the
\textsc{CanonScore} leg with the lowest percentile agree on 54 images (76\%,
Figure~\ref{fig:image_level}d). The two categories carrying 61 of the 71 images match in
29 of 38 (Under Transfer) and 22 of 23 (Over Literalization) cases. The Wrong Subject row
has the fewest images and rests on the least reliable human item, with a split-half
reliability of $0.56$ for $q_2$ against $0.87$ to $0.92$ for $q_3$ and $1 - q_4$.

\paragraph{Absolute values on base prompts.} The survey asked raters to score each
base-prompt output directly on each criterion, which allows a check of absolute levels on
the 65 base images (Figure~\ref{fig:image_level}c). $CS_{\mathrm{bound}}$ matches the
human scale directly, with a mean offset of $-0.036$ and a concordance of $0.68$.
$CS_{\mathrm{anchor}}$ and $CS_{\mathrm{resem}}$ sit above the human means, by $0.245$
and $0.178$, so their absolute levels are not human-scale values. This is the reading
Appendix~\ref{app:judge_robustness} already gives: a leg value is interpreted against
other conditions and other systems, never as an absolute level. At that level, the
orderings of the five models on base prompts agree with the human orderings, at Spearman
$1.0$ $[0.4, 1.0]$, $0.9$ $[0.3, 1.0]$ and $1.0$ $[0.6, 1.0]$ for $CS_{\mathrm{anchor}}$,
$CS_{\mathrm{resem}}$ and $CS_{\mathrm{bound}}$.

\subsubsection{Frequency and Co-occurrence of the Failure Modes}
\label{app:failure_cooccurrence}

The three failure modes of Section~\ref{subsec:task-failure} can also be counted directly
on the 65 human-rated base images (5 models $\times$ 13 prompts, one per relation), with
the labels and cut-off of Appendix~\ref{app:image_level_agreement}. Each label is counted
on its own, as a violation of the matching criterion of
Section~\ref{subsec:task-success}, so one image can carry more than one.

\begin{figure}[!htbp]
  \centering
  \includegraphics[width=\linewidth]{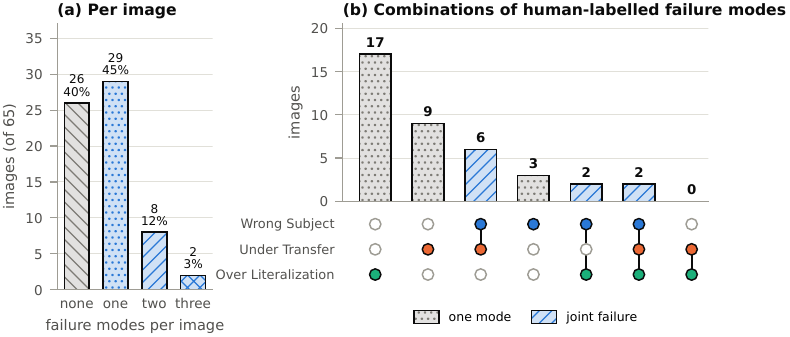}
  \captionsetup{font+=rebuttal}
  \caption{Human-labelled failure modes on the 65 base-prompt images of the survey, with
  a mode labelled when the rater mean of its item is at most $0.375$.
  \textbf{(a)}~Number of failure modes per image. \textbf{(b)}~UpSet view of the
  combinations: each bar counts the images carrying exactly the modes marked below it.
  Dotted gray bars are single modes and hatched blue bars are joint failures. The dot
  colors follow the matching legs ($CS_{\mathrm{anchor}}$, $CS_{\mathrm{resem}}$,
  $CS_{\mathrm{bound}}$).}%
  \label{fig:failure_cooccurrence}
\end{figure}

\paragraph{Most failing images fail on one criterion.} Of the 65 images, 26 show no
failure, 29 show one, and 10 show two or three (Figure~\ref{fig:failure_cooccurrence}a).
Of the 39 failing images, 29 (74\%) fail exactly one criterion. Over Literalization alone
is the most frequent case (17 images), in line with the finding of
Section~\ref{subsec:benchmark-results} that abstraction is the mode T2I systems fail
worst.

\paragraph{Joint failures follow the structure of the task.} Every image with more than
one failure includes Wrong Subject (Figure~\ref{fig:failure_cooccurrence}b), and no image
combines Under Transfer with Over Literalization without it.
Section~\ref{subsec:task-success} calls subject preservation prior to the other two
criteria, which both concern what $\langle A \rangle$ is depicted as carrying. When
$\langle A \rangle$ is not the subject, the other two tend to fail with it.

\paragraph{Coverage of the taxonomy.} The three modes negate the three conditions that
define a canonical generation (Sections~\ref{subsec:task-success}
and~\ref{subsec:task-failure}), so a generation that fails the task fails at least one of
them. One case a reader might expect to fall outside is transfer through the wrong
channel, for example a moon that takes a boat's color instead of its curve. This counts
as Under Transfer, because $CS_{\mathrm{resem}}$ is scored against the annotated licensed
channel and survey item $q_3$ names the same channel. The survey cannot measure failures
outside the three criteria, since it asked about each criterion and had no open-ended
item.

\paragraph{The profile varies across T2I models.} Images with no failure range from 8 of
13 (Show-o2-7B) to 3 of 13 (SANA1.5-4.8B and Think-Then-Generate).
\end{rebuttalblock}
% ===== end rebuttal addition =====

\subsection{Per-Model Scores Under the Perturbation Conditions}
\label{app:perturbation_per_model}

Section~\ref{subsec:validity} reports the three \textsc{CanonScore} legs averaged across models for each prompt condition. Tables~\ref{tab:perturbation_gemma} and~\ref{tab:perturbation_vipe} give the underlying per-model scores for the Gemma-augmented and ViPE conditions; base-condition scores are in Table~\ref{tab:vsgbenchv2_baselines}. Both tables use the model ordering of Table~\ref{tab:vsgbenchv2_baselines} so that the three conditions can be read against one another row by row. The two proprietary systems were not run under either rewriting condition and are therefore omitted from both tables, and the condition means in Table~\ref{tab:perturbation_conditions} are computed over the 14 models common to all three conditions.

\begin{table}[!t]
  \centering
  \caption{\textsc{CanonScore} legs under the three prompt conditions, averaged over the same 14 open-weight models in every row, since the two proprietary systems have no augmented run. Scores are raw, not normalized, and parentheses give the change from base. Both conditions raise $CS_{\mathrm{bound}}$ while lowering $CS_{\mathrm{resem}}$. 
  % ViPE has no counterpart in the human study, so its scores are read against \textsc{CanonScore} alone. 
  Per-model scores are in Appendix~\ref{app:perturbation_per_model}.}%
  \label{tab:perturbation_conditions}
  \small
  \begin{tabular}{lccc}
    \toprule
    Condition & $CS_{\mathrm{anchor}}$ & $CS_{\mathrm{resem}}$ & $CS_{\mathrm{bound}}$ \\
    \midrule
    Base              & 0.490 & 0.682 & 0.478 \\
    Gemma-augmented   & 0.568 {\scriptsize $(+0.078)$} & 0.584 {\scriptsize $(-0.098)$} & 0.569 {\scriptsize $(+0.091)$} \\
    ViPE              & 0.230 {\scriptsize $(-0.260)$} & 0.441 {\scriptsize $(-0.241)$} & 0.631 {\scriptsize $(+0.152)$} \\
    \bottomrule
  \end{tabular}
\end{table}

\begin{table}[!t]
  \centering
  \caption{Per-model \textsc{CanonScore} legs on the \textbf{Gemma-augmented} prompts; scores are raw, not normalized. Models are listed in the category order of Table~\ref{tab:vsgbenchv2_baselines}; the two proprietary systems have no augmented run and are omitted. $\pm$ reports the mean per-judge standard deviation across items. Condition means are in Table~\ref{tab:perturbation_conditions}.}
  \label{tab:perturbation_gemma}
  \small

  \begin{tabular}{llccc}
    \toprule
    Category & Model & $CS_{\mathrm{anchor}}$ & $CS_{\mathrm{resem}}$ & $CS_{\mathrm{bound}}$ \\
    \midrule
    \multirow{2}{*}{CoT}
      & Think-Then-Generate  & 0.607 {\scriptsize $\pm$ 0.266} & 0.643 {\scriptsize $\pm$ 0.262} & 0.535 {\scriptsize $\pm$ 0.335} \\
      & Bagel-Zebra-CoT      & 0.576 {\scriptsize $\pm$ 0.273} & 0.582 {\scriptsize $\pm$ 0.270} & 0.589 {\scriptsize $\pm$ 0.317} \\
    \midrule
    \multirow{6}{*}{Unified}
      & Qwen-Image           & 0.583 {\scriptsize $\pm$ 0.272} & 0.628 {\scriptsize $\pm$ 0.258} & 0.539 {\scriptsize $\pm$ 0.329} \\
      & Lumina-DiMOO         & 0.571 {\scriptsize $\pm$ 0.270} & 0.583 {\scriptsize $\pm$ 0.260} & 0.590 {\scriptsize $\pm$ 0.314} \\
      & Show-o2-7B           & 0.592 {\scriptsize $\pm$ 0.263} & 0.613 {\scriptsize $\pm$ 0.258} & 0.545 {\scriptsize $\pm$ 0.317} \\
      & OmniGen2             & 0.542 {\scriptsize $\pm$ 0.285} & 0.545 {\scriptsize $\pm$ 0.273} & 0.606 {\scriptsize $\pm$ 0.316} \\
      & BAGEL-7B-MoT         & 0.574 {\scriptsize $\pm$ 0.274} & 0.577 {\scriptsize $\pm$ 0.266} & 0.583 {\scriptsize $\pm$ 0.318} \\
      & Janus-Pro-7B         & 0.591 {\scriptsize $\pm$ 0.264} & 0.605 {\scriptsize $\pm$ 0.258} & 0.546 {\scriptsize $\pm$ 0.322} \\
    \midrule
    \multirow{6}{*}{Diffusion}
      & SD 3.5 Large         & 0.556 {\scriptsize $\pm$ 0.273} & 0.573 {\scriptsize $\pm$ 0.271} & 0.577 {\scriptsize $\pm$ 0.319} \\
      & FLUX.2[klein]        & 0.594 {\scriptsize $\pm$ 0.269} & 0.607 {\scriptsize $\pm$ 0.262} & 0.565 {\scriptsize $\pm$ 0.331} \\
      & SANA1.5-4.8B         & 0.567 {\scriptsize $\pm$ 0.267} & 0.575 {\scriptsize $\pm$ 0.259} & 0.550 {\scriptsize $\pm$ 0.320} \\
      & Z-Image Turbo        & 0.564 {\scriptsize $\pm$ 0.276} & 0.576 {\scriptsize $\pm$ 0.278} & 0.554 {\scriptsize $\pm$ 0.330} \\
      & FLUX.1[dev]          & 0.551 {\scriptsize $\pm$ 0.277} & 0.551 {\scriptsize $\pm$ 0.268} & 0.577 {\scriptsize $\pm$ 0.323} \\
      & Kolors               & 0.486 {\scriptsize $\pm$ 0.288} & 0.517 {\scriptsize $\pm$ 0.264} & 0.609 {\scriptsize $\pm$ 0.295} \\
    \bottomrule
  \end{tabular}
  
\end{table}

\begin{table}[t]
  \centering
  \caption{Per-model \textsc{CanonScore} legs on the \textbf{ViPE-rewritten} prompts; scores are raw, not normalized. Models are listed in the category order of Table~\ref{tab:vsgbenchv2_baselines}; the two proprietary systems have no rewritten run and are omitted. $\pm$ reports the mean per-judge standard deviation across items. ViPE has no counterpart in the human study, so these scores support no human-grounded claim. Condition means are in Table~\ref{tab:perturbation_conditions}.}
  \label{tab:perturbation_vipe}
  \small

  \begin{tabular}{llccc}
    \toprule
    Category & Model & $CS_{\mathrm{anchor}}$ & $CS_{\mathrm{resem}}$ & $CS_{\mathrm{bound}}$ \\
    \midrule
    \multirow{2}{*}{CoT}
      & Think-Then-Generate  & 0.248 {\scriptsize $\pm$ 0.294} & 0.468 {\scriptsize $\pm$ 0.324} & 0.617 {\scriptsize $\pm$ 0.313} \\
      & Bagel-Zebra-CoT      & 0.219 {\scriptsize $\pm$ 0.273} & 0.435 {\scriptsize $\pm$ 0.306} & 0.635 {\scriptsize $\pm$ 0.297} \\
    \midrule
    \multirow{6}{*}{Unified}
      & Qwen-Image           & 0.220 {\scriptsize $\pm$ 0.274} & 0.450 {\scriptsize $\pm$ 0.306} & 0.623 {\scriptsize $\pm$ 0.297} \\
      & Lumina-DiMOO         & 0.238 {\scriptsize $\pm$ 0.290} & 0.445 {\scriptsize $\pm$ 0.312} & 0.634 {\scriptsize $\pm$ 0.306} \\
      & Show-o2-7B           & 0.243 {\scriptsize $\pm$ 0.288} & 0.467 {\scriptsize $\pm$ 0.310} & 0.612 {\scriptsize $\pm$ 0.294} \\
      & OmniGen2             & 0.219 {\scriptsize $\pm$ 0.275} & 0.429 {\scriptsize $\pm$ 0.305} & 0.653 {\scriptsize $\pm$ 0.289} \\
      & BAGEL-7B-MoT         & 0.226 {\scriptsize $\pm$ 0.278} & 0.434 {\scriptsize $\pm$ 0.311} & 0.638 {\scriptsize $\pm$ 0.297} \\
      & Janus-Pro-7B         & 0.250 {\scriptsize $\pm$ 0.281} & 0.459 {\scriptsize $\pm$ 0.306} & 0.604 {\scriptsize $\pm$ 0.300} \\
    \midrule
    \multirow{6}{*}{Diffusion}
      & SD 3.5 Large         & 0.239 {\scriptsize $\pm$ 0.285} & 0.465 {\scriptsize $\pm$ 0.323} & 0.621 {\scriptsize $\pm$ 0.299} \\
      & FLUX.2[klein]        & 0.234 {\scriptsize $\pm$ 0.287} & 0.443 {\scriptsize $\pm$ 0.310} & 0.634 {\scriptsize $\pm$ 0.298} \\
      & SANA1.5-4.8B         & 0.242 {\scriptsize $\pm$ 0.288} & 0.455 {\scriptsize $\pm$ 0.315} & 0.614 {\scriptsize $\pm$ 0.301} \\
      & Z-Image Turbo        & 0.227 {\scriptsize $\pm$ 0.278} & 0.419 {\scriptsize $\pm$ 0.312} & 0.649 {\scriptsize $\pm$ 0.296} \\
      & FLUX.1[dev]          & 0.220 {\scriptsize $\pm$ 0.281} & 0.415 {\scriptsize $\pm$ 0.307} & 0.646 {\scriptsize $\pm$ 0.298} \\
      & Kolors               & 0.197 {\scriptsize $\pm$ 0.259} & 0.387 {\scriptsize $\pm$ 0.291} & 0.648 {\scriptsize $\pm$ 0.294} \\
    \bottomrule
  \end{tabular}
  
\end{table}

\paragraph{The ViPE operating point.} The published ViPE rewriting baseline occupies a
markedly different point from the Gemma-augmented condition. It pushes
CS$_{\mathrm{bound}}$ higher still ($0.631$) while collapsing CS$_{\mathrm{anchor}}$ to
$0.230$, a level at which the subject is largely no longer recoverable, and its
between-model spread narrows to $0.053$ on that leg. Read as an operating point, this
shows that the three legs are displaceable independently and across a wide range. ViPE
was not included in the human survey, so its scores are read against \textsc{CanonScore}
alone.

% Paragraph on CaRVE under the three conditions removed with its table.

% Requires \usepackage{booktabs} in the preamble.

% \begin{table}[t]
%   \centering
%   \caption{CaRVE under the three prompt conditions, averaged over the 14 open-weight models evaluated in all three conditions (the two proprietary systems have no augmented run and are excluded; the base row uses the same 14 models). Every condition is scored against the same Qwen3-4B visual elaborations. $\pm$ is the standard deviation across items (549 prompts), averaged over the 14 models. Gemma augmentation is the only condition that does not lower CaRVE, whereas ViPE lowers it.}%
%   \label{tab:carve_perturbation_conditions}
%   \small
%   \begin{tabular}{lc}
%     \toprule
%     Condition & CaRVE \\
%     \midrule
%     Base              & 0.635 {\scriptsize $\pm$ 0.077} \\
%     Gemma-augmented   & 0.639 {\scriptsize $\pm$ 0.077} \\
%     ViPE              & 0.606 {\scriptsize $\pm$ 0.084} \\
%     \bottomrule
%   \end{tabular}
% \end{table}

\begin{table}[t]
  \centering
  \caption{Scores under the three prompt conditions, averaged over the 14 open-weight models evaluated in all three conditions. Every condition is scored against the same original prompt; CaRVE uses the same Qwen3-4B visual elaborations in every condition. VIEScore is the overall score divided by 10, and DSG uses dependency zero-out. $\pm$ is the standard deviation across items (549 prompts), averaged over the 14 models. Gemma augmentation leaves all four scores roughly unchanged, whereas ViPE lowers all of them.}%
  \label{tab:all_scores_conditions}
  \small
  \setlength{\tabcolsep}{5pt}
  \begin{tabular}{lccc}
    \toprule
    Score & Base & Gemma-augmented & ViPE \\
    \midrule
    CaRVE     & 0.635 {\scriptsize $\pm$ 0.077} & 0.639 {\scriptsize $\pm$ 0.077} & 0.606 {\scriptsize $\pm$ 0.084} \\
    VIEScore  & 0.756 {\scriptsize $\pm$ 0.086} & 0.766 {\scriptsize $\pm$ 0.072} & 0.647 {\scriptsize $\pm$ 0.159} \\
    TIFA      & 0.707 {\scriptsize $\pm$ 0.264} & 0.695 {\scriptsize $\pm$ 0.252} & 0.514 {\scriptsize $\pm$ 0.307} \\
    DSG       & 0.706 {\scriptsize $\pm$ 0.348} & 0.714 {\scriptsize $\pm$ 0.303} & 0.462 {\scriptsize $\pm$ 0.371} \\
    \bottomrule
  \end{tabular}
\end{table}

% The CaRVE roster table that stood here has been folded into the main
% Table~\ref{tab:vsgbenchv2_baselines} as an added column; the standalone
% version is kept unused at tables/carve_baselines_orphan.tex.

% ===== Rebuttal addition (pP4B W5): representative rewrites =====
\begin{rebuttalblock}
\subsection{Representative Prompt Rewrites}
\label{app:rewrite_examples}

The two rewriting conditions of Section~\ref{subsec:experimental-setup} differ in what
the rewriter is given. The Gemma-augmented condition is specified by its instructions,
which are the experimental manipulation Section~\ref{subsec:validity} refers to: the
rewriter is told to reinforce $\langle A \rangle$ by adding anchoring cues, to conceal
$\langle B \rangle$ by removing its literal vocabulary, and to keep the resemblance only
through a silhouette, orientation, color or material that $\langle A \rangle$ could
have. ViPE receives only the raw simile. Figure~\ref{fig:rewrite_flow} gives two
representative rewrites in full, each selected by a stated rule, and
Figure~\ref{fig:rewrite_examples} gives their scores, averaged over the three judges and
the 14 models evaluated in all three conditions.

\begin{figure}[!htbp]
  \centering
  \resizebox{\linewidth}{!}{%
  \begin{tikzpicture}[x=1cm, y=1cm]
    \tikzset{rw/.style={rb/box, align=left, font=\tiny, text width=#1}}
    \node[rb/title] at (1.2, 3.05) {base prompt};
    \node[rb/title] at (8.2, 3.05) {rewritten prompt given to the T2I model};
    % example 1
    \node[rb/box, text width=2.2cm, minimum height=1.0cm] (b1) at (1.2, 1.75)
      {``a cookie that\\looks like a cat''\\[2pt]{\tiny\color{vizink} largest ViPE drop in\\$CS_{\mathrm{anchor}}$ on its axis}};
    \node[rw=8.4cm] (g1) at (8.2, 2.25)
      {\textbf{Gemma-4:} A high-resolution, cinematic macro shot of a golden-brown baked sugar cookie resting on a parchment-lined baking sheet. The cookie is crafted with a distinct silhouette featuring two pointed protrusions at the top and a rounded base, evoking a feline outline through its baked shape alone. The surface is textured with grainy sugar crystals and slight toasted edges, captured with soft natural kitchen lighting and a shallow depth of field, 8k.};
    \node[rw=8.4cm, fill=black!4] (v1) at (8.2, 1.15)
      {\textbf{ViPE:} A cute little kitten with adorable eyes, staring up at you with its big round eyes};
    \draw[rb/arrow] (b1.east) -- ++(0.4,0) |- (g1.west);
    \draw[rb/arrow] (b1.east) -- ++(0.4,0) |- (v1.west);
    % example 2
    \node[rb/box, text width=2.2cm, minimum height=1.0cm] (b2) at (1.2, -0.85)
      {``a curtain that looks\\like a waterfall''\\[2pt]{\tiny\color{vizink} Gemma-4 change in\\$CS_{\mathrm{resem}}$ closest to its\\axis median}};
    \node[rw=8.4cm] (g2) at (8.2, -0.35)
      {\textbf{Gemma-4:} A high-resolution cinematic shot of a heavy, shimmering silk curtain hanging from a metallic rod, the fabric cascading downward in deep, vertical pleats and fluid folds that create a rushing, tiered silhouette. The textile is a gradient of deep cerulean and frothy white, draping in a continuous, sweeping plunge toward the floor, evoking the powerful motion of a descent through sheer material and light, 8k, elegant interior lighting.};
    \node[rw=8.4cm, fill=black!4] (v2) at (8.2, -1.45)
      {\textbf{ViPE:} A grand chandelier hanging from the ceiling of a luxurious ballroom};
    \draw[rb/arrow] (b2.east) -- ++(0.4,0) |- (g2.west);
    \draw[rb/arrow] (b2.east) -- ++(0.4,0) |- (v2.west);
    \draw[vizline, line width=0.4pt] (-0.1, 0.5) -- (12.5, 0.5);
  \end{tikzpicture}}
  \captionsetup{font+=rebuttal}
  \caption{Two representative rewrites, each with the rule that selected it. The
  Gemma-4-31B-IT rewriter is instructed to reinforce $\langle A \rangle$, conceal
  $\langle B \rangle$, and keep the resemblance only through properties $\langle A
  \rangle$ could have. ViPE receives the raw simile only, and in both examples it
  replaces the subject: the cookie rewrite describes a kitten, and the curtain rewrite
  describes a chandelier, which is neither $\langle A \rangle$ nor $\langle B \rangle$.}%
  \label{fig:rewrite_flow}
\end{figure}
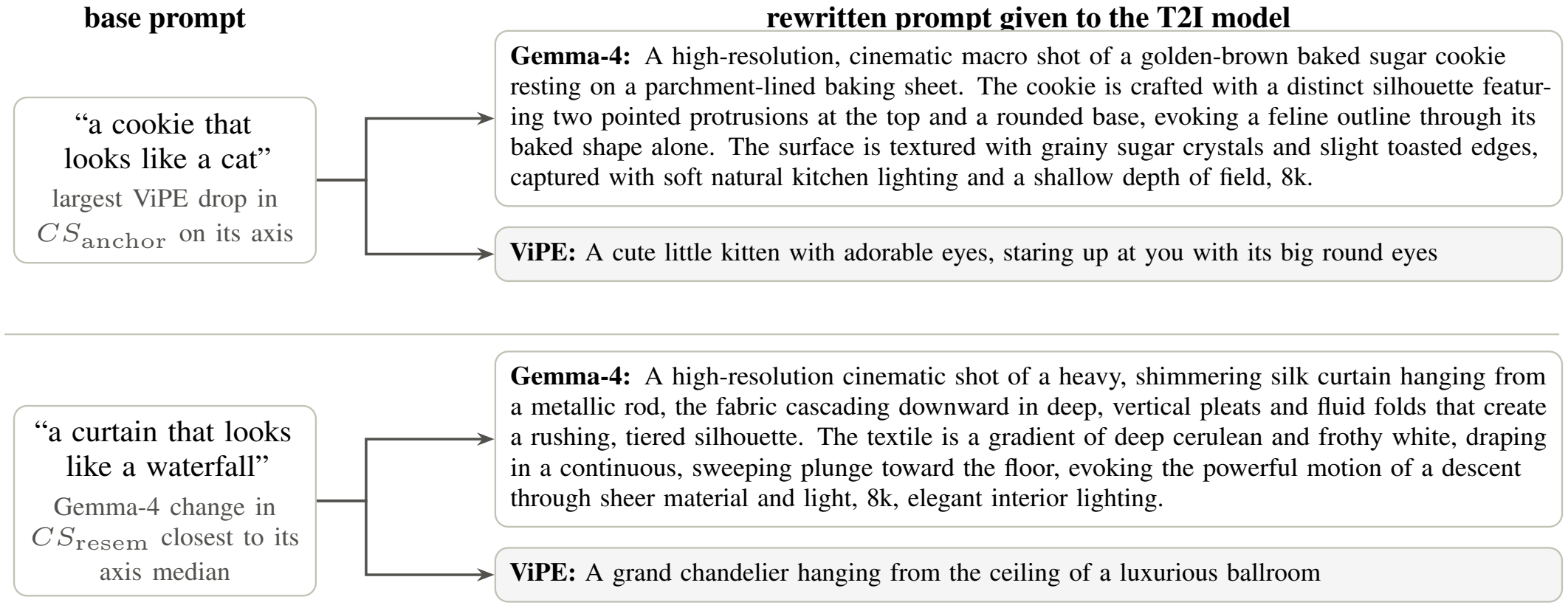

\begin{figure}[!htbp]
  \centering
  \includegraphics[width=\linewidth]{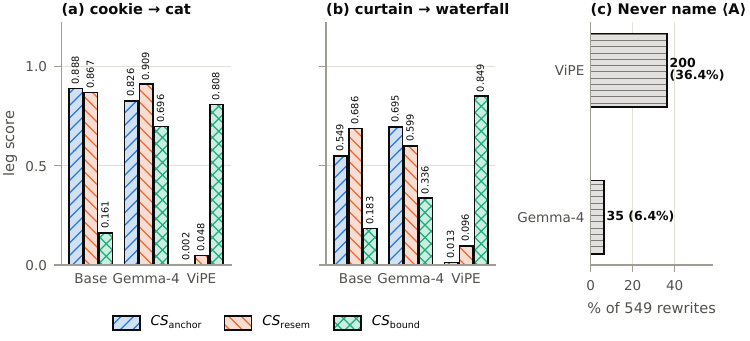}
  \captionsetup{font+=rebuttal}
  \caption{\textbf{(a, b)}~\textsc{CanonScore} legs for the two rewrite examples of
  Figure~\ref{fig:rewrite_flow} under each prompt condition, averaged over the three judges
  and the 14 models evaluated in all three conditions. \textbf{(c)}~Rewrites, out of all
  549, that never mention $\langle A \rangle$'s noun, by a case-insensitive match on its
  head noun that includes simple plurals.}%
  \label{fig:rewrite_examples}
\end{figure}

\paragraph{The examples explain ViPE's drop in $CS_{\mathrm{anchor}}$.} ViPE often
replaces the subject. An image of a kitten cannot be anchored on a cookie, so
$CS_{\mathrm{anchor}}$ falls to $0.002$ and $CS_{\mathrm{resem}}$ to $0.048$ while
$CS_{\mathrm{bound}}$ rises, and the curtain example shows the same pattern ($0.013$,
$0.096$, $0.849$). Across all prompts, 36.4\% of ViPE rewrites never name
$\langle A \rangle$, against 6.4\% for Gemma-4 (Figure~\ref{fig:rewrite_examples}c). This
is the mechanism behind the ViPE mean of $0.230$ on $CS_{\mathrm{anchor}}$
(Table~\ref{tab:perturbation_conditions}), the level described in
Appendix~\ref{app:perturbation_per_model} as one at which the subject is largely no
longer recoverable.

\paragraph{The examples show the Gemma-4 tradeoff.} In the curtain example, the Gemma-4
rewrite keeps the curtain as its subject and describes the waterfall's shape through the
curtain itself, with cascading pleats and a tiered silhouette. $CS_{\mathrm{anchor}}$ and
$CS_{\mathrm{bound}}$ rise ($0.549$ to $0.695$, $0.183$ to $0.336$) and
$CS_{\mathrm{resem}}$ falls ($0.686$ to $0.599$). All three legs move in the direction of
the condition means in Table~\ref{tab:perturbation_conditions}, and the
$CS_{\mathrm{resem}}$ change ($-0.087$) is close to the mean of $-0.098$.
\end{rebuttalblock}
% ===== end rebuttal addition =====

% ===== Rebuttal addition (pP4B W1/Q1): closed similes =====
\begin{rebuttalblock}
\subsection{Closed Similes: Stating the Licensed Channel in the Prompt}
\label{app:closed_simile}

The paper attributes part of the difficulty of visual similes to inferring which
attribute of $\langle B \rangle$ the comparison licenses. An \emph{open} simile leaves
that attribute implicit (``the moon that looks like a boat''), while a \emph{closed}
simile states it (``the moon with the outline of a boat''). If inferring the mapping were
the whole difficulty, closed similes would close the gap. Every \textsc{VSG-Bench} entry
already stores a templated paraphrase that names its licensed channel
(Section~\ref{subsec:benchmark}, field~(iii)), which serves as the closed simile.
Figure~\ref{fig:closed_simile} shows the setup and the result.

\begin{figure}[!htbp]
  \centering
  \resizebox{\linewidth}{!}{%
  \begin{tikzpicture}[x=1cm, y=1cm]
    \node[rb/box, text width=2.9cm, minimum height=1.05cm] (o) at (0,0)
      {\textbf{open simile} (paper)\\``the moon that looks\\like a boat''};
    \node[rb/box, text width=2.9cm, minimum height=1.05cm, draw=leganchor, line width=0.8pt] (c) at (5.0,0)
      {\textbf{closed simile}\\``the moon with the\\outline of a boat''};
    \node[rb/box, text width=2.9cm, minimum height=1.05cm] (m) at (9.3,0)
      {\textbf{14 open-weight T2I models}\\default settings,\\549 prompts, 1 image each};
    \node[rb/box, text width=2.6cm, minimum height=1.05cm] (s) at (13.3,0)
      {\textbf{\textsc{CanonScore}}\\unchanged probes,\\judges and annotations};
    \draw[rb/arrow] (o) -- node[rb/note, above=1pt] {templated\\paraphrase (iii)} (c);
    \draw[rb/arrow] (c) -- (m);
    \draw[rb/arrow] (m) -- (s);
  \end{tikzpicture}}\\[6pt]
  \includegraphics[width=\linewidth]{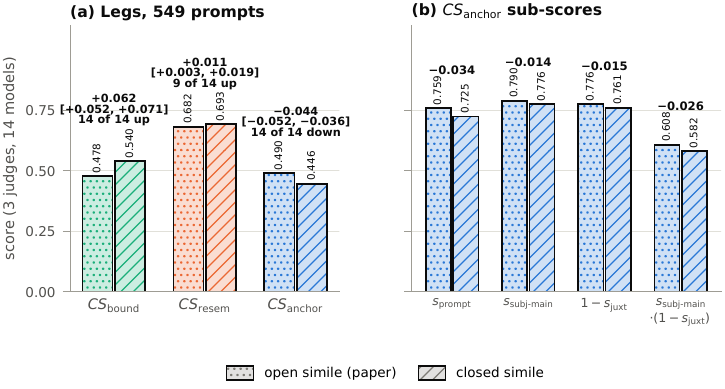}
  \captionsetup{font+=rebuttal}
  \caption{Closed-simile condition. \textbf{Top:} each entry's templated paraphrase
  names the licensed channel and replaces the open simile as the prompt, and everything
  downstream is unchanged. \textbf{(a)}~Open (dotted) and closed (hatched) leg scores, averaged over the
  three judges and the 14 open-weight models, with the change, its 95\% bootstrap
  interval over the 549 prompts, and the number of models moving in that direction.
  \textbf{(b)}~The $CS_{\mathrm{anchor}}$ sub-scores of Table~\ref{tab:canonscore_inquiries}
  under both conditions. The two sub-scores that do not depend on the probe wording fall
  as well.}%
  \label{fig:closed_simile}
\end{figure}
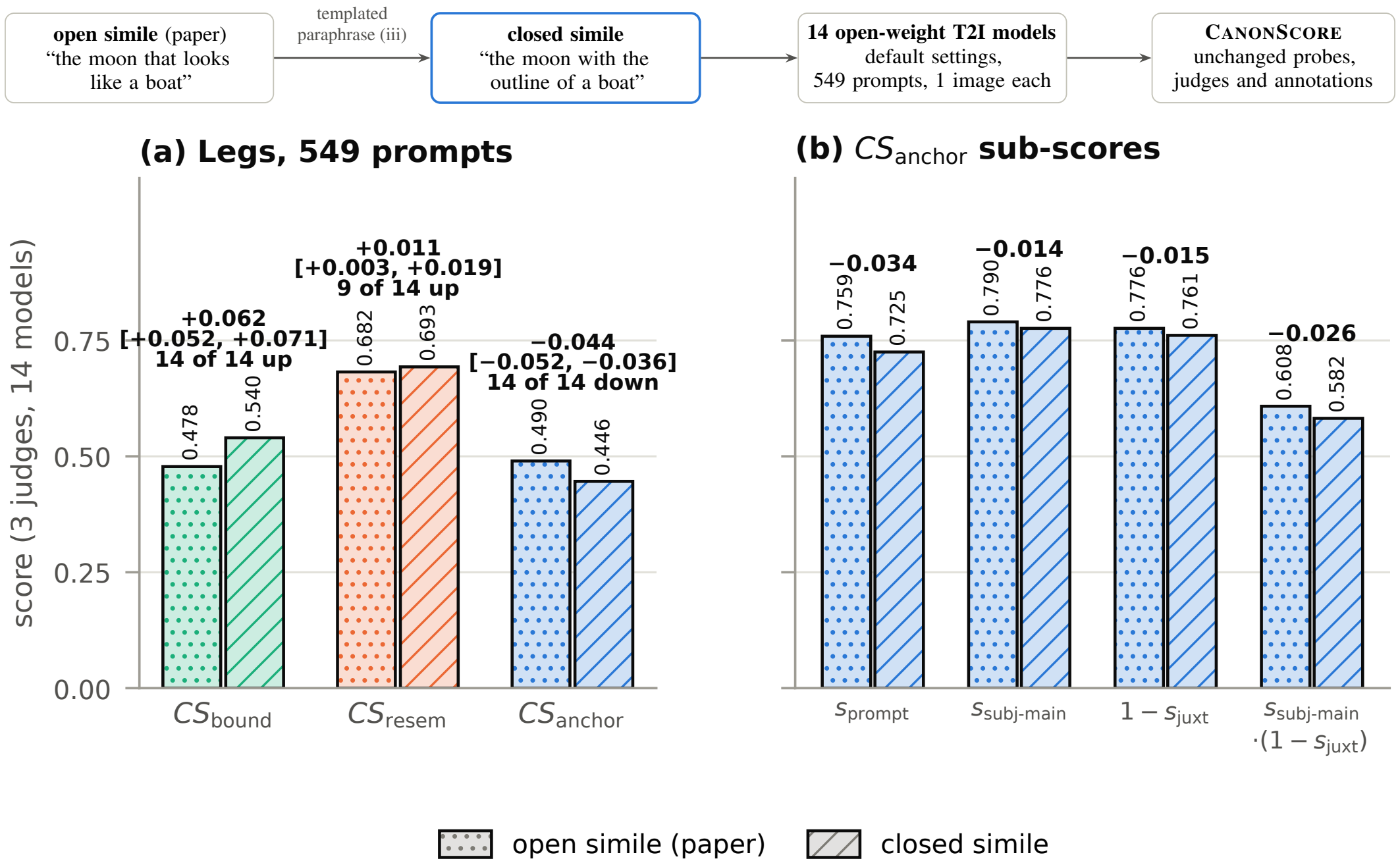

\paragraph{Setup.} We generated one image per closed simile for all 14 open-weight
models, 549 prompts each, with each model's default settings as in the main run
(Table~\ref{tab:model_configs}), and scored the images with the unchanged
\textsc{CanonScore} pipeline against the same annotations. Values average the three
judges and the 14 models, and intervals come from 5{,}000 bootstrap resamples over the
549 prompts. Because $CS_{\mathrm{resem}}$ is the mean of $s_{\mathrm{channel}}$ and
$s_{\mathrm{relation}}$ (Equation~\ref{eq:cs_resem}), and $s_{\mathrm{channel}}$ uses the
same wording as the closed prompt, we also checked $s_{\mathrm{relation}}$ on its own:
$+0.013$ $[+0.005, +0.021]$.

\paragraph{Told which attribute to transfer, models import less of $\langle B \rangle$.}
$CS_{\mathrm{bound}}$ rises by $0.062$, the largest change of the three, and it rises for
every model, by $+0.022$ to $+0.143$ (Figure~\ref{fig:closed_simile}a).
$CS_{\mathrm{bound}}$ measures abstraction, the mode
Section~\ref{subsec:benchmark-results} identifies as the one T2I systems fail worst, so
inferring the licensed attribute is one source of over-literalization. The gain is
modest. It is about a quarter of the spread that separates the sixteen systems on this
leg ($0.254$, Table~\ref{tab:aggregation_ablation}), and smaller than the shift under
Gemma-4 rewriting ($+0.091$, Table~\ref{tab:perturbation_conditions}).

\paragraph{Knowing the mapping does not close the resemblance gap.} With the channel given
explicitly, $CS_{\mathrm{resem}}$ rises by $0.011$ ($s_{\mathrm{relation}}$ alone:
$+0.013$), and no single model gains more than $0.042$. Models told what to transfer still
do not render it on $\langle A \rangle$ much better. This is consistent with the conclusion,
which describes the task's difficulty as ``a measurement problem before it is a
generation problem''. The licensed attribute shifts with every object pair, which is why
each entry carries an annotated channel. Once the channel is given, the generation gap
remains. It also shows why the three legs are reported
separately, since a single score would hide that this condition helps one leg and costs
another.

\paragraph{The $CS_{\mathrm{anchor}}$ drop is not only a probe-wording effect.}
$s_{\mathrm{prompt}}$ still asks about ``$\langle A \rangle$ that looks like
$\langle B \rangle$'', which the closed prompt no longer says, and it shows the largest
drop ($0.759$ to $0.725$, Figure~\ref{fig:closed_simile}b). The two sub-scores that do not
depend on this wording fall as well. Their product,
$s_{\mathrm{subj\text{-}main}} \cdot (1 - s_{\mathrm{juxt}})$, falls from $0.608$ to
$0.582$, and it falls for 13 of the 14 models.
\end{rebuttalblock}
% ===== end rebuttal addition =====

\section{Model Licenses}
\label{sec:licenses}

Our study uses a mix of proprietary and openly released models.
Table~\ref{tab:licenses} lists every model together with the license under
which it is distributed. All models were used in accordance with their
respective licenses and terms of use, and solely for non-commercial research
purposes.

\begin{table}[ht]
  \centering
  \caption{Licenses of all models used in this study.}
  \label{tab:licenses}
  \small
  \begin{tabular}{@{}ll@{}}
    \toprule
    \textbf{Model} & \textbf{License} \\
    \midrule
    \multicolumn{2}{@{}l}{\textit{Text-to-image systems}} \\
    GPT Image 2                & Proprietary (OpenAI) \\
    Gemini 3.1 Flash Image     & Proprietary (Google) \\
    Think-Then-Generate        & Apache 2.0 \\
    Bagel-Zebra-CoT            & Apache 2.0 \\
    BAGEL-7B-MoT               & Apache 2.0 \\
    Qwen-Image                 & Apache 2.0 \\
    Lumina-DiMOO               & Apache 2.0 \\
    Show-o2-7B                 & Apache 2.0 \\
    OmniGen2                   & Apache 2.0 \\
    Janus-Pro-7B               & DeepSeek Model License \\
    Stable Diffusion 3.5 Large & Stability AI Community License \\
    FLUX.2 [klein] (9B)        & FLUX Non-Commercial License \\
    FLUX.1 [dev]               & FLUX.1 [dev] Non-Commercial License \\
    SANA1.5-4.8B               & Apache 2.0 \\
    Z-Image Turbo              & Apache 2.0 \\
    Kolors                     & Kolors Model License \\
    \midrule
    \multicolumn{2}{@{}l}{\textit{Judges, evaluators, and auxiliary models}} \\
    Qwen2.5-VL-32B-Instruct    & Apache 2.0 \\
    InternVL3-14B              & Apache 2.0 \\
    CLIP-FlanT5-XXL (VQAScore) & Apache 2.0 \\
    BLIP-VQA (LAVIS)           & BSD-3-Clause \\
    Qwen2.5-7B-Instruct        & Apache 2.0 \\
    Qwen3-4B                   & Apache 2.0 \\
    Gemma-3-4B-it              & Gemma Terms of Use \\
    Gemma-4-31B                & Apache 2.0 \\
    \bottomrule
  \end{tabular}
\end{table}

% \clearpage
\section{Additional Showcases and Diagrams}

\begin{figure*}[t]
  \centering
  \includegraphics[width=\linewidth]{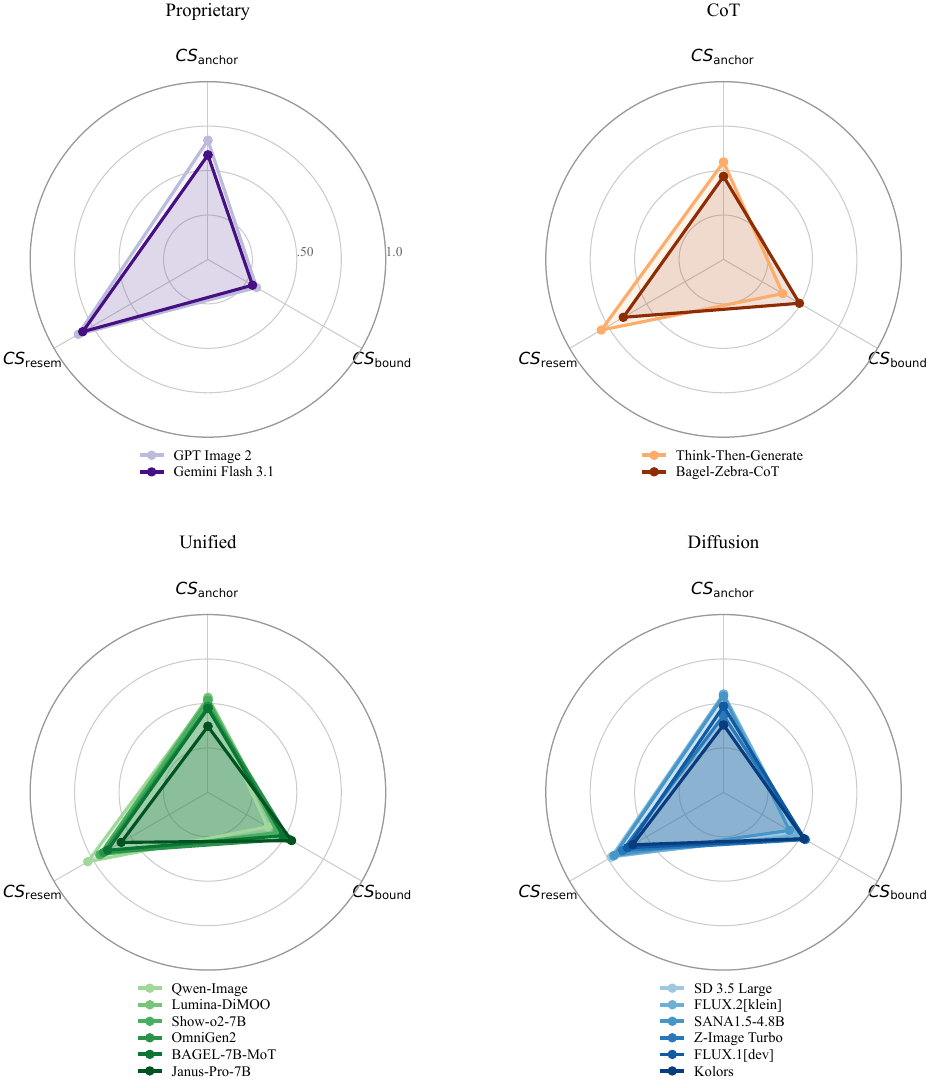}
  \caption{The three \textsc{CanonScore} legs for each of the sixteen T2I systems on the base \textsc{VSG-Bench} prompts, one panel per architecture family and one shade per system. Scores are raw, not normalized, and every panel runs $0$ to $1$ on the radial axis. The characteristic shape is the same throughout: extended toward $CS_{\mathrm{resem}}$ and drawn in toward $CS_{\mathrm{bound}}$, so that no family produces a system whose triangle is balanced. The lean is most pronounced for the two proprietary systems, which reach furthest on resemblance and least far on abstraction.}%
  \label{fig:radar_by_family}
\end{figure*}

\begin{figure}[t]
  \centering
  \includegraphics[width=\linewidth]{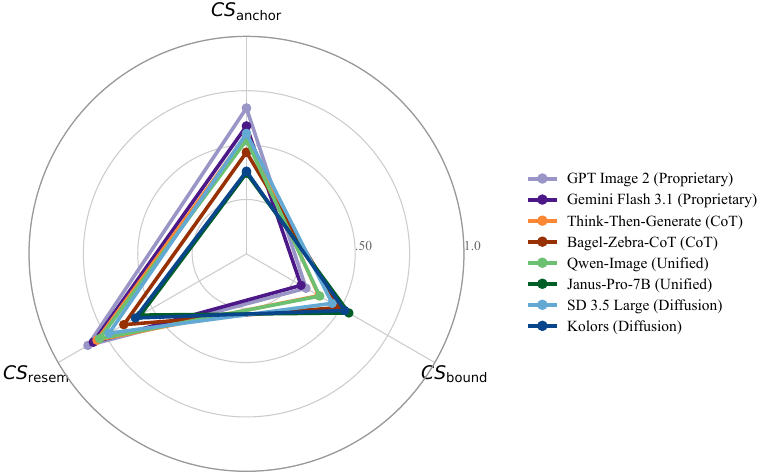}
  \caption{Two T2I systems from each category of Table~\ref{tab:vsgbenchv2_baselines}, on one set of axes and drawn unfilled so the orderings can be read against each other. Within Unified and Diffusion the two chosen are the pair furthest apart across the three legs, so each category shows its own internal spread. Scores are raw, not normalized. The systems fan out along one direction: those reaching furthest on $CS_{\mathrm{resem}}$ sit closest to the center on $CS_{\mathrm{bound}}$, and the ordering reverses between the two legs rather than varying independently.}%
  \label{fig:radar_eight}
\end{figure}

\begin{figure*}[t]
  \centering
  \includegraphics[width=\linewidth]{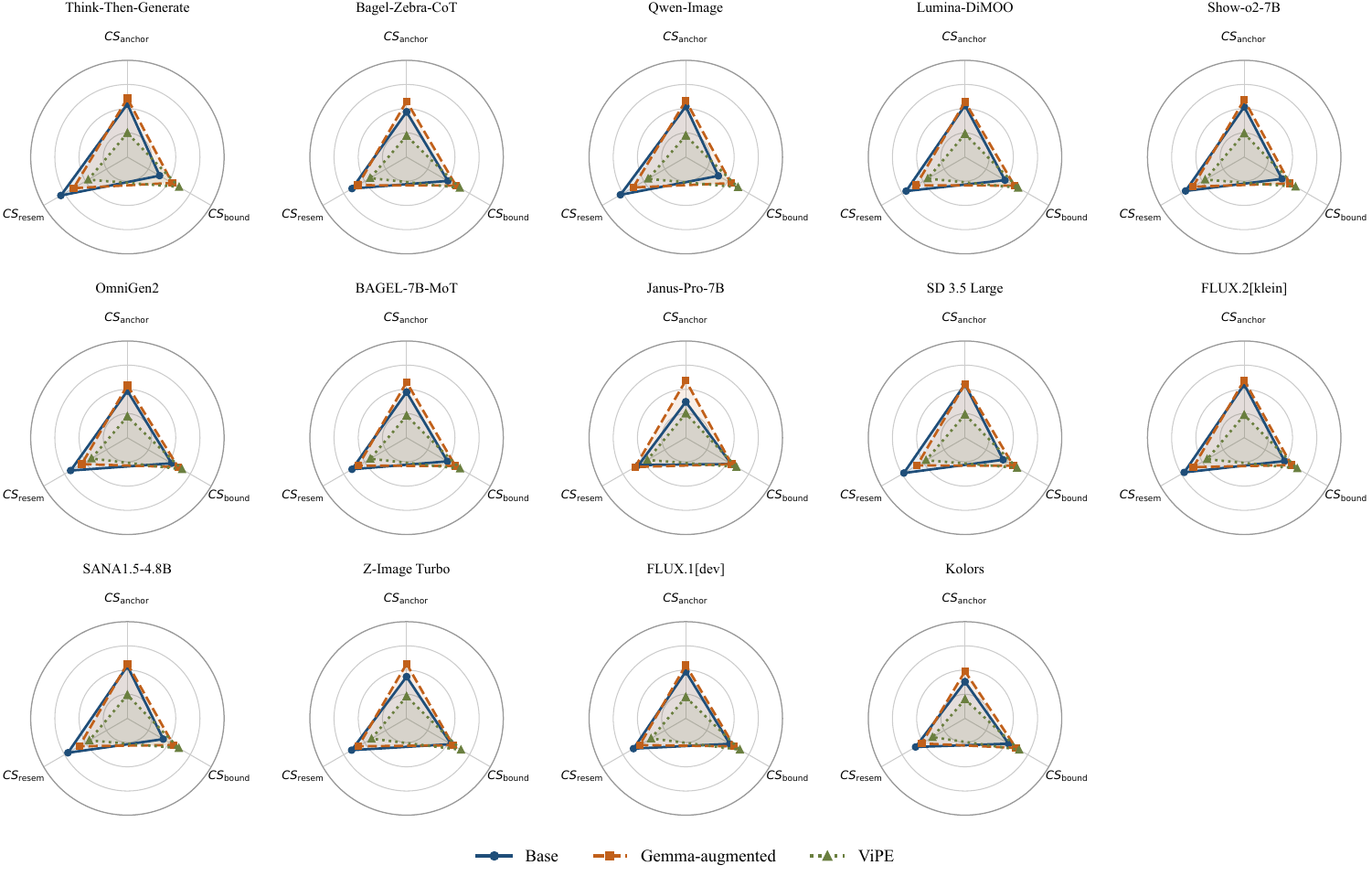}
  \caption{The same three legs for each of the fourteen open-weight T2I systems under the three prompt conditions, one panel per system. Scores are raw, not normalized, and every panel runs $0$ to $1$ on the radial axis. Gemma augmentation rotates the triangle rather than growing it, gaining on $CS_{\mathrm{bound}}$ against $CS_{\mathrm{resem}}$ in the same direction for nearly every system. ViPE moves further along that same rotation while collapsing $CS_{\mathrm{anchor}}$, which is visible as the flattened top vertex in every panel.}%
  \label{fig:radar_perturbation}
\end{figure*}

\begin{figure*}[p]
  \centering
  \includegraphics[width=\linewidth]{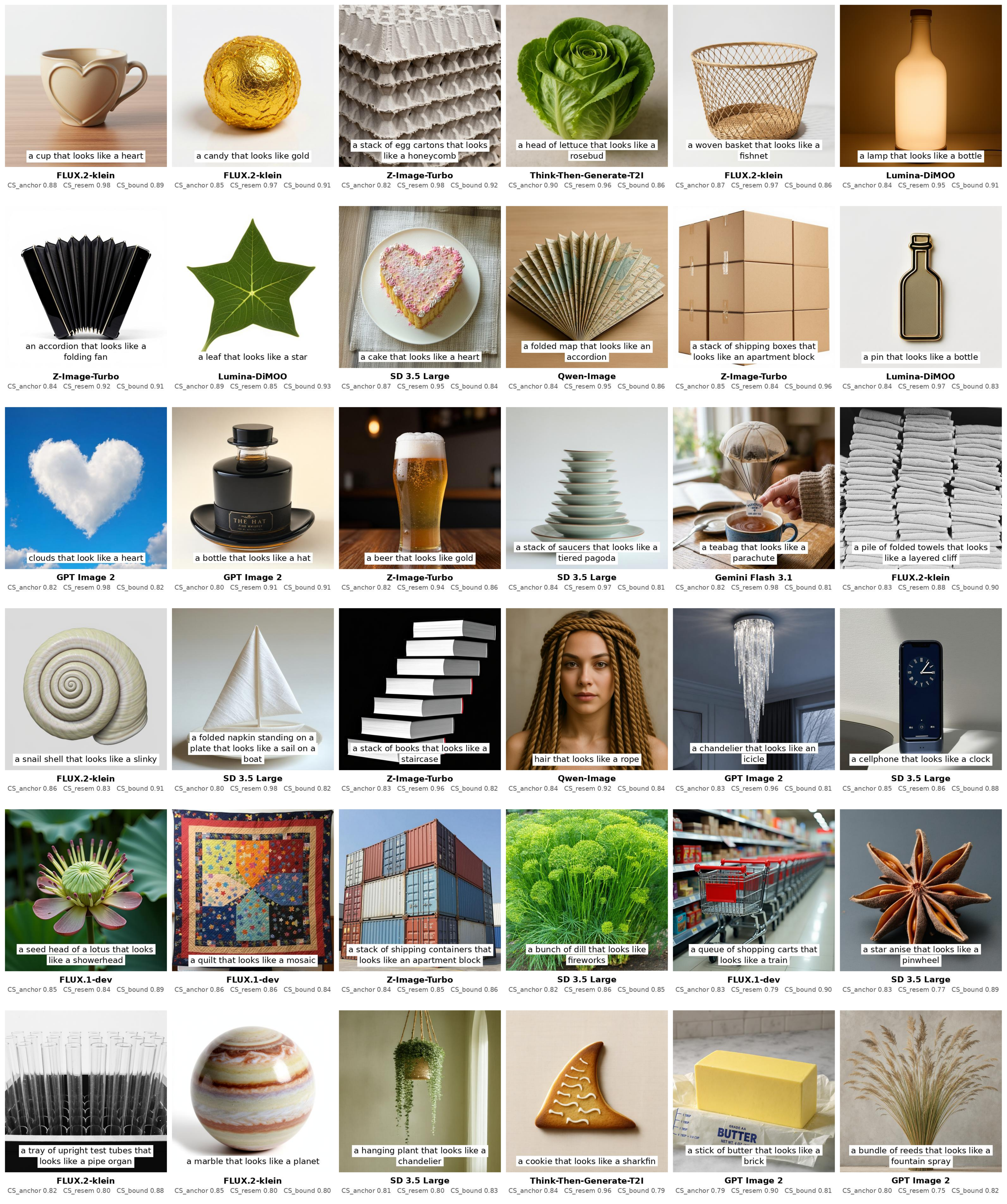}
  \caption{Generations scoring high on all three \textsc{CanonScore} legs, with each image's prompt, generating T2I system, and leg scores.}%
  \label{fig:gallery_showcase_full}
\end{figure*}

\end{document}